%% file: main.tex
\pdfoutput=1
\documentclass{article}

\PassOptionsToPackage{authoryear,round}{natbib}

\usepackage[dblblindworkshop, final]{neurips_2026}
\workshoptitle{SLMs for Agentic Systems, Paris, France, 2026}

\usepackage[utf8]{inputenc} %
\usepackage[T1]{fontenc}    %
\usepackage{url}            %
\usepackage{booktabs}       %
\usepackage{amsfonts}       %
\usepackage{nicefrac}       %
\usepackage{microtype}      %
\usepackage{xcolor}         %

\usepackage{comment}
\usepackage{tikz}
\usepackage{amsmath, amssymb}
\usepackage{bm}
\usepackage{graphicx}
\usepackage{wrapfig}
\usepackage{caption}
\usepackage{subcaption}
\usepackage[most]{tcolorbox}
\usepackage{inconsolata}

\usetikzlibrary{positioning, arrows.meta}

\input{assets/style}

\usepackage[hidelinks]{hyperref}

\title{Knowing the Questions before the Exam:\\ Enabling Selective Memory in Linear Attention Layers}

\author{%
  Sam Isac Aegerter, Lorenz K. M\"uller, Jiawei Zhuang, Lukas Cavigelli\\
  Computing Systems Laboratory\\
  Huawei Technologies, Switzerland\\
}

\begin{document}

\maketitle
\begin{abstract}
Linear-attention language models compress their input into a fixed-size state and
while processing tokens
must decide what information to retain. Such compressed attention models are
particularly attractive for
long form generation as in agentic workloads.
An advance hint or question, as is available in many practical agentic tasks,
should facilitate this selection.
We test this hypothesis on multi-document question answering by placing the
question before or after contexts containing relevant and irrelevant information.
Contrary to expectation, both a recurrent model (RWKV-7 7.2B) and a hybrid model
(Qwen3.5 0.8B) recall less when the question appears first. Low-rank adaptation
on question-first data reverses this result, enabling selective retention at
lengths far beyond fine-tuning and even beyond the pretrained context window.
Fine-tuning makes state writing, erasing, and decay depend on
question relevance, a behavior we call \emph{selective memory}. Varying question
reliability during training controls the trade-off between selectivity and
breadth. Thus, linear-attention architectures support selective memory, but
targeted adaptation is required to enable it.
\end{abstract}

\section{Introduction}

Recurrent language models offer an efficient alternative to attention-based
Transformers by compressing context into a fixed-size state
$S_t \in \mathbb{R}^{d \times d}$, yielding linear training cost and constant
inference memory. Architectures including Mamba1 \citep{gu2023mamba}, Mamba2
\citep{dao2024transformers}, and RWKV-7 \citep{peng2025rwkv7} have made this
design increasingly competitive.

\noindent Fixed memory, however, cannot preserve every detail of an arbitrarily
long context; exact-recall tasks may require $\Omega(N)$ space
\citep{arora2024simple}. Yet many practical tasks require retaining only
information relevant to future predictions. If the target is known in advance,
as when exam questions are provided beforehand, a model could use its limited
state selectively. While prior work develops architectures, decay mechanisms
\citep{gu2023mamba, yang2024gated}, delta rules \citep{schlag2021linear}, and
larger states \citep{arora2024simple} to improve memory management, we ask a complementary question:
\textbf{\emph{How effectively do modern recurrent models select what information to retain from given context, if they receive a query beforehand?}}

\noindent We test a purely recurrent model, RWKV-7 7.2B, and a hybrid model,
Qwen3.5 0.8B, by placing a QA question either before
\textbf{(Question-Start, QS)} or after \textbf{(Question-End, QE)} a long context
containing relevant and irrelevant information
(Fig.~\ref{fig:qe-qs-input}). Although an early query should let the model retain
only relevant content, as argued by \cite{arora2024just}, off-the-shelf models recall less
under QS than QE on long contexts. Fine-tuning reverses this result and enables
selective memory: state analysis shows that models suppress updates on
irrelevant information and selectively write and erase when relevant content
arrives (Sec.~\ref{sec:mechanism}).

\noindent Our contributions are threefold: we show that an early query
\textbf{decreases} long-context recall in RWKV-7 7.2B and Qwen3.5 0.8B,
contrary to the expected selection advantage \citep{arora2024just}; demonstrate
that QS LoRA fine-tuning enables selective memory far beyond the training length
and pretrained context window; and identify hint reliability $\rho$ as a scalar
controlling the trade-off between selective and broad retention.
\section{Related Work}

\subsection{Linear recurrent architectures}

\begin{wrapfigure}{r}{0.54\textwidth}
  \vspace{-\baselineskip}
  \centering
  \begin{minipage}{0.96\linewidth}
    \input{assets/write_fig1}
  \end{minipage}
  \caption{Mean Qwen3.5 write strength before (left) and after (right) on
  question-start (QS ordering)
  fine-tuning. Rows indicate the target slot and columns the context index, so
  targets lie on the diagonal. Fine-tuning suppresses distractor writes,
  enabling selective recall (Sec.~\ref{sec:qs_ft}).}
  \label{fig:write_fig1}
\end{wrapfigure}
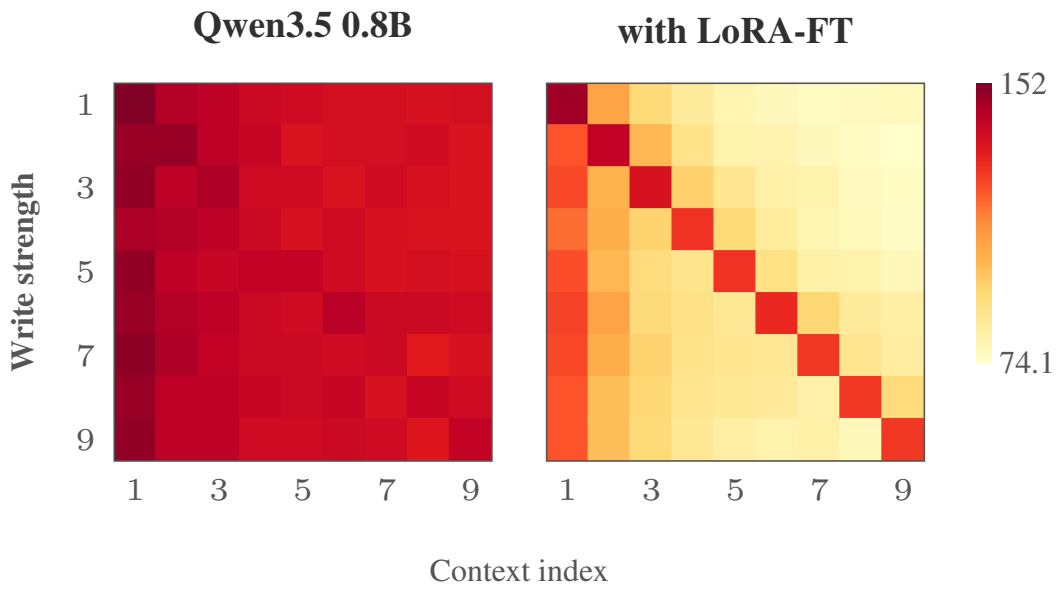

Linear attention \citep{katharopoulos2020transformers} replaces softmax
attention with a kernel product, enabling recurrence over a matrix state.
Modern variants combine input-dependent decay with the delta rule
\citep{schlag2021linear}, which overwrites the value associated with the current
key and admits scalable chunkwise-parallel computation
\citep{yang2024parallelizing}.

We study Gated DeltaNet \citep[GDN;][]{yang2025gated}, used in Qwen3.5
\citep{team2026qwen3}, and RWKV-7 \citep[Goose;][]{peng2025rwkv7}. GDN uses a
head-wise scalar gate and tied erase/replacement keys, yielding contractive
dynamics. RWKV-7 uses channel-wise gates and decoupled keys, increasing
expressivity but removing the contraction guarantee. We test whether these
architectural mechanisms produce selective memory in practice.

\subsection{Recall under a fixed state}

Fixed-state models trade constant per-token cost for lossy memory, raising
concerns about long-context recall
\citep{arora2024zoology,jelassi2024repeat,waleffe2024empirical,arora2024simple,chen2024stuffed, bick2025understanding}.
An advance query could mitigate this limitation by focusing the state on
relevant information \citep{arora2024just}; we test whether recurrent and hybrid
models exploit this opportunity.
\begin{wrapfigure}[15]{r}{0.5\textwidth}
\centering
\begin{minipage}{\linewidth}
\input{assets/fig_prompt_format}%
\end{minipage}
\caption{Question-end (QE) and question-start (QS) prompts, differing only in question position.}
\label{fig:qe-qs-input}
\end{wrapfigure}
\section{Method}

To study whether recurrent models can do better when they `know the
questions before the exam', we consider multi-document question answering (QA),
a setting in which the
model must identify relevant information within a provided context and use it to
generate an answer.

\subsection{QA with varied question positioning} \label{sec:prompt_format}

We compare two variants of a QA task: question-start (QS), where the question precedes the contexts, with question-end (QE), where it follows them. Both orderings use identical data, isolating question position (Fig.~\ref{fig:qe-qs-input}). Each input contains one target context that answers the question and $D$ distractors. Under QS, the model can identify and retain the target while reading; under QE, it does not yet know which information will be queried.

\noindent We construct inputs from SQuAD v1.1 \citep{rajpurkar-etal-2016-squad}, which contains approximately $20{,}000$ unique contexts with multiple question--answer pairs. Distractors are sampled without replacement from the same dataset and contain no questions. We randomly shuffle all contexts and the target position. Contexts average approximately 160 tokens, and we report the distractor count $D$ for each setting.

\begin{equation}
  \mathrm{Recall} =
  \frac{\lvert\, \mathrm{tokens}(\text{prediction}) \cap \mathrm{tokens}(\text{answer}) \,\rvert}
       {\lvert\, \mathrm{tokens}(\text{answer}) \,\rvert}.
\end{equation}

\noindent We report recall because fine-tuning produces shorter answers, making accuracy and F1 comparisons with more verbose untuned models misleading. Recall measures whether the prediction contains the answer tokens regardless of surrounding text. Because verbosity can inflate recall---echoing the context yields a score of 1---this metric favors untuned models and is conservative toward our fine-tuning gains; QS- and QE-tuned models have similar response lengths.

\subsection{Reading out the state update} \label{sec:state_logging}

\noindent We record the latent state after each token, average each metric over
layers and heads, and then over document tokens. Both models decompose their
updates into decay, erase, and write:
\begin{align}
\intertext{RWKV-7:}
S_t &= \underbrace{S_{t-1}\operatorname{diag}(w_t)}_{\text{decay}}
       {}- \underbrace{S_{t-1}\hat{k}_t\,(a_t \odot \hat{k}_t)^{\top}}_{\text{erase}}
       {}+ \underbrace{v_t \bar{k}_t^{\top}}_{\text{write}}
       \label{eq:rwkv7-state}\\
\intertext{Gated DeltaNet:}
S_t &= \underbrace{\alpha_t S_{t-1}}_{\text{decay}}
       {}- \underbrace{\alpha_t \beta_t\, S_{t-1} k_t k_t^{\top}}_{\text{erase}}
       {}+ \underbrace{\beta_t v_t k_t^{\top}}_{\text{write}}.
       \label{eq:gdn-state}
\end{align}

\begin{wraptable}{r}{0.51\textwidth}
\vspace{-\baselineskip}
\centering
\input{assets/tab_state_metrics}\caption{State metrics for the three operations in
Eqs.~\ref{eq:rwkv7-state} and \ref{eq:gdn-state}, plus state RMS.}
\label{tab:state-metrics}
\end{wraptable}

\noindent We measure each operator without $S_{t-1}$, isolating the update from
the existing state, and track the per-entry RMS of $S_t$
(Table~\ref{tab:state-metrics}). For decay, we report the norm of RWKV-7's
channel-wise gate and GDN's scalar $\alpha_t$. Heat maps average these
document-level values over examples.

\noindent These metrics summarize what the update retains, erases, and writes, while state RMS measures the memory remaining after all three operations.

\subsection{Variable hint reliability} \label{sec:hint_reliability}

QS fine-tuning over-specializes the model to retain only hinted information, sacrificing broader context retention. To balance selectivity and breadth, we combine both orderings in a dual-question prompt: a non-graded start question (the \emph{hint}), $D{+}1$ contexts, and a graded end question. The hint's reliability is controlled by $\rho$:

\begin{itemize}
\item \textbf{Easy} (fraction $\rho$): both questions are identical and refer to the same target, so the hint identifies the relevant evidence.
\item \textbf{Hard} (fraction $1-\rho$): distinct questions refer to different contexts in the block, making the hint a competing cue.
\end{itemize}

Easy prompts reward selective retention of hinted evidence, whereas Hard prompts reward broad retention because the target question appears only at the end. Mixing them uses $\rho$ to control the recurrent state's effective focus and avoids specialization to either behavior.
\section{Experimental Setup} \label{sec:exp_setup}

\subsection{Models}
We study two open-source delta-rule architectures: the purely recurrent \textbf{RWKV-7 (7.2B)} \citep{peng2025rwkv7}, which processes tokens with constant memory and compute using a fixed-size state, and the hybrid \textbf{Qwen3.5 (0.8B)} \citep{qwen3techreport2025, team2026qwen3}, which interleaves gated-DeltaNet and full-attention layers in a 3:1 ratio.

\subsection{Fine-Tuning via Low-Rank Adaptation (LoRA)}
We fine-tune linear-layer LoRA adapters for each model under QS and QE using matched hyperparameters (Table~\ref{tab:lora-hparams}). RWKV-7 is trained with $D \in \{0,25,50\}$ distractors (approximately 200, 4{,}100, and 8{,}100 tokens), spanning zero, half, and all of its context window. Qwen3.5 is trained with $D=240$ (approximately 38k tokens), the maximum fitting our hardware and well below its 262k-token context window.

\subsection{Evaluation}
We evaluate untuned and fine-tuned models identically across distractor counts both below and above those used in training, testing length generalization. At each count, we score 2{,}000 examples using greedy decoding.
\section{Results} \label{sec:results}
\subsection{Untuned models do not exploit an early query} \label{sec:base_models}

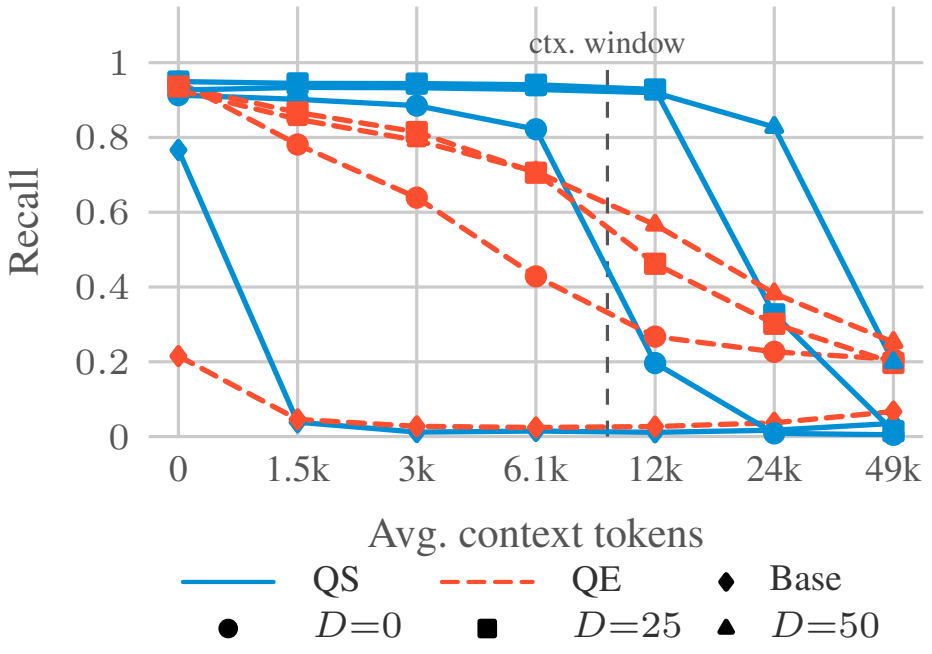
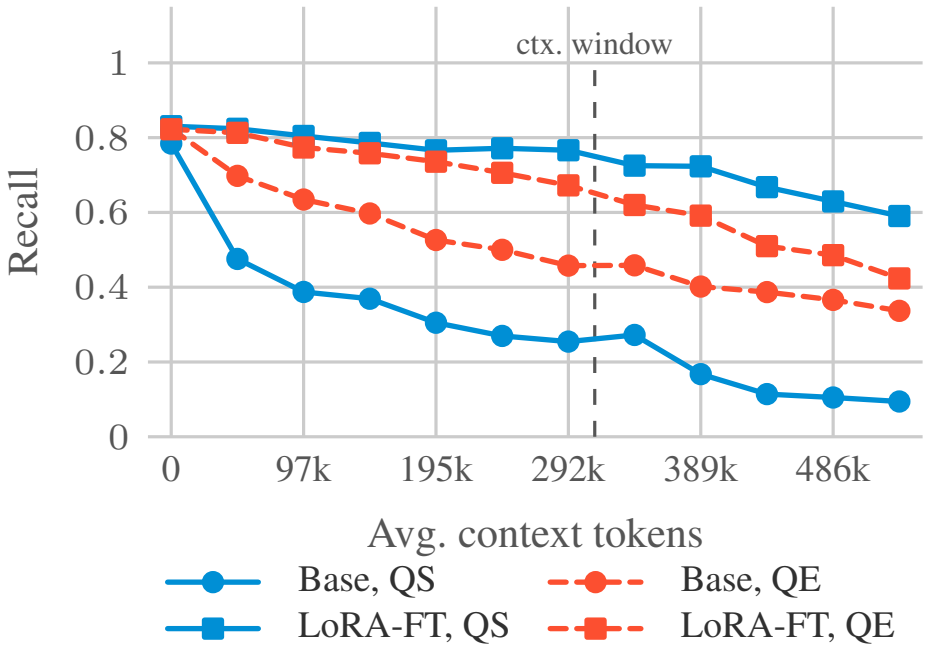
\begin{figure}[t]
  \centering
  \begin{subfigure}[t]{0.48\textwidth}
    \centering
    \input{assets/rwkv_recall_tokencount}
    \caption{RWKV-7 7.2B}
    \label{fig:rwkv_recall}
  \end{subfigure}
  \hfill
  \begin{subfigure}[t]{0.48\textwidth}
    \centering
    \input{assets/qwen_recall_tokencount}
    \caption{Qwen3.5 0.8B}
    \label{fig:qwen_recall}
  \end{subfigure}
  \caption{SQuAD recall under QS and QE for untuned and fine-tuned models. Dashed vertical lines mark pretrained context windows. In (a), $D$ is the distractor count in the fine-tuning data (0/25/50, $\sim$0.2k/4.1k/8.1k tokens); Qwen3.5 in (b) is tuned at $D{=}240$ only.}
\end{figure}

Presenting the query first should facilitate selection and improve recall \citep{arora2024just}. Instead, QS underperforms QE on long contexts in every untuned setting except RWKV-7 with no distractors (Figs.~\ref{fig:qwen_recall} and \ref{fig:rwkv_recall}). For RWKV-7, the QS deficit appears at short contexts and persists as distractors increase. Qwen3.5 shows the same ordering throughout: QS drops steeply with the first distractors, while QE declines gradually. Thus, neither model exhibits query-conditioned selective memory out of the box; an early query instead impairs recall.

Because fixed-state architectures can in principle support selective compression, we attribute this failure to training rather than architecture, consistent with \citet{chen2024stuffed}. It is also not explained solely by the unfamiliar QS format: after matched adaptation to QS and QE, QS becomes superior (Sec.~\ref{sec:qs_ft}).

We hypothesize that the initial query decays from the untuned model's state before the context ends. After QS tuning, distractor writes remain suppressed while the target is recognized (Fig.~\ref{fig:write_fig1}), implying that the query persists; the abrupt failure beyond the trained length provides further evidence (Sec.~\ref{sec:qs_ft}).

\subsection{How memory selectivity arises} \label{sec:mechanism}

\begin{figure}[t]
  \centering
  \input{assets/state_tuned_reduced}
  \caption{Mean per-document state RMS and write strength before and after
  fine-tuning. Within each panel, rows indicate the target slot
  and columns the context index; the target lies on the diagonal. Scales are
  shared per metric. Only QS fine-tuning creates structure: distractor writes
  are suppressed, making distractor updates nearly no-ops. The full four-metric
  read-out, including the decay gate and erase rows, is given in
  Fig.~\ref{fig:state_heatmaps_tuned_full} in
  Appendix~\ref{app:state_tuned_full}.}
  \label{fig:state_heatmaps_tuned}
\end{figure}

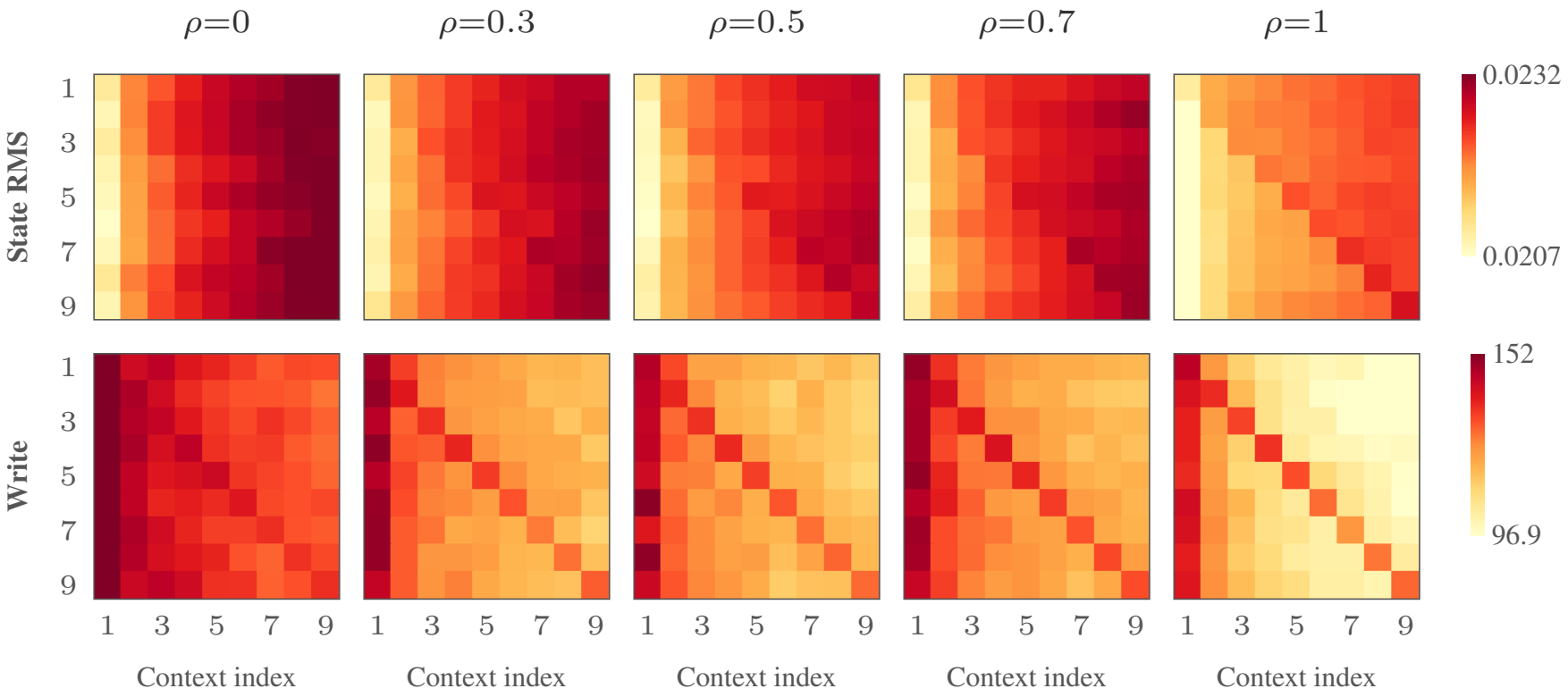
\begin{figure}[t]
  \centering
  \input{assets/state_easy_reduced}
  \caption{Mean Qwen3.5 state RMS and write strength across Easy/Hard mixtures
  ($\rho{=}0\to1$, $D{=}8$). Axes follow
  Fig.~\ref{fig:state_heatmaps_tuned}, with scales shared by row. As Easy data
  increase, distractor writes decrease while target writes remain
  stable. Selectivity therefore
  arises mainly by suppressing distractors rather than amplifying the target.
  The full four-metric read-out, including the decay gate and erase rows, is
  given in Fig.~\ref{fig:state_heatmaps_easy_full} in
  Appendix~\ref{app:state_easy_full}.}
  \label{fig:state_heatmaps_easy}
\end{figure}

QS fine-tuning makes state updates depend on the initial query
(Fig.~\ref{fig:state_heatmaps_tuned}). Under QE, state RMS grows regardless of
target position and update metrics remain unstructured. Under QS, the state
remains small until the target appears and then increases sharply: decay and
erase are weak on distractors but change at the target
(Appendix~\ref{app:state_tuned_full}), while write strength
similarly peaks there. Thus, all three update components become query-dependent,
but only after QS fine-tuning. In Qwen3.5, distractors are written $31\%$ less
and erased $26\%$ less than the target, while retention is $2.0\%$ higher;
untuned and QE-tuned panels vary by at most $0.4\%$.
RWKV-7 shows the same pattern more weakly, with $5.0\%$ less writing and
$1.1\%$ more retention on distractors.

Variable hint reliability clarifies the mechanism
(Fig.~\ref{fig:state_heatmaps_easy}). Target write strength remains nearly
constant across mixtures ($\approx135$), while distractor writing decreases as
hints become more reliable. Erasure follows the same trend, and retention shifts
more modestly (Appendix~\ref{app:state_easy_full}). Selectivity therefore comes
primarily from writing distractors less, not strengthening target writes.

Without reliable hints, the model writes contexts nearly indiscriminately,
producing a broad, query-agnostic memory that becomes ``state-stuffed.'' Reliable
hints instead suppress distractor updates and focus the state on relevant
information.

\subsection{Benefits of Selective Memory} \label{sec:qs_ft}

For RWKV-7, QS fine-tuning substantially outperforms both the untuned and
QE-tuned models. Recall remains above 0.91 through 64 distractors, and the model
trained on 50 distractors achieves 0.83 at 128, versus 0.38 under QE. We
attribute QE's gradual decline to ``state stuffing,''\footnote{The model greedily
fills its state with information.} which QS avoids by
suppressing distractor writes. The advantage grows with training length: models
trained on 25 or 50 distractors perform best and retain recall beyond the
pretrained context window.

\begin{wrapfigure}[28]{r}{0.36\textwidth}
  \vspace{-\baselineskip}
  \centering
  \input{assets/rho_3panel_vert_tokencount}
  \caption{Qwen3.5 recall under Easy and Hard evaluation for the $\rho{=}0.3$
  mixture and the pure-Easy ($\rho{=}1$) and pure-Hard ($\rho{=}0$) baselines.
  Top/middle: recall by setting; bottom: their average.}
  \label{fig:qsqe-3plot}
\end{wrapfigure}
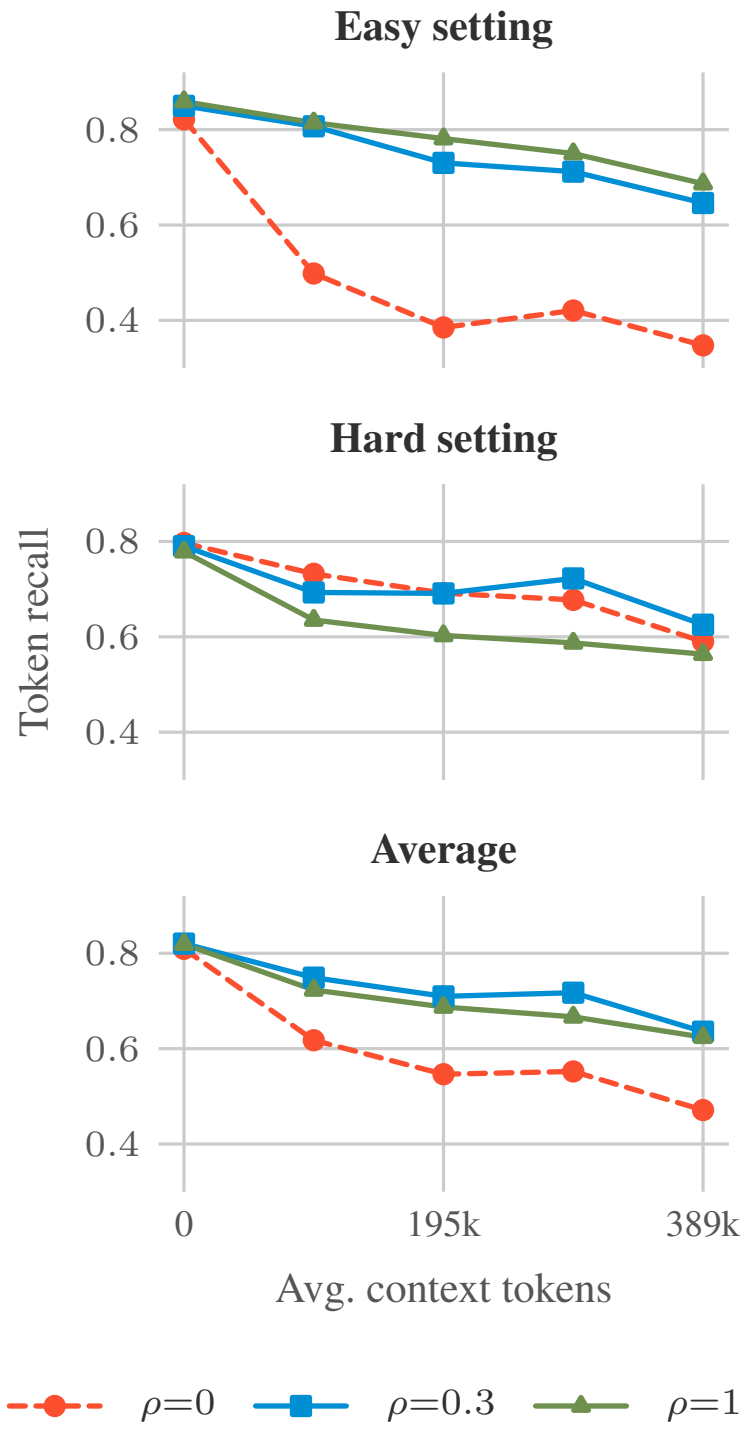

Qwen3.5 shows the same reversal: QS changes from the weakest to the strongest
setting. QS- and QE-tuned models perform similarly on short contexts but diverge
as length increases, demonstrating that filtering generalizes beyond the
training range. Although trained on only 240 distractors ($\sim$38k tokens), the
QS model remains effective at 2{,}816 distractors ($\sim$450k tokens), beyond
the 262k-token pretrained window. It retains 71\% of its single-document recall
(0.59 vs.\ 0.83), compared with 12\% for the untuned model (0.09 vs.\ 0.78).

QE recall declines gradually with context length, whereas QS eventually
collapses abruptly to zero. This likely marks the point at which the model loses
the initial query and can no longer apply its learned filter.

\subsection{$\rho$ controls the selectivity/breadth trade-off} \label{subsec:qsqe}

We sweep $\rho \in \{0,0.1,0.3,0.5,0.7,0.9,1\}$ to measure the
selectivity--breadth trade-off (Appendix~\ref{app:dual_cue}).
Figure~\ref{fig:qsqe-3plot} compares the representative $\rho{=}0.3$ mixture
with the pure baselines. With only $30\%$ Easy data, the mixture nearly matches
the pure-Easy model on Easy prompts at 2{,}048 distractors (0.65 vs.\ 0.69),
while the pure-Hard model collapses to 0.35. The mixture also surpasses the
pure-Hard model on Hard prompts: 0.72 vs.\ 0.68 at 1{,}536 distractors and 0.63
vs.\ 0.59 at 2{,}048. Thus, selective write suppression is data-efficient and
can improve even broad retention.

Easy prompts also control for question proximity: the graded question appears
both initially and immediately before generation. Because the pure-Hard model
still fails while hint-trained models succeed, the gain requires exploiting the
hint during reading rather than merely placing it near the answer.

\section{Conclusion}

Untuned recurrent and hybrid models recall less when a question precedes a long
context than when it follows, contrary to the expectation that early queries
enable selective memory. Lightweight QS LoRA fine-tuning installs this ability,
generalizing beyond the training length and, for Qwen3.5 0.8B, beyond the
pretrained context window. State analysis shows that writing, erasing, and decay
become query-dependent. Varying hint reliability during training further
provides a controllable trade-off between selective and broad retention.

\clearpage
\bibliographystyle{apalike}
\bibliography{references}

\clearpage
\appendix

\section{Limitations}
This paper has several limitations. First, we evaluate performance on only a single question-answering task, which limits the generalizability of our findings to other tasks and domains. Second, our experiments include only two models, so the results may not extend to other architectures or model families. Third, we measure only recall on the question-answering task; therefore, our evaluation does not capture other important aspects of performance, such as precision, overall correctness, or response quality. Finally, all fine-tuning experiments are restricted to low-rank adapters, and the findings may not apply to full-parameter fine-tuning or other adaptation methods.

\section{Finetuning Hyperparameters}
The finetuning hyperparameters are given in Tab.~\ref{tab:lora-hparams}.

\begin{table}[t]
\centering
\input{assets/tab_lora_hparams}\caption{LoRA fine-tuning hyperparameters.}
\label{tab:lora-hparams}
\end{table}

\section{Full State Read-Out Before and After Fine-Tuning}\label{app:state_tuned_full}

Fig.~\ref{fig:state_heatmaps_tuned_full} shows the complete four-metric state
read-out before and after fine-tuning, extending the state RMS and write rows
of Fig.~\ref{fig:state_heatmaps_tuned} with the decay gate and erase rows. In
the QS-fine-tuned models, the decay gate retains more and the erase operator is
weaker on distractor context, mirroring the write suppression shown in the main
text.

\begin{figure}[t]
  \centering
  \input{assets/state_tuned}
  \caption{Mean per-document state metrics before and after fine-tuning: state
  RMS, decay gate, erase, and write. Axes as in
  Fig.~\ref{fig:state_heatmaps_tuned}, whose state RMS and write rows are the
  ones shown there; scales are shared per metric.}
  \label{fig:state_heatmaps_tuned_full}
\end{figure}

\section{Full State Read-Out Across Hint-Reliability Mixtures}\label{app:state_easy_full}

\begin{figure}[t]
  \centering
  \input{assets/state_easy}
  \caption{Mean Qwen3.5 state metrics across Easy/Hard mixtures
  ($\rho{=}0\to1$, $D{=}8$): state RMS, decay gate, erase, and write. Axes
  follow Fig.~\ref{fig:state_heatmaps_tuned}, with scales shared by row. The
  state RMS and write rows are the ones shown in
  Fig.~\ref{fig:state_heatmaps_easy}.}
  \label{fig:state_heatmaps_easy_full}
\end{figure}
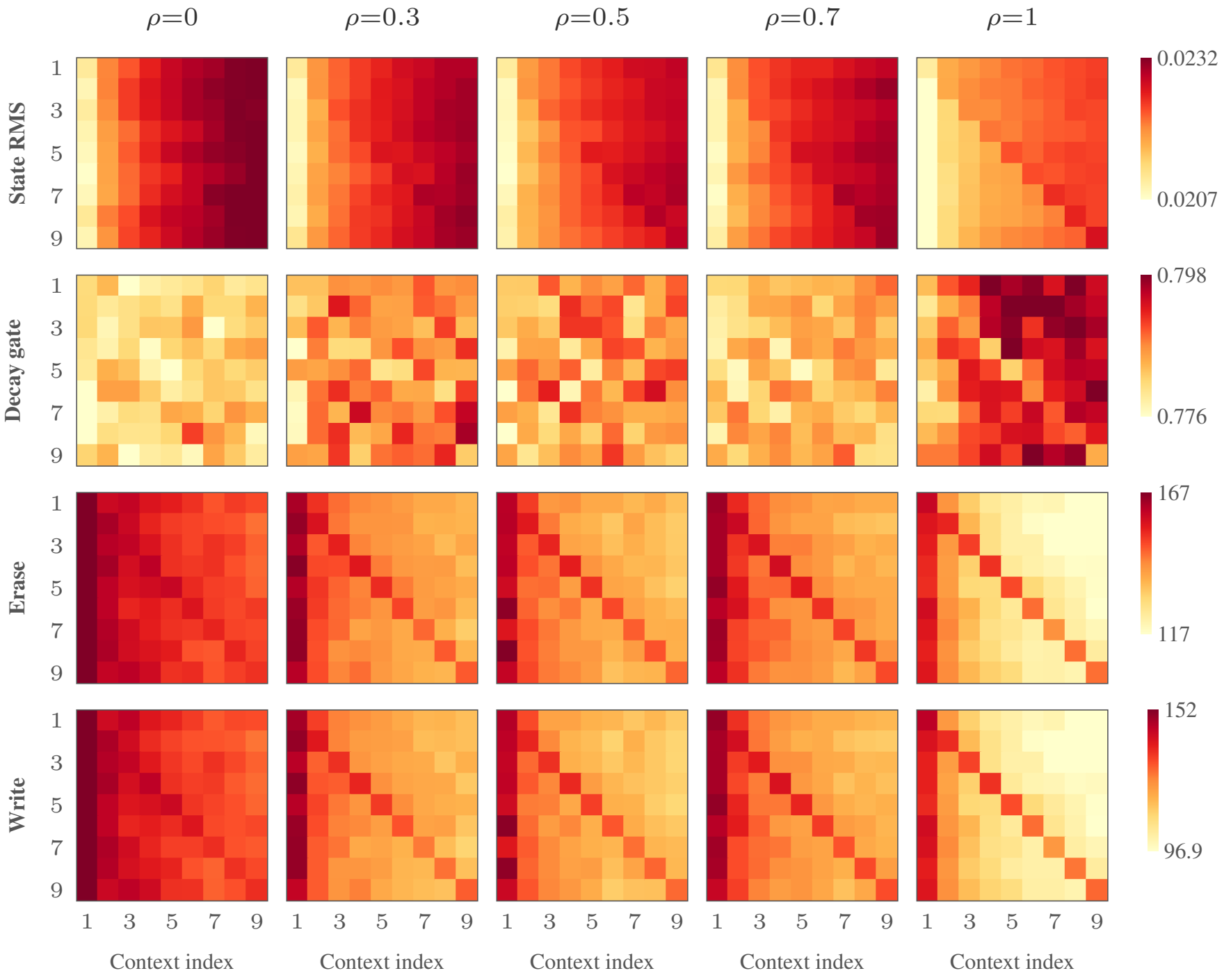

Fig.~\ref{fig:state_heatmaps_easy_full} shows the complete four-metric state
read-out across the Easy/Hard training mixtures, extending the state RMS and
write rows of Fig.~\ref{fig:state_heatmaps_easy} with the decay gate and erase
rows. The erase operator follows the same trend as the write strength,
decreasing on distractors as hints become more reliable, while the retention
gate $\alpha_t$ shifts in the same direction but more modestly.

\section{Dual-Question Mixing Sweep ($\rho$)}\label{app:dual_cue}

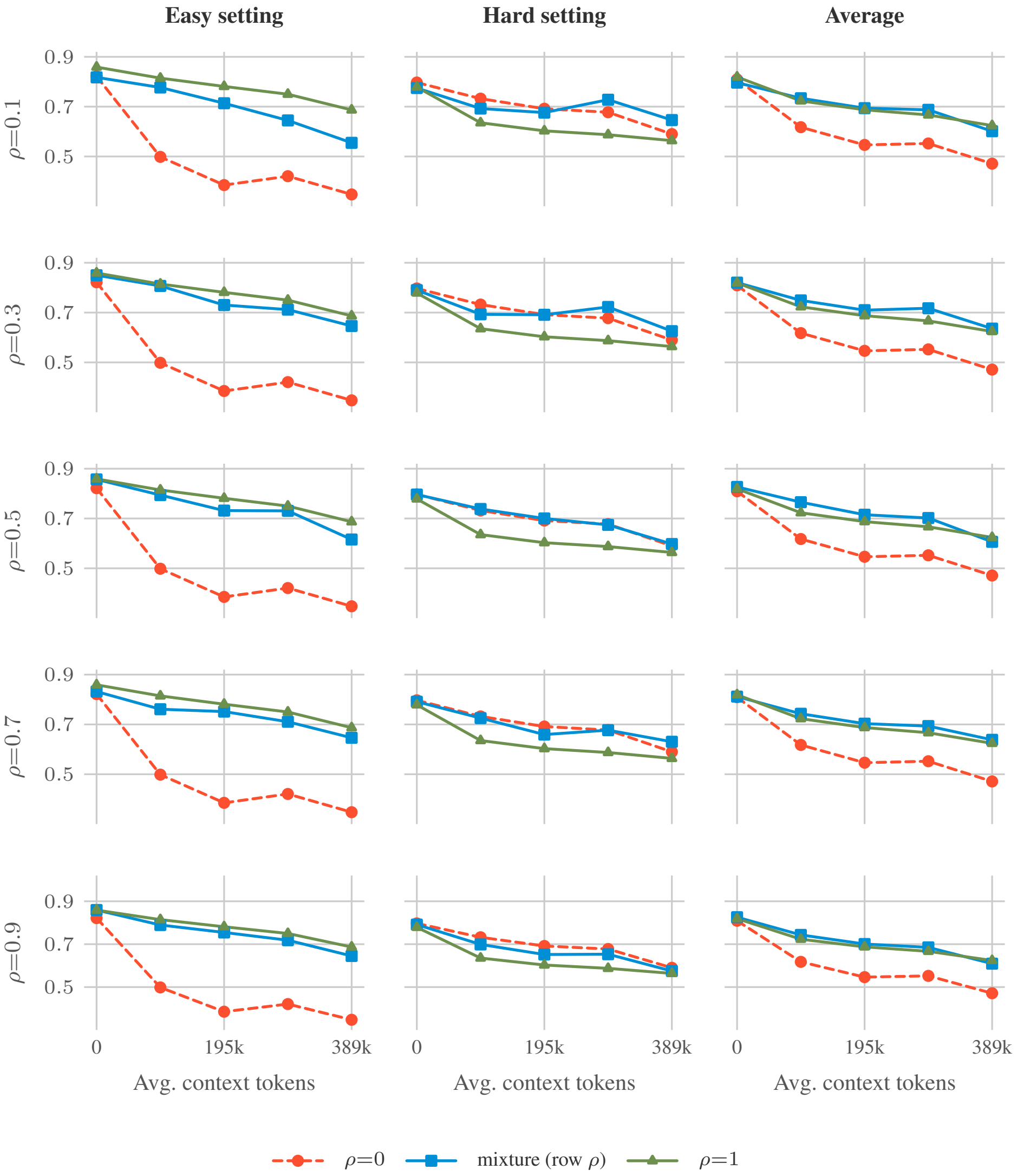
\begin{figure}[t]
  \centering
  \input{assets/rho_sweep_tokencount}
  \caption{Full Easy/Hard training sweep on SQuAD. Each row shows one mixture (blue) against the two fixed pure-regime baselines, 100\% Easy ($\rho{=}1$, green) and 100\% Hard ($\rho{=}0$, red); columns give recall on the Easy setting (left), the Hard setting (middle), and their average (right) vs.\ distractor count. Rows top to bottom: $\rho = 0.1,\,0.3,\,0.5,\,0.7,\,0.9$ (Easy fraction increasing). Every mixture avoids the pure-Hard collapse on the Easy setting and stays in the upper band of both panels.}
  \label{fig:lora-regimes}
\end{figure}

The complete $\rho$ sweep underlying the result in Sec.~\ref{subsec:qsqe},
see Fig.~\ref{fig:lora-regimes}. Each row is one training mixture (blue) drawn against the two
fixed pure-regime baselines: 100\% Easy ($\rho{=}1$, green) and 100\% Hard ($\rho{=}0$,
red). The three columns evaluate it on the Easy setting, the Hard setting, and their
average, as a function of distractor count. The trend is monotone and consistent. Every
mixture avoids the pure-Hard collapse on the Easy setting and tracks the pure-Easy model
closely there, while remaining at or above the pure-Hard model on the Hard setting. As a
result each mixture sits in the upper band of both panels, whereas each pure baseline
fails badly in exactly one. Averaged over distractor counts, overall recall is maximized
by a Hard-leaning mixture best near $\rho{=}0.3$.

\end{document}

%% file: assets/style.tex
\usepackage{pgfplots}
\pgfplotsset{compat=1.16}
\usepgfplotslibrary{groupplots}
\usetikzlibrary{backgrounds, calc}

\definecolor{fteBg}{HTML}{F0F0F0}     %
\definecolor{fteGrid}{HTML}{CBCBCB}   %
\definecolor{fteTick}{HTML}{555555}   %
\definecolor{fteText}{HTML}{303030}   %
\definecolor{fteBlue}{HTML}{008FD5}
\definecolor{fteRed}{HTML}{FC4F30}
\definecolor{fteYellow}{HTML}{E5AE38}
\definecolor{fteGreen}{HTML}{6D904F}
\definecolor{fteGrey}{HTML}{8B8B8B}
\definecolor{ftePurple}{HTML}{810F7C}

\tikzset{
  fteframe/.style={},
}

\pgfplotsset{
  fte/.style={
    width=\columnwidth, height=0.66\columnwidth,
    axis background/.style={fill=white},
    axis line style={draw=none},
    tick style={draw=none},
    grid=major,
    major grid style={fteGrid, line width=0.6pt},
    axis on top=false,
    tick label style={font=\scriptsize, color=fteTick},
    label style={font=\footnotesize, color=fteTick},
    title style={font=\footnotesize\bfseries, color=fteText, yshift=-1pt},
    legend cell align=left,
    legend style={font=\scriptsize, text=fteText, draw=none, fill=none,
                  inner sep=1pt, row sep=-1.5pt, column sep=5pt},
    every axis plot/.append style={line width=1.0pt, mark size=1.6pt,
                                   line cap=round, line join=round},
  },
  qs/.style={fteBlue, mark options={fill=fteBlue, draw=fteBlue}},
  qe/.style={fteRed, densely dashed,
             mark options={fill=fteRed, draw=fteRed, solid}},
  hard/.style={fteRed, densely dashed, mark=*,
               mark options={fill=fteRed, draw=fteRed, solid}},
  mix/.style={fteBlue, mark=square*, mark options={fill=fteBlue, draw=fteBlue}},
  easy/.style={fteGreen, mark=triangle*,
               mark options={fill=fteGreen, draw=fteGreen}},
}

\tikzset{
  ctxline/.style={fteTick, dashed, line width=0.6pt},
  ctxlabel/.style={font=\tiny, color=fteTick, inner sep=1.5pt},
}

\pgfplotsset{
  colormap={YlOrRd}{
    rgb255=(255,255,204) rgb255=(255,237,160) rgb255=(254,217,118)
    rgb255=(254,178,76)  rgb255=(253,141,60)  rgb255=(252,78,42)
    rgb255=(227,26,28)   rgb255=(189,0,38)    rgb255=(128,0,38)},
}

\pgfplotsset{
  colormap={RdBu}{
    rgb255=(5,48,97)     rgb255=(33,102,172) rgb255=(67,147,195)
    rgb255=(146,197,222) rgb255=(209,229,240) rgb255=(247,247,247)
    rgb255=(253,219,199) rgb255=(244,165,130) rgb255=(214,96,77)
    rgb255=(178,24,43)   rgb255=(103,0,31)},
}

\pgfplotsset{
  heatmap/.style={
    colormap name=YlOrRd,
    enlargelimits=false,
    axis on top,
    grid=none,
    scale only axis,
    xmin=0.5, xmax=9.5, ymin=0.5, ymax=9.5,
    y dir=reverse,
    xtick={1,3,5,7,9}, ytick={1,3,5,7,9},
    axis line style={fteTick, line width=0.3pt},
    tick style={draw=none},
    tick label style={font=\tiny, color=fteTick},
    label style={font=\tiny, color=fteTick},
    title style={font=\scriptsize\bfseries, color=fteText, yshift=-2pt},
  },
  hmbar/.style={
    width=0.10cm,
    y dir=normal,
    tick style={draw=none},
    axis line style={draw=none},
    yticklabel style={font=\tiny, color=fteTick, xshift=-2pt},
    scaled y ticks=false,
    ylabel style={font=\tiny, color=fteTick},
  },
}

\newlength{\hmpw}
\newcommand{\hmrow}[1]{\textbf{#1}}
\tikzset{
  hmdivide/.style={draw=fteTick, line width=0.5pt},
  hmgroup/.style={font=\scriptsize\bfseries, color=fteText, inner sep=1pt},
}

%% file: assets/write_fig1.tex
\begin{tikzpicture}[fteframe]
\begin{groupplot}[group style={group name=hmg, group size=2 by 1,
    horizontal sep=0.05\columnwidth, vertical sep=0.02\columnwidth,
    x descriptions at=edge bottom, y descriptions at=edge left},
  heatmap, width=0.345\columnwidth, height=0.345\columnwidth,
  ylabel={\hmrow{Write strength}}]
\nextgroupplot[point meta min=74.1, point meta max=152, title={Qwen3.5 0.8B}]
\addplot[matrix plot*, point meta=explicit, mesh/cols=9] coordinates {(1,1) [152] (2,1) [144] (3,1) [142] (4,1) [139] (5,1) [138] (6,1) [137] (7,1) [137] (8,1) [136] (9,1) [137] (1,2) [148] (2,2) [148] (3,2) [142] (4,2) [140] (5,2) [135] (6,2) [137] (7,2) [137] (8,2) [138] (9,2) [135] (1,3) [149] (2,3) [142] (3,3) [145] (4,3) [138] (5,3) [138] (6,3) [135] (7,3) [138] (8,3) [136] (9,3) [135] (1,4) [145] (2,4) [144] (3,4) [142] (4,4) [139] (5,4) [136] (6,4) [138] (7,4) [136] (8,4) [135] (9,4) [135] (1,5) [149] (2,5) [142] (3,5) [140] (4,5) [141] (5,5) [141] (6,5) [138] (7,5) [136] (8,5) [137] (9,5) [136] (1,6) [148] (2,6) [144] (3,6) [142] (4,6) [139] (5,6) [138] (6,6) [143] (7,6) [139] (8,6) [139] (9,6) [138] (1,7) [150] (2,7) [145] (3,7) [141] (4,7) [139] (5,7) [139] (6,7) [138] (7,7) [139] (8,7) [133] (9,7) [136] (1,8) [148] (2,8) [142] (3,8) [142] (4,8) [140] (5,8) [139] (6,8) [140] (7,8) [136] (8,8) [140] (9,8) [138] (1,9) [149] (2,9) [142] (3,9) [142] (4,9) [138] (5,9) [138] (6,9) [139] (7,9) [138] (8,9) [134] (9,9) [141]};
\nextgroupplot[point meta min=74.1, point meta max=152, title={with LoRA-FT}, colorbar right, colorbar style={hmbar, height=0.2553\columnwidth, ytick={74.1,152}, yticklabels={74.1,152}}]
\addplot[matrix plot*, point meta=explicit, mesh/cols=9] coordinates {(1,1) [147] (2,1) [107] (3,1) [92.9] (4,1) [84.8] (5,1) [80.3] (6,1) [77.7] (7,1) [76.1] (8,1) [77] (9,1) [77.3] (1,2) [122] (2,2) [141] (3,2) [102] (4,2) [88.8] (5,2) [80.7] (6,2) [80.5] (7,2) [77.7] (8,2) [76.2] (9,2) [74.1] (1,3) [124] (2,3) [103] (3,3) [136] (4,3) [95.7] (5,3) [87.1] (6,3) [82.4] (7,3) [81] (8,3) [76.8] (9,3) [76.4] (1,4) [118] (2,4) [104] (3,4) [94.9] (4,4) [128] (5,4) [93.1] (6,4) [84.5] (7,4) [79.7] (8,4) [77.6] (9,4) [75.2] (1,5) [123] (2,5) [102] (3,5) [92] (4,5) [88] (5,5) [128] (6,5) [90] (7,5) [82] (8,5) [81.2] (9,5) [78.3] (1,6) [125] (2,6) [107] (3,6) [92.6] (4,6) [89.3] (5,6) [86.4] (6,6) [130] (7,6) [93.8] (8,6) [85] (9,6) [83] (1,7) [124] (2,7) [104] (3,7) [95.2] (4,7) [88.6] (5,7) [87.3] (6,7) [86.7] (7,7) [127] (8,7) [87.8] (9,7) [83.6] (1,8) [122] (2,8) [100] (3,8) [93.6] (4,8) [87.7] (5,8) [86] (6,8) [85.1] (7,8) [81.6] (8,8) [127] (9,8) [92.3] (1,9) [122] (2,9) [100] (3,9) [93.1] (4,9) [86.3] (5,9) [83] (6,9) [81.1] (7,9) [82.4] (8,9) [77.8] (9,9) [127]};
\end{groupplot}
\node[anchor=north, yshift=-15pt, font=\tiny, color=fteTick] at ($(hmg c1r1.south)!0.5!(hmg c2r1.south)$) {Context index};
\end{tikzpicture}

%% file: assets/fig_prompt_format.tex
\resizebox{\columnwidth}{!}{%
\begin{minipage}{\columnwidth}
\centering

\begin{minipage}[t]{0.49\linewidth}
\begin{tcolorbox}[
    enhanced,
    colback=white,
    colframe=black,
    coltitle=black,
    boxrule=0.5pt,
    arc=0pt,
    width=\linewidth,
    left=3pt,
    right=3pt,
    top=3pt,
    bottom=3pt,
    halign=left,
    title=\textbf{QE Input},
    attach boxed title to top left={xshift=4pt,yshift=-1.5mm},
    boxed title style={
        colback=white,
        colframe=white,
        boxrule=0pt,
        left=1pt,
        right=1pt
    },
    fonttitle=\scriptsize\normalfont
]
\raggedright\ttfamily\scriptsize
\textbf{instruction:} Answer using the context.

\vspace{1mm}

\textbf{contexts:} Broncos beat Panthers in...

\textbf{contexts:} Paris has the Eiffel Tower...

\textbf{contexts:} Plants use sunlight...

\vspace{1mm}

{\setlength{\fboxsep}{2pt}%
\colorbox{black!8}{%
\parbox{\dimexpr\linewidth-2\fboxsep\relax}{%
\raggedright\ttfamily\scriptsize\bfseries
question: Which team represented the AFC?
}}}

\vspace{1mm}

\textbf{response:}
\end{tcolorbox}

\vspace{2mm}

\begin{tcolorbox}[
    enhanced,
    colback=white,
    colframe=black,
    coltitle=black,
    boxrule=0.5pt,
    arc=0pt,
    width=0.82\linewidth,
    left=3pt,
    right=3pt,
    top=3pt,
    bottom=3pt,
    halign=left,
    title=\textbf{Desired Answer},
    attach boxed title to top left={xshift=4pt,yshift=-1.5mm},
    boxed title style={
        colback=white,
        colframe=white,
        boxrule=0pt,
        left=1pt,
        right=1pt
    },
    fonttitle=\scriptsize\normalfont
]
\raggedright\ttfamily\scriptsize
Denver Broncos
\end{tcolorbox}
\end{minipage}
\hfill
\begin{minipage}[t]{0.49\linewidth}
\begin{tcolorbox}[
    enhanced,
    colback=white,
    colframe=black,
    coltitle=black,
    boxrule=0.5pt,
    arc=0pt,
    width=\linewidth,
    left=3pt,
    right=3pt,
    top=3pt,
    bottom=3pt,
    halign=left,
    title=\textbf{QS Input},
    attach boxed title to top left={xshift=4pt,yshift=-1.5mm},
    boxed title style={
        colback=white,
        colframe=white,
        boxrule=0pt,
        left=1pt,
        right=1pt
    },
    fonttitle=\scriptsize\normalfont
]
\raggedright\ttfamily\scriptsize
\textbf{instruction:} Answer using the context.

\vspace{1mm}

{\setlength{\fboxsep}{2pt}%
\colorbox{black!8}{%
\parbox{\dimexpr\linewidth-2\fboxsep\relax}{%
\raggedright\ttfamily\scriptsize\bfseries
question: Which team represented the AFC?
}}}

\vspace{1mm}

\textbf{contexts:} Broncos beat Panthers in...

\textbf{contexts:} Paris has the Eiffel Tower...

\textbf{contexts:} Plants use sunlight...

\vspace{1mm}

\textbf{response:}
\end{tcolorbox}

\vspace{2mm}

\begin{tcolorbox}[
    enhanced,
    colback=white,
    colframe=black,
    coltitle=black,
    boxrule=0.5pt,
    arc=0pt,
    width=0.82\linewidth,
    left=3pt,
    right=3pt,
    top=3pt,
    bottom=3pt,
    halign=left,
    title=\textbf{Desired Answer},
    attach boxed title to top left={xshift=4pt,yshift=-1.5mm},
    boxed title style={
        colback=white,
        colframe=white,
        boxrule=0pt,
        left=1pt,
        right=1pt
    },
    fonttitle=\scriptsize\normalfont
]
\raggedright\ttfamily\scriptsize
Denver Broncos
\end{tcolorbox}
\end{minipage}

\end{minipage}
}%

%% file: assets/tab_state_metrics.tex
\footnotesize
\setlength{\tabcolsep}{4pt}
\renewcommand{\arraystretch}{1.15}
\begin{tabular}{lcc}
\toprule
& \textbf{RWKV-7} & \textbf{Gated DeltaNet} \\
\midrule
State RMS & $\lVert S_t\rVert_F/\sqrt{KV}$ & $\lVert S_t\rVert_F/\sqrt{KV}$ \\
Decay     & $\lVert\operatorname{diag}(w_t)\rVert_F$ & $\alpha_t$ \\
Erase     & $\lVert \hat{k}_t\,(a_t \odot \hat{k}_t)^{\top}\rVert_F$
          & $\lVert \alpha_t \beta_t\, k_t k_t^{\top}\rVert_F$ \\
Write     & $\lVert v_t \bar{k}_t^{\top}\rVert_F$
          & $\lVert \beta_t v_t k_t^{\top}\rVert_F$ \\
\bottomrule
\end{tabular}%

%% file: assets/rwkv_recall_tokencount.tex
\begin{tikzpicture}[fteframe]
\begin{axis}[fte, xlabel={Avg.\ context tokens}, ylabel={Recall},
  xmin=-0.25, xmax=6.25, ymin=0, ymax=1.15,
  xtick={0,1,2,3,4,5,6}, xticklabels={0,1.5k,3k,6.1k,12k,24k,49k},
  ytick={0,0.2,0.4,0.6,0.8,1.0},
  legend style={at={(0.5,-0.26)}, anchor=north,
                legend columns=3}]
\draw[ctxline] (axis cs:3.6,0) -- (axis cs:3.6,1);
\node[ctxlabel, anchor=south] at (axis cs:3.6,1) {ctx.\ window};
\addplot[qs, mark=diamond*, forget plot] coordinates {(5.17464e-05,0.7665) (1.00004,0.0385) (2.00003,0.0119) (3.00002,0.0148) (4.00001,0.0113) (5,0.0170) (5.99999,0.0353)};
\addplot[qe, mark=diamond*, forget plot] coordinates {(5.17464e-05,0.2152) (1.00004,0.0460) (2.00003,0.0274) (3.00002,0.0244) (4.00001,0.0268) (5,0.0369) (5.99999,0.0668)};
\addplot[qs, mark=*, forget plot] coordinates {(5.17464e-05,0.9132) (1.00004,0.9020) (2.00003,0.8852) (3.00002,0.8220) (4.00001,0.1966) (5,0.0086) (5.99999,0.0047)};
\addplot[qe, mark=*, forget plot] coordinates {(5.17464e-05,0.9493) (1.00004,0.7811) (2.00003,0.6390) (3.00002,0.4284) (4.00001,0.2674) (5,0.2266) (5.99999,0.2068)};
\addplot[qs, mark=square*, forget plot] coordinates {(5.17464e-05,0.9495) (1.00004,0.9446) (2.00003,0.9441) (3.00002,0.9410) (4.00001,0.9283) (5,0.3269) (5.99999,0.0144)};
\addplot[qe, mark=square*, forget plot] coordinates {(5.17464e-05,0.9363) (1.00004,0.8669) (2.00003,0.8145) (3.00002,0.7057) (4.00001,0.4622) (5,0.3016) (5.99999,0.1969)};
\addplot[qs, mark=triangle*, forget plot] coordinates {(5.17464e-05,0.9266) (1.00004,0.9338) (2.00003,0.9330) (3.00002,0.9283) (4.00001,0.9196) (5,0.8278) (5.99999,0.1988)};
\addplot[qe, mark=triangle*, forget plot] coordinates {(5.17464e-05,0.9264) (1.00004,0.8488) (2.00003,0.7919) (3.00002,0.7083) (4.00001,0.5665) (5,0.3827) (5.99999,0.2524)};
\addlegendimage{qs, mark=none, line width=0.8pt}
\addlegendentry{QS}
\addlegendimage{qe, mark=none, line width=0.8pt}
\addlegendentry{QE}
\addlegendimage{only marks, mark=diamond*, black, mark size=1.35pt}
\addlegendentry{Base}
\addlegendimage{only marks, mark=*, black, mark size=1.35pt}
\addlegendentry{$D{=}0$}
\addlegendimage{only marks, mark=square*, black, mark size=1.35pt}
\addlegendentry{$D{=}25$}
\addlegendimage{only marks, mark=triangle*, black, mark size=1.35pt}
\addlegendentry{$D{=}50$}
\end{axis}
\end{tikzpicture}

%% file: assets/qwen_recall_tokencount.tex
\begin{tikzpicture}[fteframe]
\begin{axis}[fte, xlabel={Avg.\ context tokens}, ylabel={Recall},
  xmin=-90, xmax=2906, ymin=0, ymax=1.15,
  xtick={0,512,1024,1536,2048,2560},
  xticklabels={0,97k,195k,292k,389k,486k}, ytick={0,0.2,0.4,0.6,0.8,1.0},
  legend style={at={(0.5,-0.26)}, anchor=north,
                legend columns=2}]
\draw[ctxline] (axis cs:1638,0) -- (axis cs:1638,1);
\node[ctxlabel, anchor=south] at (axis cs:1638,1) {ctx.\ window};
\addplot[qs, mark=*] coordinates {(0,0.7842) (256,0.4756) (512,0.3873) (768,0.3692) (1024,0.3050) (1280,0.2697) (1536,0.2545) (1792,0.2723) (2048,0.1675) (2304,0.1141) (2560,0.1050) (2816,0.0943)};
\addlegendentry{Base, QS}
\addplot[qe, mark=*] coordinates {(0,0.8239) (256,0.6978) (512,0.6345) (768,0.5972) (1024,0.5262) (1280,0.5000) (1536,0.4577) (1792,0.4585) (2048,0.4017) (2304,0.3869) (2560,0.3661) (2816,0.3368)};
\addlegendentry{Base, QE}
\addplot[qs, mark=square*] coordinates {(0,0.8306) (256,0.8237) (512,0.8045) (768,0.7859) (1024,0.7662) (1280,0.7716) (1536,0.7663) (1792,0.7251) (2048,0.7233) (2304,0.6676) (2560,0.6294) (2816,0.5904)};
\addlegendentry{LoRA-FT, QS}
\addplot[qe, mark=square*] coordinates {(0,0.8224) (256,0.8129) (512,0.7737) (768,0.7582) (1024,0.7357) (1280,0.7060) (1536,0.6724) (1792,0.6199) (2048,0.5914) (2304,0.5098) (2560,0.4857) (2816,0.4235)};
\addlegendentry{LoRA-FT, QE}
\end{axis}
\end{tikzpicture}

%% file: assets/state_tuned_reduced.tex
\setlength{\hmpw}{\textwidth}%
\begin{subfigure}[t]{0.49\hmpw}\vspace{0pt}
\centering
\begin{tikzpicture}[fteframe]
\begin{groupplot}[group style={group name=hmg, group size=4 by 2,
    horizontal sep=0.008\hmpw, vertical sep=0.012\hmpw,
    x descriptions at=edge bottom, y descriptions at=edge left},
  heatmap, width=0.0855\hmpw, height=0.0855\hmpw,
  xlabel={}]
\nextgroupplot[point meta min=0.3254, point meta max=0.3616, title={QE}, ylabel={\hmrow{State RMS}}]
\addplot[matrix plot*, point meta=explicit, mesh/cols=9] coordinates {(1,1) [0.3408] (2,1) [0.341] (3,1) [0.3439] (4,1) [0.3423] (5,1) [0.3426] (6,1) [0.3409] (7,1) [0.3438] (8,1) [0.3403] (9,1) [0.3414] (1,2) [0.3406] (2,2) [0.3434] (3,2) [0.3432] (4,2) [0.3426] (5,2) [0.3429] (6,2) [0.3424] (7,2) [0.3413] (8,2) [0.3409] (9,2) [0.3419] (1,3) [0.3389] (2,3) [0.344] (3,3) [0.3422] (4,3) [0.3412] (5,3) [0.3426] (6,3) [0.344] (7,3) [0.3427] (8,3) [0.3422] (9,3) [0.3403] (1,4) [0.3387] (2,4) [0.3431] (3,4) [0.3429] (4,4) [0.3441] (5,4) [0.3428] (6,4) [0.3394] (7,4) [0.3426] (8,4) [0.3438] (9,4) [0.3428] (1,5) [0.3431] (2,5) [0.3438] (3,5) [0.3429] (4,5) [0.3426] (5,5) [0.3428] (6,5) [0.3418] (7,5) [0.3428] (8,5) [0.3411] (9,5) [0.3414] (1,6) [0.3428] (2,6) [0.3448] (3,6) [0.3413] (4,6) [0.3434] (5,6) [0.3428] (6,6) [0.3402] (7,6) [0.3414] (8,6) [0.3413] (9,6) [0.3409] (1,7) [0.3407] (2,7) [0.3435] (3,7) [0.343] (4,7) [0.3425] (5,7) [0.3435] (6,7) [0.3421] (7,7) [0.34] (8,7) [0.3423] (9,7) [0.341] (1,8) [0.3408] (2,8) [0.3429] (3,8) [0.3419] (4,8) [0.3421] (5,8) [0.3421] (6,8) [0.3409] (7,8) [0.341] (8,8) [0.3424] (9,8) [0.3402] (1,9) [0.3398] (2,9) [0.345] (3,9) [0.3431] (4,9) [0.3413] (5,9) [0.3418] (6,9) [0.3431] (7,9) [0.3416] (8,9) [0.3424] (9,9) [0.3402]};
\nextgroupplot[point meta min=0.3254, point meta max=0.3616, title={QS}]
\addplot[matrix plot*, point meta=explicit, mesh/cols=9] coordinates {(1,1) [0.3422] (2,1) [0.3413] (3,1) [0.3441] (4,1) [0.3425] (5,1) [0.3427] (6,1) [0.341] (7,1) [0.3439] (8,1) [0.3405] (9,1) [0.3416] (1,2) [0.3417] (2,2) [0.3434] (3,2) [0.3435] (4,2) [0.3428] (5,2) [0.3431] (6,2) [0.3426] (7,2) [0.3415] (8,2) [0.3411] (9,2) [0.3422] (1,3) [0.3402] (2,3) [0.344] (3,3) [0.3422] (4,3) [0.3414] (5,3) [0.3429] (6,3) [0.3441] (7,3) [0.3428] (8,3) [0.3424] (9,3) [0.3405] (1,4) [0.3401] (2,4) [0.3431] (3,4) [0.343] (4,4) [0.3441] (5,4) [0.343] (6,4) [0.3396] (7,4) [0.3428] (8,4) [0.344] (9,4) [0.3431] (1,5) [0.3441] (2,5) [0.3439] (3,5) [0.343] (4,5) [0.3427] (5,5) [0.3429] (6,5) [0.342] (7,5) [0.343] (8,5) [0.3412] (9,5) [0.3417] (1,6) [0.3439] (2,6) [0.3447] (3,6) [0.3413] (4,6) [0.3435] (5,6) [0.3429] (6,6) [0.34] (7,6) [0.3416] (8,6) [0.3415] (9,6) [0.3411] (1,7) [0.3418] (2,7) [0.3435] (3,7) [0.343] (4,7) [0.3426] (5,7) [0.3437] (6,7) [0.3422] (7,7) [0.3401] (8,7) [0.3424] (9,7) [0.3413] (1,8) [0.3421] (2,8) [0.3429] (3,8) [0.342] (4,8) [0.3421] (5,8) [0.3422] (6,8) [0.3411] (7,8) [0.3412] (8,8) [0.3423] (9,8) [0.3405] (1,9) [0.3412] (2,9) [0.345] (3,9) [0.3432] (4,9) [0.3415] (5,9) [0.3419] (6,9) [0.3432] (7,9) [0.3418] (8,9) [0.3425] (9,9) [0.3404]};
\nextgroupplot[point meta min=0.3254, point meta max=0.3616, title={QE}]
\addplot[matrix plot*, point meta=explicit, mesh/cols=9] coordinates {(1,1) [0.3309] (2,1) [0.3414] (3,1) [0.3475] (4,1) [0.3509] (5,1) [0.3536] (6,1) [0.356] (7,1) [0.3574] (8,1) [0.3597] (9,1) [0.3604] (1,2) [0.3316] (2,2) [0.3416] (3,2) [0.347] (4,2) [0.3506] (5,2) [0.354] (6,2) [0.3561] (7,2) [0.3582] (8,2) [0.3596] (9,2) [0.3612] (1,3) [0.3297] (2,3) [0.3416] (3,3) [0.3473] (4,3) [0.3507] (5,3) [0.3543] (6,3) [0.357] (7,3) [0.358] (8,3) [0.3593] (9,3) [0.3608] (1,4) [0.3305] (2,4) [0.3416] (3,4) [0.3472] (4,4) [0.3521] (5,4) [0.3545] (6,4) [0.3563] (7,4) [0.3585] (8,4) [0.36] (9,4) [0.3616] (1,5) [0.3328] (2,5) [0.3432] (3,5) [0.3484] (4,5) [0.3521] (5,5) [0.355] (6,5) [0.3565] (7,5) [0.3587] (8,5) [0.3604] (9,5) [0.3615] (1,6) [0.3338] (2,6) [0.3435] (3,6) [0.3489] (4,6) [0.3524] (5,6) [0.3546] (6,6) [0.356] (7,6) [0.3585] (8,6) [0.3597] (9,6) [0.3607] (1,7) [0.3329] (2,7) [0.3428] (3,7) [0.3484] (4,7) [0.3514] (5,7) [0.3544] (6,7) [0.3567] (7,7) [0.3584] (8,7) [0.3604] (9,7) [0.3616] (1,8) [0.3314] (2,8) [0.3414] (3,8) [0.3477] (4,8) [0.3512] (5,8) [0.3537] (6,8) [0.3554] (7,8) [0.357] (8,8) [0.3594] (9,8) [0.3605] (1,9) [0.3323] (2,9) [0.3434] (3,9) [0.3478] (4,9) [0.3511] (5,9) [0.3543] (6,9) [0.3567] (7,9) [0.3581] (8,9) [0.3601] (9,9) [0.361]};
\nextgroupplot[point meta min=0.3254, point meta max=0.3616, title={QS}, colorbar right, colorbar style={hmbar, height=0.06327\hmpw, ytick={0.3254,0.3616}, yticklabels={0.325,0.362}}]
\addplot[matrix plot*, point meta=explicit, mesh/cols=9] coordinates {(1,1) [0.3288] (2,1) [0.336] (3,1) [0.3383] (4,1) [0.3397] (5,1) [0.3408] (6,1) [0.3425] (7,1) [0.3434] (8,1) [0.3452] (9,1) [0.3451] (1,2) [0.3266] (2,2) [0.3328] (3,2) [0.3387] (4,2) [0.3403] (5,2) [0.3421] (6,2) [0.3431] (7,2) [0.3449] (8,2) [0.3454] (9,2) [0.3465] (1,3) [0.3254] (2,3) [0.33] (3,3) [0.3351] (4,3) [0.3399] (5,3) [0.3424] (6,3) [0.3443] (7,3) [0.3443] (8,3) [0.3449] (9,3) [0.3462] (1,4) [0.3262] (2,4) [0.3311] (3,4) [0.3333] (4,4) [0.3384] (5,4) [0.3422] (6,4) [0.3432] (7,4) [0.3448] (8,4) [0.3455] (9,4) [0.3472] (1,5) [0.3272] (2,5) [0.3309] (3,5) [0.3332] (4,5) [0.3354] (5,5) [0.3389] (6,5) [0.3431] (7,5) [0.3444] (8,5) [0.3458] (9,5) [0.3472] (1,6) [0.3282] (2,6) [0.3316] (3,6) [0.335] (4,6) [0.3368] (5,6) [0.338] (6,6) [0.3393] (7,6) [0.3438] (8,6) [0.3453] (9,6) [0.3457] (1,7) [0.3274] (2,7) [0.3311] (3,7) [0.3342] (4,7) [0.3352] (5,7) [0.3371] (6,7) [0.3385] (7,7) [0.3403] (8,7) [0.3442] (9,7) [0.346] (1,8) [0.3268] (2,8) [0.3305] (3,8) [0.3341] (4,8) [0.336] (5,8) [0.3375] (6,8) [0.3384] (7,8) [0.3391] (8,8) [0.3415] (9,8) [0.3451] (1,9) [0.3275] (2,9) [0.3317] (3,9) [0.3337] (4,9) [0.3357] (5,9) [0.3376] (6,9) [0.3389] (7,9) [0.3397] (8,9) [0.3416] (9,9) [0.3423]};
\nextgroupplot[point meta min=5.022, point meta max=6.177, ylabel={\hmrow{Write}}]
\addplot[matrix plot*, point meta=explicit, mesh/cols=9] coordinates {(1,1) [6.111] (2,1) [6.048] (3,1) [6.145] (4,1) [6.041] (5,1) [6.146] (6,1) [6.131] (7,1) [6.129] (8,1) [6.083] (9,1) [6.094] (1,2) [6.087] (2,2) [6.12] (3,2) [6.114] (4,2) [6.116] (5,2) [6.104] (6,2) [6.125] (7,2) [6.102] (8,2) [6.132] (9,2) [6.121] (1,3) [6.151] (2,3) [6.127] (3,3) [6.128] (4,3) [6.089] (5,3) [6.11] (6,3) [6.052] (7,3) [6.099] (8,3) [6.109] (9,3) [6.105] (1,4) [6.126] (2,4) [6.092] (3,4) [6.112] (4,4) [6.094] (5,4) [6.075] (6,4) [6.11] (7,4) [6.148] (8,4) [6.116] (9,4) [6.096] (1,5) [6.116] (2,5) [6.148] (3,5) [6.136] (4,5) [6.128] (5,5) [6.109] (6,5) [6.103] (7,5) [6.093] (8,5) [6.135] (9,5) [6.14] (1,6) [6.079] (2,6) [6.131] (3,6) [6.141] (4,6) [6.078] (5,6) [6.127] (6,6) [6.125] (7,6) [6.146] (8,6) [6.066] (9,6) [6.163] (1,7) [6.123] (2,7) [6.08] (3,7) [6.085] (4,7) [6.159] (5,7) [6.154] (6,7) [6.112] (7,7) [6.074] (8,7) [6.108] (9,7) [6.083] (1,8) [6.048] (2,8) [6.109] (3,8) [6.116] (4,8) [6.091] (5,8) [6.129] (6,8) [6.108] (7,8) [6.149] (8,8) [6.118] (9,8) [6.07] (1,9) [6.137] (2,9) [6.101] (3,9) [6.139] (4,9) [6.167] (5,9) [6.166] (6,9) [6.138] (7,9) [6.174] (8,9) [6.164] (9,9) [6.112]};
\nextgroupplot[point meta min=5.022, point meta max=6.177]
\addplot[matrix plot*, point meta=explicit, mesh/cols=9] coordinates {(1,1) [6.1] (2,1) [6.053] (3,1) [6.15] (4,1) [6.043] (5,1) [6.148] (6,1) [6.133] (7,1) [6.129] (8,1) [6.085] (9,1) [6.091] (1,2) [6.087] (2,2) [6.118] (3,2) [6.114] (4,2) [6.118] (5,2) [6.106] (6,2) [6.126] (7,2) [6.104] (8,2) [6.133] (9,2) [6.117] (1,3) [6.138] (2,3) [6.13] (3,3) [6.126] (4,3) [6.092] (5,3) [6.112] (6,3) [6.053] (7,3) [6.099] (8,3) [6.109] (9,3) [6.103] (1,4) [6.123] (2,4) [6.099] (3,4) [6.116] (4,4) [6.092] (5,4) [6.075] (6,4) [6.11] (7,4) [6.149] (8,4) [6.116] (9,4) [6.094] (1,5) [6.109] (2,5) [6.154] (3,5) [6.141] (4,5) [6.133] (5,5) [6.106] (6,5) [6.104] (7,5) [6.093] (8,5) [6.135] (9,5) [6.137] (1,6) [6.078] (2,6) [6.135] (3,6) [6.145] (4,6) [6.081] (5,6) [6.131] (6,6) [6.113] (7,6) [6.145] (8,6) [6.065] (9,6) [6.159] (1,7) [6.108] (2,7) [6.085] (3,7) [6.092] (4,7) [6.165] (5,7) [6.158] (6,7) [6.114] (7,7) [6.069] (8,7) [6.109] (9,7) [6.079] (1,8) [6.044] (2,8) [6.115] (3,8) [6.124] (4,8) [6.095] (5,8) [6.132] (6,8) [6.111] (7,8) [6.15] (8,8) [6.113] (9,8) [6.067] (1,9) [6.131] (2,9) [6.104] (3,9) [6.146] (4,9) [6.172] (5,9) [6.171] (6,9) [6.139] (7,9) [6.177] (8,9) [6.166] (9,9) [6.104]};
\nextgroupplot[point meta min=5.022, point meta max=6.177]
\addplot[matrix plot*, point meta=explicit, mesh/cols=9] coordinates {(1,1) [5.483] (2,1) [5.514] (3,1) [5.497] (4,1) [5.432] (5,1) [5.497] (6,1) [5.513] (7,1) [5.427] (8,1) [5.503] (9,1) [5.464] (1,2) [5.484] (2,2) [5.506] (3,2) [5.498] (4,2) [5.491] (5,2) [5.497] (6,2) [5.484] (7,2) [5.502] (8,2) [5.502] (9,2) [5.489] (1,3) [5.522] (2,3) [5.516] (3,3) [5.518] (4,3) [5.481] (5,3) [5.507] (6,3) [5.47] (7,3) [5.472] (8,3) [5.452] (9,3) [5.476] (1,4) [5.494] (2,4) [5.508] (3,4) [5.482] (4,4) [5.515] (5,4) [5.495] (6,4) [5.504] (7,4) [5.465] (8,4) [5.472] (9,4) [5.465] (1,5) [5.491] (2,5) [5.504] (3,5) [5.546] (4,5) [5.52] (5,5) [5.463] (6,5) [5.469] (7,5) [5.471] (8,5) [5.487] (9,5) [5.509] (1,6) [5.502] (2,6) [5.514] (3,6) [5.568] (4,6) [5.477] (5,6) [5.468] (6,6) [5.492] (7,6) [5.519] (8,6) [5.453] (9,6) [5.509] (1,7) [5.515] (2,7) [5.491] (3,7) [5.498] (4,7) [5.527] (5,7) [5.497] (6,7) [5.505] (7,7) [5.473] (8,7) [5.479] (9,7) [5.473] (1,8) [5.456] (2,8) [5.5] (3,8) [5.528] (4,8) [5.464] (5,8) [5.509] (6,8) [5.467] (7,8) [5.493] (8,8) [5.486] (9,8) [5.473] (1,9) [5.524] (2,9) [5.515] (3,9) [5.513] (4,9) [5.502] (5,9) [5.544] (6,9) [5.507] (7,9) [5.512] (8,9) [5.496] (9,9) [5.482]};
\nextgroupplot[point meta min=5.022, point meta max=6.177, colorbar right, colorbar style={hmbar, height=0.06327\hmpw, ytick={5.022,6.177}, yticklabels={5.02,6.18}}]
\addplot[matrix plot*, point meta=explicit, mesh/cols=9] coordinates {(1,1) [5.325] (2,1) [5.117] (3,1) [5.07] (4,1) [5.033] (5,1) [5.09] (6,1) [5.116] (7,1) [5.048] (8,1) [5.131] (9,1) [5.09] (1,2) [5.089] (2,2) [5.347] (3,2) [5.086] (4,2) [5.073] (5,2) [5.082] (6,2) [5.095] (7,2) [5.097] (8,2) [5.096] (9,2) [5.12] (1,3) [5.141] (2,3) [5.038] (3,3) [5.376] (4,3) [5.084] (5,3) [5.102] (6,3) [5.062] (7,3) [5.076] (8,3) [5.051] (9,3) [5.073] (1,4) [5.105] (2,4) [5.079] (3,4) [5.046] (4,4) [5.345] (5,4) [5.103] (6,4) [5.108] (7,4) [5.075] (8,4) [5.078] (9,4) [5.078] (1,5) [5.064] (2,5) [5.022] (3,5) [5.075] (4,5) [5.095] (5,5) [5.341] (6,5) [5.11] (7,5) [5.066] (8,5) [5.099] (9,5) [5.124] (1,6) [5.078] (2,6) [5.066] (3,6) [5.129] (4,6) [5.06] (5,6) [5.067] (6,6) [5.368] (7,6) [5.154] (8,6) [5.087] (9,6) [5.125] (1,7) [5.116] (2,7) [5.032] (3,7) [5.066] (4,7) [5.1] (5,7) [5.074] (6,7) [5.089] (7,7) [5.352] (8,7) [5.099] (9,7) [5.112] (1,8) [5.046] (2,8) [5.049] (3,8) [5.09] (4,8) [5.025] (5,8) [5.073] (6,8) [5.05] (7,8) [5.091] (8,8) [5.348] (9,8) [5.12] (1,9) [5.123] (2,9) [5.038] (3,9) [5.077] (4,9) [5.055] (5,9) [5.114] (6,9) [5.09] (7,9) [5.116] (8,9) [5.108] (9,9) [5.369]};
\end{groupplot}
\draw[hmdivide] ($(hmg c2r1.north east)!0.5!(hmg c3r1.north west)+(0,16pt)$) -- ($(hmg c2r2.south east)!0.5!(hmg c3r2.south west)-(0,15pt)$);
\node[anchor=north, yshift=-15pt, font=\tiny, color=fteTick] at ($(hmg c1r2.south)!0.5!(hmg c4r2.south)$) {Context index};
\node[hmgroup, anchor=south, yshift=20pt] at ($(hmg c1r1.north)!0.5!(hmg c2r1.north)$) {untuned base};
\node[hmgroup, anchor=south, yshift=20pt] at ($(hmg c3r1.north)!0.5!(hmg c4r1.north)$) {fine-tuned};
\end{tikzpicture}
\caption{RWKV-7}
\label{fig:state_tuned_rwkv7_reduced}
\end{subfigure}%
\hfill%
\begin{subfigure}[t]{0.49\hmpw}\vspace{0pt}
\centering
\begin{tikzpicture}[fteframe]
\begin{groupplot}[group style={group name=hmg, group size=4 by 2,
    horizontal sep=0.008\hmpw, vertical sep=0.012\hmpw,
    x descriptions at=edge bottom, y descriptions at=edge left},
  heatmap, width=0.0855\hmpw, height=0.0855\hmpw,
  xlabel={}]
\nextgroupplot[point meta min=0.0204, point meta max=0.023, title={QE}, ylabel={\hmrow{State RMS}}]
\addplot[matrix plot*, point meta=explicit, mesh/cols=9] coordinates {(1,1) [0.0209] (2,1) [0.0219] (3,1) [0.0222] (4,1) [0.0225] (5,1) [0.0226] (6,1) [0.0227] (7,1) [0.0228] (8,1) [0.0229] (9,1) [0.023] (1,2) [0.0209] (2,2) [0.0218] (3,2) [0.0222] (4,2) [0.0223] (5,2) [0.0225] (6,2) [0.0226] (7,2) [0.0227] (8,2) [0.0228] (9,2) [0.0229] (1,3) [0.0208] (2,3) [0.0217] (3,3) [0.0222] (4,3) [0.0224] (5,3) [0.0226] (6,3) [0.0227] (7,3) [0.0227] (8,3) [0.0228] (9,3) [0.0229] (1,4) [0.0208] (2,4) [0.0218] (3,4) [0.0222] (4,4) [0.0224] (5,4) [0.0225] (6,4) [0.0226] (7,4) [0.0228] (8,4) [0.0229] (9,4) [0.0229] (1,5) [0.0209] (2,5) [0.0218] (3,5) [0.0222] (4,5) [0.0224] (5,5) [0.0226] (6,5) [0.0227] (7,5) [0.0227] (8,5) [0.0228] (9,5) [0.023] (1,6) [0.0209] (2,6) [0.0218] (3,6) [0.0222] (4,6) [0.0223] (5,6) [0.0225] (6,6) [0.0226] (7,6) [0.0227] (8,6) [0.0227] (9,6) [0.0229] (1,7) [0.0208] (2,7) [0.0218] (3,7) [0.0222] (4,7) [0.0224] (5,7) [0.0226] (6,7) [0.0227] (7,7) [0.0227] (8,7) [0.0229] (9,7) [0.0229] (1,8) [0.0209] (2,8) [0.0218] (3,8) [0.0223] (4,8) [0.0224] (5,8) [0.0226] (6,8) [0.0226] (7,8) [0.0228] (8,8) [0.0228] (9,8) [0.0229] (1,9) [0.0208] (2,9) [0.0218] (3,9) [0.0222] (4,9) [0.0224] (5,9) [0.0226] (6,9) [0.0227] (7,9) [0.0227] (8,9) [0.0228] (9,9) [0.0229]};
\nextgroupplot[point meta min=0.0204, point meta max=0.023, title={QS}]
\addplot[matrix plot*, point meta=explicit, mesh/cols=9] coordinates {(1,1) [0.0213] (2,1) [0.022] (3,1) [0.0222] (4,1) [0.0224] (5,1) [0.0226] (6,1) [0.0226] (7,1) [0.0227] (8,1) [0.0229] (9,1) [0.023] (1,2) [0.0212] (2,2) [0.0219] (3,2) [0.0222] (4,2) [0.0223] (5,2) [0.0225] (6,2) [0.0226] (7,2) [0.0227] (8,2) [0.0228] (9,2) [0.0229] (1,3) [0.0211] (2,3) [0.0217] (3,3) [0.0222] (4,3) [0.0224] (5,3) [0.0226] (6,3) [0.0227] (7,3) [0.0228] (8,3) [0.0228] (9,3) [0.0229] (1,4) [0.0211] (2,4) [0.0218] (3,4) [0.0222] (4,4) [0.0225] (5,4) [0.0225] (6,4) [0.0226] (7,4) [0.0228] (8,4) [0.0229] (9,4) [0.023] (1,5) [0.0211] (2,5) [0.0218] (3,5) [0.0222] (4,5) [0.0223] (5,5) [0.0226] (6,5) [0.0227] (7,5) [0.0228] (8,5) [0.0229] (9,5) [0.023] (1,6) [0.0211] (2,6) [0.0218] (3,6) [0.0221] (4,6) [0.0223] (5,6) [0.0225] (6,6) [0.0226] (7,6) [0.0227] (8,6) [0.0227] (9,6) [0.0229] (1,7) [0.0211] (2,7) [0.0218] (3,7) [0.0221] (4,7) [0.0223] (5,7) [0.0225] (6,7) [0.0226] (7,7) [0.0228] (8,7) [0.0229] (9,7) [0.023] (1,8) [0.0211] (2,8) [0.0218] (3,8) [0.0222] (4,8) [0.0224] (5,8) [0.0225] (6,8) [0.0226] (7,8) [0.0227] (8,8) [0.0228] (9,8) [0.0229] (1,9) [0.0211] (2,9) [0.0218] (3,9) [0.0222] (4,9) [0.0223] (5,9) [0.0226] (6,9) [0.0227] (7,9) [0.0226] (8,9) [0.0228] (9,9) [0.0229]};
\nextgroupplot[point meta min=0.0204, point meta max=0.023, title={QE}]
\addplot[matrix plot*, point meta=explicit, mesh/cols=9] coordinates {(1,1) [0.0206] (2,1) [0.0216] (3,1) [0.0219] (4,1) [0.0221] (5,1) [0.0223] (6,1) [0.0224] (7,1) [0.0225] (8,1) [0.0227] (9,1) [0.0228] (1,2) [0.0206] (2,2) [0.0216] (3,2) [0.0218] (4,2) [0.022] (5,2) [0.0222] (6,2) [0.0223] (7,2) [0.0224] (8,2) [0.0226] (9,2) [0.0226] (1,3) [0.0205] (2,3) [0.0215] (3,3) [0.0218] (4,3) [0.0221] (5,3) [0.0223] (6,3) [0.0224] (7,3) [0.0225] (8,3) [0.0226] (9,3) [0.0227] (1,4) [0.0205] (2,4) [0.0215] (3,4) [0.0219] (4,4) [0.0221] (5,4) [0.0223] (6,4) [0.0224] (7,4) [0.0226] (8,4) [0.0226] (9,4) [0.0227] (1,5) [0.0206] (2,5) [0.0215] (3,5) [0.0219] (4,5) [0.0221] (5,5) [0.0223] (6,5) [0.0225] (7,5) [0.0225] (8,5) [0.0227] (9,5) [0.0228] (1,6) [0.0205] (2,6) [0.0215] (3,6) [0.0219] (4,6) [0.0221] (5,6) [0.0223] (6,6) [0.0224] (7,6) [0.0225] (8,6) [0.0226] (9,6) [0.0226] (1,7) [0.0205] (2,7) [0.0215] (3,7) [0.0218] (4,7) [0.0221] (5,7) [0.0223] (6,7) [0.0224] (7,7) [0.0225] (8,7) [0.0226] (9,7) [0.0227] (1,8) [0.0205] (2,8) [0.0215] (3,8) [0.022] (4,8) [0.0222] (5,8) [0.0223] (6,8) [0.0224] (7,8) [0.0226] (8,8) [0.0226] (9,8) [0.0227] (1,9) [0.0205] (2,9) [0.0215] (3,9) [0.0219] (4,9) [0.022] (5,9) [0.0223] (6,9) [0.0225] (7,9) [0.0225] (8,9) [0.0226] (9,9) [0.0227]};
\nextgroupplot[point meta min=0.0204, point meta max=0.023, title={QS}, colorbar right, colorbar style={hmbar, height=0.06327\hmpw, ytick={0.0204,0.023}, yticklabels={0.0204,0.0230}}]
\addplot[matrix plot*, point meta=explicit, mesh/cols=9] coordinates {(1,1) [0.0212] (2,1) [0.0217] (3,1) [0.0217] (4,1) [0.0217] (5,1) [0.0218] (6,1) [0.0218] (7,1) [0.0218] (8,1) [0.0219] (9,1) [0.022] (1,2) [0.0205] (2,2) [0.0216] (3,2) [0.0217] (4,2) [0.0216] (5,2) [0.0217] (6,2) [0.0217] (7,2) [0.0217] (8,2) [0.0218] (9,2) [0.0218] (1,3) [0.0204] (2,3) [0.0208] (3,3) [0.0217] (4,3) [0.0217] (5,3) [0.0217] (6,3) [0.0217] (7,3) [0.0218] (8,3) [0.0217] (9,3) [0.0218] (1,4) [0.0204] (2,4) [0.0209] (3,4) [0.021] (4,4) [0.0219] (5,4) [0.0218] (6,4) [0.0217] (7,4) [0.0218] (8,4) [0.0218] (9,4) [0.0218] (1,5) [0.0205] (2,5) [0.0209] (3,5) [0.021] (4,5) [0.0211] (5,5) [0.0219] (6,5) [0.0218] (7,5) [0.0218] (8,5) [0.0218] (9,5) [0.0219] (1,6) [0.0205] (2,6) [0.0209] (3,6) [0.021] (4,6) [0.0211] (5,6) [0.0212] (6,6) [0.0219] (7,6) [0.0218] (8,6) [0.0218] (9,6) [0.0218] (1,7) [0.0204] (2,7) [0.0209] (3,7) [0.021] (4,7) [0.0211] (5,7) [0.0212] (6,7) [0.0213] (7,7) [0.022] (8,7) [0.0218] (9,7) [0.0218] (1,8) [0.0205] (2,8) [0.0209] (3,8) [0.0211] (4,8) [0.0211] (5,8) [0.0212] (6,8) [0.0213] (7,8) [0.0213] (8,8) [0.022] (9,8) [0.022] (1,9) [0.0204] (2,9) [0.0208] (3,9) [0.021] (4,9) [0.021] (5,9) [0.0211] (6,9) [0.0212] (7,9) [0.0212] (8,9) [0.0213] (9,9) [0.022]};
\nextgroupplot[point meta min=74.1, point meta max=158, ylabel={\hmrow{Write}}]
\addplot[matrix plot*, point meta=explicit, mesh/cols=9] coordinates {(1,1) [156] (2,1) [149] (3,1) [146] (4,1) [142] (5,1) [141] (6,1) [140] (7,1) [140] (8,1) [138] (9,1) [140] (1,2) [156] (2,2) [149] (3,2) [146] (4,2) [145] (5,2) [139] (6,2) [140] (7,2) [140] (8,2) [141] (9,2) [138] (1,3) [157] (2,3) [146] (3,3) [145] (4,3) [142] (5,3) [142] (6,3) [139] (7,3) [141] (8,3) [138] (9,3) [138] (1,4) [153] (2,4) [149] (3,4) [146] (4,4) [139] (5,4) [140] (6,4) [142] (7,4) [139] (8,4) [139] (9,4) [138] (1,5) [156] (2,5) [147] (3,5) [144] (4,5) [145] (5,5) [141] (6,5) [141] (7,5) [140] (8,5) [140] (9,5) [139] (1,6) [155] (2,6) [148] (3,6) [146] (4,6) [143] (5,6) [141] (6,6) [142] (7,6) [142] (8,6) [142] (9,6) [141] (1,7) [158] (2,7) [150] (3,7) [145] (4,7) [143] (5,7) [143] (6,7) [141] (7,7) [138] (8,7) [136] (9,7) [140] (1,8) [154] (2,8) [147] (3,8) [146] (4,8) [144] (5,8) [143] (6,8) [142] (7,8) [138] (8,8) [140] (9,8) [141] (1,9) [157] (2,9) [146] (3,9) [146] (4,9) [142] (5,9) [142] (6,9) [142] (7,9) [141] (8,9) [136] (9,9) [139]};
\nextgroupplot[point meta min=74.1, point meta max=158]
\addplot[matrix plot*, point meta=explicit, mesh/cols=9] coordinates {(1,1) [152] (2,1) [144] (3,1) [142] (4,1) [139] (5,1) [138] (6,1) [137] (7,1) [137] (8,1) [136] (9,1) [137] (1,2) [148] (2,2) [148] (3,2) [142] (4,2) [140] (5,2) [135] (6,2) [137] (7,2) [137] (8,2) [138] (9,2) [135] (1,3) [149] (2,3) [142] (3,3) [145] (4,3) [138] (5,3) [138] (6,3) [135] (7,3) [138] (8,3) [136] (9,3) [135] (1,4) [145] (2,4) [144] (3,4) [142] (4,4) [139] (5,4) [136] (6,4) [138] (7,4) [136] (8,4) [135] (9,4) [135] (1,5) [149] (2,5) [142] (3,5) [140] (4,5) [141] (5,5) [141] (6,5) [138] (7,5) [136] (8,5) [137] (9,5) [136] (1,6) [148] (2,6) [144] (3,6) [142] (4,6) [139] (5,6) [138] (6,6) [143] (7,6) [139] (8,6) [139] (9,6) [138] (1,7) [150] (2,7) [145] (3,7) [141] (4,7) [139] (5,7) [139] (6,7) [138] (7,7) [139] (8,7) [133] (9,7) [136] (1,8) [148] (2,8) [142] (3,8) [142] (4,8) [140] (5,8) [139] (6,8) [140] (7,8) [136] (8,8) [140] (9,8) [138] (1,9) [149] (2,9) [142] (3,9) [142] (4,9) [138] (5,9) [138] (6,9) [139] (7,9) [138] (8,9) [134] (9,9) [141]};
\nextgroupplot[point meta min=74.1, point meta max=158]
\addplot[matrix plot*, point meta=explicit, mesh/cols=9] coordinates {(1,1) [152] (2,1) [140] (3,1) [136] (4,1) [131] (5,1) [128] (6,1) [127] (7,1) [126] (8,1) [125] (9,1) [126] (1,2) [151] (2,2) [141] (3,2) [136] (4,2) [133] (5,2) [128] (6,2) [128] (7,2) [127] (8,2) [128] (9,2) [125] (1,3) [152] (2,3) [138] (3,3) [136] (4,3) [132] (5,3) [130] (6,3) [127] (7,3) [128] (8,3) [125] (9,3) [125] (1,4) [149] (2,4) [141] (3,4) [136] (4,4) [130] (5,4) [128] (6,4) [129] (7,4) [126] (8,4) [125] (9,4) [124] (1,5) [151] (2,5) [139] (3,5) [134] (4,5) [133] (5,5) [129] (6,5) [128] (7,5) [126] (8,5) [126] (9,5) [125] (1,6) [151] (2,6) [141] (3,6) [136] (4,6) [132] (5,6) [129] (6,6) [129] (7,6) [129] (8,6) [127] (9,6) [127] (1,7) [153] (2,7) [142] (3,7) [136] (4,7) [132] (5,7) [131] (6,7) [127] (7,7) [125] (8,7) [124] (9,7) [126] (1,8) [150] (2,8) [139] (3,8) [135] (4,8) [133] (5,8) [130] (6,8) [129] (7,8) [125] (8,8) [126] (9,8) [126] (1,9) [152] (2,9) [138] (3,9) [135] (4,9) [130] (5,9) [129] (6,9) [128] (7,9) [127] (8,9) [123] (9,9) [126]};
\nextgroupplot[point meta min=74.1, point meta max=158, colorbar right, colorbar style={hmbar, height=0.06327\hmpw, ytick={74.1,158}, yticklabels={74.1,158}}]
\addplot[matrix plot*, point meta=explicit, mesh/cols=9] coordinates {(1,1) [147] (2,1) [107] (3,1) [92.9] (4,1) [84.8] (5,1) [80.3] (6,1) [77.7] (7,1) [76.1] (8,1) [77] (9,1) [77.3] (1,2) [122] (2,2) [141] (3,2) [102] (4,2) [88.8] (5,2) [80.7] (6,2) [80.5] (7,2) [77.7] (8,2) [76.2] (9,2) [74.1] (1,3) [124] (2,3) [103] (3,3) [136] (4,3) [95.7] (5,3) [87.1] (6,3) [82.4] (7,3) [81] (8,3) [76.8] (9,3) [76.4] (1,4) [118] (2,4) [104] (3,4) [94.9] (4,4) [128] (5,4) [93.1] (6,4) [84.5] (7,4) [79.7] (8,4) [77.6] (9,4) [75.2] (1,5) [123] (2,5) [102] (3,5) [92] (4,5) [88] (5,5) [128] (6,5) [90] (7,5) [82] (8,5) [81.2] (9,5) [78.3] (1,6) [125] (2,6) [107] (3,6) [92.6] (4,6) [89.3] (5,6) [86.4] (6,6) [130] (7,6) [93.8] (8,6) [85] (9,6) [83] (1,7) [124] (2,7) [104] (3,7) [95.2] (4,7) [88.6] (5,7) [87.3] (6,7) [86.7] (7,7) [127] (8,7) [87.8] (9,7) [83.6] (1,8) [122] (2,8) [100] (3,8) [93.6] (4,8) [87.7] (5,8) [86] (6,8) [85.1] (7,8) [81.6] (8,8) [127] (9,8) [92.3] (1,9) [122] (2,9) [100] (3,9) [93.1] (4,9) [86.3] (5,9) [83] (6,9) [81.1] (7,9) [82.4] (8,9) [77.8] (9,9) [127]};
\end{groupplot}
\draw[hmdivide] ($(hmg c2r1.north east)!0.5!(hmg c3r1.north west)+(0,16pt)$) -- ($(hmg c2r2.south east)!0.5!(hmg c3r2.south west)-(0,15pt)$);
\node[anchor=north, yshift=-15pt, font=\tiny, color=fteTick] at ($(hmg c1r2.south)!0.5!(hmg c4r2.south)$) {Context index};
\node[hmgroup, anchor=south, yshift=20pt] at ($(hmg c1r1.north)!0.5!(hmg c2r1.north)$) {untuned base};
\node[hmgroup, anchor=south, yshift=20pt] at ($(hmg c3r1.north)!0.5!(hmg c4r1.north)$) {fine-tuned};
\end{tikzpicture}
\caption{Qwen3.5}
\label{fig:state_tuned_qwen35_reduced}
\end{subfigure}%

%% file: assets/state_easy_reduced.tex
\begin{tikzpicture}[fteframe]
\begin{groupplot}[group style={group name=hmg, group size=5 by 2,
    horizontal sep=0.013\textwidth, vertical sep=0.018\textwidth,
    x descriptions at=edge bottom, y descriptions at=edge left},
  heatmap, width=0.130\textwidth, height=0.130\textwidth,
  xlabel={Context index}]
\nextgroupplot[point meta min=0.0206995, point meta max=0.0231994, title={$\rho{=}0$}, ylabel={\hmrow{State RMS}}]
\addplot[matrix plot*, point meta=explicit, mesh/cols=9] coordinates {(1,1) [0.0210524] (2,1) [0.0219838] (3,1) [0.0222289] (4,1) [0.0225426] (5,1) [0.0228073] (6,1) [0.0229445] (7,1) [0.0230229] (8,1) [0.0231798] (9,1) [0.0231994] (1,2) [0.0208662] (2,2) [0.0219936] (3,2) [0.0223759] (4,2) [0.0226308] (5,2) [0.0228171] (6,2) [0.0229935] (7,2) [0.023121] (8,2) [0.0231798] (9,2) [0.0231994] (1,3) [0.021023] (2,3) [0.0219347] (3,3) [0.0223759] (4,3) [0.0226112] (5,3) [0.0228073] (6,3) [0.0229935] (7,3) [0.0230524] (8,3) [0.0231896] (9,3) [0.0231602] (1,4) [0.0208956] (2,4) [0.0218073] (3,4) [0.0221112] (4,4) [0.0224641] (5,4) [0.0226308] (6,4) [0.0227877] (7,4) [0.0230131] (8,4) [0.0231798] (9,4) [0.0231994] (1,5) [0.0208171] (2,5) [0.0217681] (3,5) [0.0221994] (4,5) [0.0225132] (5,5) [0.0228073] (6,5) [0.0229641] (7,5) [0.0230916] (8,5) [0.0231504] (9,5) [0.0231994] (1,6) [0.0207191] (2,6) [0.0217583] (3,6) [0.0221308] (4,6) [0.0224053] (5,6) [0.0225426] (6,6) [0.0228367] (7,6) [0.0229445] (8,6) [0.023072] (9,6) [0.0231994] (1,7) [0.0208367] (2,7) [0.0217289] (3,7) [0.022121] (4,7) [0.0224739] (5,7) [0.0227092] (6,7) [0.0228367] (7,7) [0.0231504] (8,7) [0.0231994] (9,7) [0.0231994] (1,8) [0.0210818] (2,8) [0.022023] (3,8) [0.0222779] (4,8) [0.0226602] (5,8) [0.0228367] (6,8) [0.0229053] (7,8) [0.0230229] (8,8) [0.0231994] (9,8) [0.0231994] (1,9) [0.020876] (2,9) [0.0218857] (3,9) [0.0223269] (4,9) [0.022523] (5,9) [0.0227582] (6,9) [0.0229347] (7,9) [0.0230622] (8,9) [0.0231896] (9,9) [0.0231994]};
\nextgroupplot[point meta min=0.0206995, point meta max=0.0231994, title={$\rho{=}0.3$}]
\addplot[matrix plot*, point meta=explicit, mesh/cols=9] coordinates {(1,1) [0.0210524] (2,1) [0.0218759] (3,1) [0.0221602] (4,1) [0.0223759] (5,1) [0.022523] (6,1) [0.022719] (7,1) [0.0227877] (8,1) [0.0229347] (9,1) [0.0229347] (1,2) [0.0208171] (2,2) [0.0218857] (3,2) [0.0221504] (4,2) [0.0223759] (5,2) [0.0225818] (6,2) [0.02267] (7,2) [0.0228563] (8,2) [0.0229347] (9,2) [0.0230229] (1,3) [0.020876] (2,3) [0.0216602] (3,3) [0.0222583] (4,3) [0.0224445] (5,3) [0.022572] (6,3) [0.0226994] (7,3) [0.0228563] (8,3) [0.0229935] (9,3) [0.0230229] (1,4) [0.020876] (2,4) [0.0217485] (3,4) [0.0220916] (4,4) [0.0224347] (5,4) [0.0225426] (6,4) [0.0227288] (7,4) [0.0229053] (8,4) [0.0229739] (9,4) [0.0230425] (1,5) [0.0207975] (2,5) [0.0216504] (3,5) [0.0221112] (4,5) [0.0222975] (5,5) [0.0226504] (6,5) [0.022621] (7,5) [0.0227877] (8,5) [0.0228759] (9,5) [0.0229837] (1,6) [0.020876] (2,6) [0.0217681] (3,6) [0.0219936] (4,6) [0.0221994] (5,6) [0.0224053] (6,6) [0.0227092] (7,6) [0.02267] (8,6) [0.0229151] (9,6) [0.0230622] (1,7) [0.0209446] (2,7) [0.0217877] (3,7) [0.0220622] (4,7) [0.0223269] (5,7) [0.0225132] (6,7) [0.0226112] (7,7) [0.0229641] (8,7) [0.0229445] (9,7) [0.0230425] (1,8) [0.020876] (2,8) [0.0216897] (3,8) [0.0220916] (4,8) [0.0223857] (5,8) [0.0224347] (6,8) [0.0226504] (7,8) [0.0228073] (8,8) [0.0230229] (9,8) [0.0231112] (1,9) [0.021121] (2,9) [0.0218465] (3,9) [0.0221504] (4,9) [0.0223759] (5,9) [0.0224935] (6,9) [0.0227092] (7,9) [0.0228171] (8,9) [0.0230033] (9,9) [0.0230622]};
\nextgroupplot[point meta min=0.0206995, point meta max=0.0231994, title={$\rho{=}0.5$}]
\addplot[matrix plot*, point meta=explicit, mesh/cols=9] coordinates {(1,1) [0.0210328] (2,1) [0.0218269] (3,1) [0.0220524] (4,1) [0.0222975] (5,1) [0.0224445] (6,1) [0.0225622] (7,1) [0.0227386] (8,1) [0.0227582] (9,1) [0.0228563] (1,2) [0.0207975] (2,2) [0.0218759] (3,2) [0.0220524] (4,2) [0.0222387] (5,2) [0.0223955] (6,2) [0.022523] (7,2) [0.0226112] (8,2) [0.0227877] (9,2) [0.0228171] (1,3) [0.0208171] (2,3) [0.021621] (3,3) [0.0221504] (4,3) [0.0222975] (5,3) [0.0224641] (6,3) [0.0225622] (7,3) [0.0226602] (8,3) [0.0227877] (9,3) [0.0228367] (1,4) [0.0207877] (2,4) [0.0214936] (3,4) [0.0218759] (4,4) [0.0222387] (5,4) [0.0222779] (6,4) [0.0224935] (7,4) [0.022621] (8,4) [0.0226994] (9,4) [0.0228171] (1,5) [0.0207387] (2,5) [0.0215916] (3,5) [0.0219936] (4,5) [0.0222092] (5,5) [0.0225818] (6,5) [0.0225622] (7,5) [0.02267] (8,5) [0.0227877] (9,5) [0.0228759] (1,6) [0.0206995] (2,6) [0.0214936] (3,6) [0.0218857] (4,6) [0.0221602] (5,6) [0.0223269] (6,6) [0.02267] (7,6) [0.0227779] (8,6) [0.0228759] (9,6) [0.0229543] (1,7) [0.0208367] (2,7) [0.0216406] (3,7) [0.0219445] (4,7) [0.0221602] (5,7) [0.0223563] (6,7) [0.0225426] (7,7) [0.0228955] (8,7) [0.0228367] (9,7) [0.0229739] (1,8) [0.020974] (2,8) [0.021621] (3,8) [0.0218857] (4,8) [0.0221602] (5,8) [0.0223269] (6,8) [0.0224347] (7,8) [0.022621] (8,8) [0.0229347] (9,8) [0.0227877] (1,9) [0.020925] (2,9) [0.0216014] (3,9) [0.0219053] (4,9) [0.0220916] (5,9) [0.0222092] (6,9) [0.0223563] (7,9) [0.0224739] (8,9) [0.022572] (9,9) [0.0228759]};
\nextgroupplot[point meta min=0.0206995, point meta max=0.0231994, title={$\rho{=}0.7$}]
\addplot[matrix plot*, point meta=explicit, mesh/cols=9] coordinates {(1,1) [0.021121] (2,1) [0.0219347] (3,1) [0.0222583] (4,1) [0.0224151] (5,1) [0.022523] (6,1) [0.022523] (7,1) [0.02267] (8,1) [0.0227779] (9,1) [0.0228563] (1,2) [0.0208662] (2,2) [0.0219445] (3,2) [0.0222387] (4,2) [0.0224347] (5,2) [0.022572] (6,2) [0.0226798] (7,2) [0.0228073] (8,2) [0.0229543] (9,2) [0.023072] (1,3) [0.0208956] (2,3) [0.02167] (3,3) [0.0222583] (4,3) [0.0223269] (5,3) [0.0224837] (6,3) [0.022621] (7,3) [0.0227386] (8,3) [0.0227877] (9,3) [0.0228955] (1,4) [0.0208956] (2,4) [0.0216995] (3,4) [0.0219544] (4,4) [0.0224053] (5,4) [0.0225426] (6,4) [0.0226602] (7,4) [0.022719] (8,4) [0.0228857] (9,4) [0.0229739] (1,5) [0.0207681] (2,5) [0.0216504] (3,5) [0.0219936] (4,5) [0.0223269] (5,5) [0.0227092] (6,5) [0.0227288] (7,5) [0.0228563] (8,5) [0.0229837] (9,5) [0.0230131] (1,6) [0.020876] (2,6) [0.0218465] (3,6) [0.0221308] (4,6) [0.0222975] (5,6) [0.0224739] (6,6) [0.022719] (7,6) [0.0227779] (8,6) [0.0228367] (9,6) [0.0229641] (1,7) [0.0207387] (2,7) [0.0216602] (3,7) [0.0219544] (4,7) [0.022219] (5,7) [0.0224053] (6,7) [0.0225426] (7,7) [0.0229837] (8,7) [0.0229151] (9,7) [0.0229837] (1,8) [0.0208662] (2,8) [0.021572] (3,8) [0.021974] (4,8) [0.0221504] (5,8) [0.0223269] (6,8) [0.0225426] (7,8) [0.0226798] (8,8) [0.0230229] (9,8) [0.0230425] (1,9) [0.0209936] (2,9) [0.0218073] (3,9) [0.022072] (4,9) [0.0223073] (5,9) [0.0224347] (6,9) [0.0225622] (7,9) [0.0227092] (8,9) [0.0228171] (9,9) [0.0230524]};
\nextgroupplot[point meta min=0.0206995, point meta max=0.0231994, title={$\rho{=}1$}, colorbar right, colorbar style={hmbar, height=0.0962\textwidth, ytick={0.0206995,0.0231994}, yticklabels={0.0207,0.0232}}]
\addplot[matrix plot*, point meta=explicit, mesh/cols=9] coordinates {(1,1) [0.021023] (2,1) [0.0216995] (3,1) [0.0218465] (4,1) [0.021974] (5,1) [0.0220818] (6,1) [0.0221308] (7,1) [0.0222387] (8,1) [0.0222975] (9,1) [0.0223563] (1,2) [0.0206995] (2,2) [0.0217093] (3,2) [0.0219445] (4,2) [0.022023] (5,2) [0.0220426] (6,2) [0.02217] (7,2) [0.022219] (8,2) [0.0223073] (9,2) [0.0223857] (1,3) [0.0206995] (2,3) [0.0213269] (3,3) [0.0219544] (4,3) [0.0219445] (5,3) [0.0220426] (6,3) [0.0221014] (7,3) [0.0221896] (8,3) [0.0223269] (9,3) [0.0223073] (1,4) [0.0206995] (2,4) [0.0213073] (3,4) [0.021474] (4,4) [0.0220622] (5,4) [0.0220132] (6,4) [0.0221406] (7,4) [0.0221994] (8,4) [0.022219] (9,4) [0.0222975] (1,5) [0.0206995] (2,5) [0.0213269] (3,5) [0.0214642] (4,5) [0.02167] (5,5) [0.0222583] (6,5) [0.0221602] (7,5) [0.0222975] (8,5) [0.0223563] (9,5) [0.0223269] (1,6) [0.0206995] (2,6) [0.0212387] (3,6) [0.0214936] (4,6) [0.0217191] (5,6) [0.0217681] (6,6) [0.0222779] (7,6) [0.0222387] (8,6) [0.0223269] (9,6) [0.0223563] (1,7) [0.0206995] (2,7) [0.0212093] (3,7) [0.0215132] (4,7) [0.0216897] (5,7) [0.0217485] (6,7) [0.0219445] (7,7) [0.0224641] (8,7) [0.0223759] (9,7) [0.0223367] (1,8) [0.0206995] (2,8) [0.0212779] (3,8) [0.021523] (4,8) [0.0217093] (5,8) [0.0217583] (6,8) [0.0218465] (7,8) [0.0220034] (8,8) [0.022523] (9,8) [0.0223367] (1,9) [0.0206995] (2,9) [0.0212779] (3,9) [0.0216112] (4,9) [0.0218269] (5,9) [0.0219642] (6,9) [0.0220034] (7,9) [0.0221014] (8,9) [0.0221602] (9,9) [0.0226798]};
\nextgroupplot[point meta min=96.8888, point meta max=151.887, ylabel={\hmrow{Write}}]
\addplot[matrix plot*, point meta=explicit, mesh/cols=9] coordinates {(1,1) [151.887] (2,1) [142.181] (3,1) [144.77] (4,1) [139.162] (5,1) [136.789] (6,1) [133.77] (7,1) [130.103] (8,1) [132.044] (9,1) [131.613] (1,2) [151.887] (2,2) [146.926] (3,2) [141.75] (4,2) [135.927] (5,2) [132.907] (6,2) [130.966] (7,2) [130.75] (8,2) [130.103] (9,2) [127.084] (1,3) [151.887] (2,3) [146.064] (3,3) [143.907] (4,3) [138.731] (5,3) [134.417] (6,3) [132.044] (7,3) [135.064] (8,3) [132.26] (9,3) [129.241] (1,4) [151.887] (2,4) [147.358] (3,4) [141.103] (4,4) [144.77] (5,4) [135.28] (6,4) [133.339] (7,4) [133.986] (8,4) [130.103] (9,4) [128.162] (1,5) [151.887] (2,5) [144.554] (3,5) [139.378] (4,5) [140.456] (5,5) [142.613] (6,5) [134.633] (7,5) [132.692] (8,5) [131.182] (9,5) [128.809] (1,6) [151.887] (2,6) [144.554] (3,6) [136.789] (4,6) [137.868] (5,6) [135.927] (6,6) [139.378] (7,6) [132.044] (8,6) [131.182] (9,6) [132.26] (1,7) [151.887] (2,7) [146.711] (3,7) [141.75] (4,7) [136.789] (5,7) [133.339] (6,7) [133.339] (7,7) [135.711] (8,7) [130.966] (9,7) [130.103] (1,8) [151.887] (2,8) [146.064] (3,8) [140.887] (4,8) [138.731] (5,8) [137.005] (6,8) [130.966] (7,8) [129.025] (8,8) [135.064] (9,8) [132.044] (1,9) [151.887] (2,9) [142.828] (3,9) [144.77] (4,9) [142.181] (5,9) [135.28] (6,9) [135.064] (7,9) [129.241] (8,9) [131.182] (9,9) [135.711]};
\nextgroupplot[point meta min=96.8888, point meta max=151.887]
\addplot[matrix plot*, point meta=explicit, mesh/cols=9] coordinates {(1,1) [147.789] (2,1) [133.339] (3,1) [125.574] (4,1) [123.417] (5,1) [121.692] (6,1) [119.104] (7,1) [116.731] (8,1) [117.163] (9,1) [115.222] (1,2) [149.514] (2,2) [138.946] (3,2) [125.358] (4,2) [121.692] (5,2) [121.261] (6,2) [120.614] (7,2) [115.653] (8,2) [116.084] (9,2) [115.222] (1,3) [145.417] (2,3) [129.241] (3,3) [135.28] (4,3) [122.77] (5,3) [120.614] (6,3) [119.104] (7,3) [118.888] (8,3) [114.143] (9,3) [117.81] (1,4) [150.377] (2,4) [130.535] (3,4) [129.672] (4,4) [136.789] (5,4) [123.633] (6,4) [120.182] (7,4) [119.319] (8,4) [119.104] (9,4) [113.712] (1,5) [145.632] (2,5) [132.692] (3,5) [126.653] (4,5) [122.986] (5,5) [133.986] (6,5) [124.28] (7,5) [119.319] (8,5) [118.025] (9,5) [117.594] (1,6) [149.083] (2,6) [131.613] (3,6) [125.574] (4,6) [124.711] (5,6) [121.261] (6,6) [130.966] (7,6) [120.398] (8,6) [120.829] (9,6) [114.143] (1,7) [149.514] (2,7) [129.888] (3,7) [127.084] (4,7) [119.104] (5,7) [120.182] (6,7) [117.594] (7,7) [126.437] (8,7) [115.653] (9,7) [111.339] (1,8) [149.514] (2,8) [129.888] (3,8) [122.77] (4,8) [122.77] (5,8) [121.261] (6,8) [116.947] (7,8) [116.516] (8,8) [127.515] (9,8) [115.006] (1,9) [143.907] (2,9) [129.888] (3,9) [122.986] (4,9) [125.79] (5,9) [119.104] (6,9) [116.731] (7,9) [115.653] (8,9) [114.79] (9,9) [129.672]};
\nextgroupplot[point meta min=96.8888, point meta max=151.887]
\addplot[matrix plot*, point meta=explicit, mesh/cols=9] coordinates {(1,1) [146.064] (2,1) [132.044] (3,1) [120.398] (4,1) [120.398] (5,1) [117.594] (6,1) [116.731] (7,1) [113.927] (8,1) [116.516] (9,1) [113.28] (1,2) [144.77] (2,2) [136.789] (3,2) [124.711] (4,2) [117.163] (5,2) [115.653] (6,2) [111.771] (7,2) [117.81] (8,2) [113.712] (9,2) [111.339] (1,3) [143.907] (2,3) [128.378] (3,3) [135.28] (4,3) [117.81] (5,3) [116.516] (6,3) [113.712] (7,3) [116.516] (8,3) [113.712] (9,3) [111.124] (1,4) [144.554] (2,4) [130.103] (3,4) [124.927] (4,4) [136.358] (5,4) [121.476] (6,4) [116.731] (7,4) [114.79] (8,4) [113.712] (9,4) [112.202] (1,5) [142.181] (2,5) [126.221] (3,5) [125.79] (4,5) [119.319] (5,5) [133.339] (6,5) [117.81] (7,5) [117.594] (8,5) [112.849] (9,5) [110.692] (1,6) [150.593] (2,6) [128.162] (3,6) [121.692] (4,6) [124.927] (5,6) [118.025] (6,6) [130.535] (7,6) [118.672] (8,6) [115.222] (9,6) [113.712] (1,7) [139.162] (2,7) [129.888] (3,7) [124.496] (4,7) [120.398] (5,7) [117.81] (6,7) [116.947] (7,7) [127.731] (8,7) [116.947] (9,7) [116.084] (1,8) [150.162] (2,8) [128.809] (3,8) [124.496] (4,8) [120.614] (5,8) [121.476] (6,8) [115.222] (7,8) [120.182] (8,8) [128.809] (9,8) [116.516] (1,9) [142.828] (2,9) [130.535] (3,9) [124.927] (4,9) [122.339] (5,9) [118.672] (6,9) [112.849] (7,9) [114.79] (8,9) [115.006] (9,9) [128.378]};
\nextgroupplot[point meta min=96.8888, point meta max=151.887]
\addplot[matrix plot*, point meta=explicit, mesh/cols=9] coordinates {(1,1) [149.514] (2,1) [135.28] (3,1) [126.437] (4,1) [122.77] (5,1) [120.829] (6,1) [118.672] (7,1) [118.672] (8,1) [117.163] (9,1) [116.516] (1,2) [147.358] (2,2) [141.319] (3,2) [126.868] (4,2) [121.476] (5,2) [117.81] (6,2) [118.888] (7,2) [114.79] (8,2) [113.712] (9,2) [113.065] (1,3) [147.573] (2,3) [133.77] (3,3) [138.299] (4,3) [123.633] (5,3) [123.417] (6,3) [119.104] (7,3) [118.888] (8,3) [116.084] (9,3) [116.516] (1,4) [147.573] (2,4) [132.26] (3,4) [126.221] (4,4) [140.24] (5,4) [122.123] (6,4) [119.535] (7,4) [114.79] (8,4) [117.163] (9,4) [115.006] (1,5) [149.73] (2,5) [136.789] (3,5) [126.868] (4,5) [126.653] (5,5) [136.789] (6,5) [122.339] (7,5) [118.241] (8,5) [116.731] (9,5) [117.81] (1,6) [145.632] (2,6) [138.084] (3,6) [129.456] (4,6) [122.123] (5,6) [120.614] (6,6) [133.77] (7,6) [121.692] (8,6) [120.398] (9,6) [116.947] (1,7) [148.22] (2,7) [131.613] (3,7) [127.947] (4,7) [126.868] (5,7) [121.261] (6,7) [120.398] (7,7) [130.966] (8,7) [119.104] (9,7) [117.594] (1,8) [147.573] (2,8) [131.613] (3,8) [128.162] (4,8) [124.064] (5,8) [122.986] (6,8) [120.398] (7,8) [117.81] (8,8) [132.044] (9,8) [121.261] (1,9) [143.475] (2,9) [133.339] (3,9) [125.358] (4,9) [121.476] (5,9) [122.986] (6,9) [119.535] (7,9) [114.79] (8,9) [119.319] (9,9) [131.613]};
\nextgroupplot[point meta min=96.8888, point meta max=151.887, colorbar right, colorbar style={hmbar, height=0.0962\textwidth, ytick={96.8888,151.887}, yticklabels={96.9,152}}]
\addplot[matrix plot*, point meta=explicit, mesh/cols=9] coordinates {(1,1) [144.985] (2,1) [122.123] (3,1) [111.986] (4,1) [105.3] (5,1) [102.496] (6,1) [99.9083] (7,1) [101.202] (8,1) [96.8888] (9,1) [96.8888] (1,2) [140.24] (2,2) [135.927] (3,2) [115.869] (4,2) [107.457] (5,2) [102.928] (6,2) [97.7515] (7,2) [96.8888] (8,2) [96.8888] (9,2) [96.8888] (1,3) [137.436] (2,3) [121.476] (3,3) [132.907] (4,3) [107.457] (5,3) [102.496] (6,3) [102.496] (7,3) [96.8888] (8,3) [96.8888] (9,3) [96.8888] (1,4) [137.436] (2,4) [120.398] (3,4) [111.986] (4,4) [135.064] (5,4) [104.869] (6,4) [101.202] (7,4) [100.555] (8,4) [98.3986] (9,4) [99.0456] (1,5) [136.142] (2,5) [121.692] (3,5) [110.692] (4,5) [109.614] (5,5) [131.613] (6,5) [110.045] (7,5) [104.653] (8,5) [101.202] (9,5) [97.3202] (1,6) [141.75] (2,6) [122.77] (3,6) [116.731] (4,6) [108.967] (5,6) [104.653] (6,6) [127.947] (7,6) [106.379] (8,6) [101.849] (9,6) [96.8888] (1,7) [140.456] (2,7) [124.496] (3,7) [114.79] (4,7) [108.104] (5,7) [106.81] (6,7) [102.496] (7,7) [122.339] (8,7) [103.359] (9,7) [100.555] (1,8) [137.868] (2,8) [122.77] (3,8) [113.065] (4,8) [109.614] (5,8) [104.006] (6,8) [102.496] (7,8) [102.496] (8,8) [126.868] (9,8) [104.006] (1,9) [139.378] (2,9) [123.633] (3,9) [115.653] (4,9) [111.339] (5,9) [108.967] (6,9) [102.928] (7,9) [102.928] (8,9) [101.202] (9,9) [128.594]};
\end{groupplot}
\end{tikzpicture}

%% file: assets/rho_3panel_vert_tokencount.tex
\begin{tikzpicture}[fteframe]
\begin{groupplot}[group style={group size=1 by 3,
    vertical sep=0.055\textwidth, x descriptions at=edge bottom},
  fte, scale only axis, width=0.27\textwidth, height=0.14\textwidth,
  title style={yshift=-4pt},
  xmin=-100, xmax=2150, xtick={0,1024,2048},
  xticklabels={0,195k,389k},
  ymin=0.3, ymax=0.92, ytick={0.4,0.6,0.8},
  xlabel={Avg.\ context tokens}]
\nextgroupplot[title={Easy setting}, legend to name=rholegend, legend columns=3]
\addplot[hard] coordinates {(0,0.8216) (512,0.4984) (1024,0.3852) (1536,0.4208) (2048,0.3476)};
\addlegendentry{$\rho{=}0$}
\addplot[mix] coordinates {(0,0.8499) (512,0.8070) (1024,0.7303) (1536,0.7119) (2048,0.6462)};
\addlegendentry{$\rho{=}0.3$}
\addplot[easy] coordinates {(0,0.8589) (512,0.8145) (1024,0.7812) (1536,0.7499) (2048,0.6868)};
\addlegendentry{$\rho{=}1$}
\nextgroupplot[title={Hard setting}, ylabel={Token recall}]
\addplot[hard, forget plot] coordinates {(0,0.7968) (512,0.7322) (1024,0.6916) (1536,0.6775) (2048,0.5899)};
\addplot[mix, forget plot] coordinates {(0,0.7902) (512,0.6931) (1024,0.6911) (1536,0.7225) (2048,0.6254)};
\addplot[easy, forget plot] coordinates {(0,0.7786) (512,0.6353) (1024,0.6029) (1536,0.5873) (2048,0.5637)};
\nextgroupplot[title={Average}]
\addplot[hard, forget plot] coordinates {(0,0.8093) (512,0.6176) (1024,0.5464) (1536,0.5522) (2048,0.4712)};
\addplot[mix, forget plot] coordinates {(0,0.8203) (512,0.7489) (1024,0.7097) (1536,0.7173) (2048,0.6356)};
\addplot[easy, forget plot] coordinates {(0,0.8191) (512,0.7231) (1024,0.6874) (1536,0.6667) (2048,0.6240)};
\end{groupplot}
\node[anchor=north, yshift=-5pt] at (current bounding box.south) {\ref{rholegend}};
\end{tikzpicture}

%% file: assets/tab_lora_hparams.tex
\small
\setlength{\tabcolsep}{4pt}
\renewcommand{\arraystretch}{0.95}
\begin{tabular}{ccccc}
\toprule
\textbf{Rank $\bm{r}$} & \textbf{$\bm{\alpha}$} & \textbf{Optimizer} & \textbf{LR} & \textbf{Precision} \\
\midrule
32 & 64 & AdamW & $4$--$5\times10^{-5}$ & bf16 \\
\bottomrule
\end{tabular}%

%% file: assets/state_tuned.tex
\setlength{\hmpw}{\textwidth}%
\begin{subfigure}[t]{0.49\hmpw}\vspace{0pt}
\centering
\begin{tikzpicture}[fteframe]
\begin{groupplot}[group style={group name=hmg, group size=4 by 4,
    horizontal sep=0.008\hmpw, vertical sep=0.012\hmpw,
    x descriptions at=edge bottom, y descriptions at=edge left},
  heatmap, width=0.0855\hmpw, height=0.0855\hmpw,
  xlabel={}]
\nextgroupplot[point meta min=0.3254, point meta max=0.3616, title={QE}, ylabel={\hmrow{State RMS}}]
\addplot[matrix plot*, point meta=explicit, mesh/cols=9] coordinates {(1,1) [0.3408] (2,1) [0.341] (3,1) [0.3439] (4,1) [0.3423] (5,1) [0.3426] (6,1) [0.3409] (7,1) [0.3438] (8,1) [0.3403] (9,1) [0.3414] (1,2) [0.3406] (2,2) [0.3434] (3,2) [0.3432] (4,2) [0.3426] (5,2) [0.3429] (6,2) [0.3424] (7,2) [0.3413] (8,2) [0.3409] (9,2) [0.3419] (1,3) [0.3389] (2,3) [0.344] (3,3) [0.3422] (4,3) [0.3412] (5,3) [0.3426] (6,3) [0.344] (7,3) [0.3427] (8,3) [0.3422] (9,3) [0.3403] (1,4) [0.3387] (2,4) [0.3431] (3,4) [0.3429] (4,4) [0.3441] (5,4) [0.3428] (6,4) [0.3394] (7,4) [0.3426] (8,4) [0.3438] (9,4) [0.3428] (1,5) [0.3431] (2,5) [0.3438] (3,5) [0.3429] (4,5) [0.3426] (5,5) [0.3428] (6,5) [0.3418] (7,5) [0.3428] (8,5) [0.3411] (9,5) [0.3414] (1,6) [0.3428] (2,6) [0.3448] (3,6) [0.3413] (4,6) [0.3434] (5,6) [0.3428] (6,6) [0.3402] (7,6) [0.3414] (8,6) [0.3413] (9,6) [0.3409] (1,7) [0.3407] (2,7) [0.3435] (3,7) [0.343] (4,7) [0.3425] (5,7) [0.3435] (6,7) [0.3421] (7,7) [0.34] (8,7) [0.3423] (9,7) [0.341] (1,8) [0.3408] (2,8) [0.3429] (3,8) [0.3419] (4,8) [0.3421] (5,8) [0.3421] (6,8) [0.3409] (7,8) [0.341] (8,8) [0.3424] (9,8) [0.3402] (1,9) [0.3398] (2,9) [0.345] (3,9) [0.3431] (4,9) [0.3413] (5,9) [0.3418] (6,9) [0.3431] (7,9) [0.3416] (8,9) [0.3424] (9,9) [0.3402]};
\nextgroupplot[point meta min=0.3254, point meta max=0.3616, title={QS}]
\addplot[matrix plot*, point meta=explicit, mesh/cols=9] coordinates {(1,1) [0.3422] (2,1) [0.3413] (3,1) [0.3441] (4,1) [0.3425] (5,1) [0.3427] (6,1) [0.341] (7,1) [0.3439] (8,1) [0.3405] (9,1) [0.3416] (1,2) [0.3417] (2,2) [0.3434] (3,2) [0.3435] (4,2) [0.3428] (5,2) [0.3431] (6,2) [0.3426] (7,2) [0.3415] (8,2) [0.3411] (9,2) [0.3422] (1,3) [0.3402] (2,3) [0.344] (3,3) [0.3422] (4,3) [0.3414] (5,3) [0.3429] (6,3) [0.3441] (7,3) [0.3428] (8,3) [0.3424] (9,3) [0.3405] (1,4) [0.3401] (2,4) [0.3431] (3,4) [0.343] (4,4) [0.3441] (5,4) [0.343] (6,4) [0.3396] (7,4) [0.3428] (8,4) [0.344] (9,4) [0.3431] (1,5) [0.3441] (2,5) [0.3439] (3,5) [0.343] (4,5) [0.3427] (5,5) [0.3429] (6,5) [0.342] (7,5) [0.343] (8,5) [0.3412] (9,5) [0.3417] (1,6) [0.3439] (2,6) [0.3447] (3,6) [0.3413] (4,6) [0.3435] (5,6) [0.3429] (6,6) [0.34] (7,6) [0.3416] (8,6) [0.3415] (9,6) [0.3411] (1,7) [0.3418] (2,7) [0.3435] (3,7) [0.343] (4,7) [0.3426] (5,7) [0.3437] (6,7) [0.3422] (7,7) [0.3401] (8,7) [0.3424] (9,7) [0.3413] (1,8) [0.3421] (2,8) [0.3429] (3,8) [0.342] (4,8) [0.3421] (5,8) [0.3422] (6,8) [0.3411] (7,8) [0.3412] (8,8) [0.3423] (9,8) [0.3405] (1,9) [0.3412] (2,9) [0.345] (3,9) [0.3432] (4,9) [0.3415] (5,9) [0.3419] (6,9) [0.3432] (7,9) [0.3418] (8,9) [0.3425] (9,9) [0.3404]};
\nextgroupplot[point meta min=0.3254, point meta max=0.3616, title={QE}]
\addplot[matrix plot*, point meta=explicit, mesh/cols=9] coordinates {(1,1) [0.3309] (2,1) [0.3414] (3,1) [0.3475] (4,1) [0.3509] (5,1) [0.3536] (6,1) [0.356] (7,1) [0.3574] (8,1) [0.3597] (9,1) [0.3604] (1,2) [0.3316] (2,2) [0.3416] (3,2) [0.347] (4,2) [0.3506] (5,2) [0.354] (6,2) [0.3561] (7,2) [0.3582] (8,2) [0.3596] (9,2) [0.3612] (1,3) [0.3297] (2,3) [0.3416] (3,3) [0.3473] (4,3) [0.3507] (5,3) [0.3543] (6,3) [0.357] (7,3) [0.358] (8,3) [0.3593] (9,3) [0.3608] (1,4) [0.3305] (2,4) [0.3416] (3,4) [0.3472] (4,4) [0.3521] (5,4) [0.3545] (6,4) [0.3563] (7,4) [0.3585] (8,4) [0.36] (9,4) [0.3616] (1,5) [0.3328] (2,5) [0.3432] (3,5) [0.3484] (4,5) [0.3521] (5,5) [0.355] (6,5) [0.3565] (7,5) [0.3587] (8,5) [0.3604] (9,5) [0.3615] (1,6) [0.3338] (2,6) [0.3435] (3,6) [0.3489] (4,6) [0.3524] (5,6) [0.3546] (6,6) [0.356] (7,6) [0.3585] (8,6) [0.3597] (9,6) [0.3607] (1,7) [0.3329] (2,7) [0.3428] (3,7) [0.3484] (4,7) [0.3514] (5,7) [0.3544] (6,7) [0.3567] (7,7) [0.3584] (8,7) [0.3604] (9,7) [0.3616] (1,8) [0.3314] (2,8) [0.3414] (3,8) [0.3477] (4,8) [0.3512] (5,8) [0.3537] (6,8) [0.3554] (7,8) [0.357] (8,8) [0.3594] (9,8) [0.3605] (1,9) [0.3323] (2,9) [0.3434] (3,9) [0.3478] (4,9) [0.3511] (5,9) [0.3543] (6,9) [0.3567] (7,9) [0.3581] (8,9) [0.3601] (9,9) [0.361]};
\nextgroupplot[point meta min=0.3254, point meta max=0.3616, title={QS}, colorbar right, colorbar style={hmbar, height=0.06327\hmpw, ytick={0.3254,0.3616}, yticklabels={0.325,0.362}}]
\addplot[matrix plot*, point meta=explicit, mesh/cols=9] coordinates {(1,1) [0.3288] (2,1) [0.336] (3,1) [0.3383] (4,1) [0.3397] (5,1) [0.3408] (6,1) [0.3425] (7,1) [0.3434] (8,1) [0.3452] (9,1) [0.3451] (1,2) [0.3266] (2,2) [0.3328] (3,2) [0.3387] (4,2) [0.3403] (5,2) [0.3421] (6,2) [0.3431] (7,2) [0.3449] (8,2) [0.3454] (9,2) [0.3465] (1,3) [0.3254] (2,3) [0.33] (3,3) [0.3351] (4,3) [0.3399] (5,3) [0.3424] (6,3) [0.3443] (7,3) [0.3443] (8,3) [0.3449] (9,3) [0.3462] (1,4) [0.3262] (2,4) [0.3311] (3,4) [0.3333] (4,4) [0.3384] (5,4) [0.3422] (6,4) [0.3432] (7,4) [0.3448] (8,4) [0.3455] (9,4) [0.3472] (1,5) [0.3272] (2,5) [0.3309] (3,5) [0.3332] (4,5) [0.3354] (5,5) [0.3389] (6,5) [0.3431] (7,5) [0.3444] (8,5) [0.3458] (9,5) [0.3472] (1,6) [0.3282] (2,6) [0.3316] (3,6) [0.335] (4,6) [0.3368] (5,6) [0.338] (6,6) [0.3393] (7,6) [0.3438] (8,6) [0.3453] (9,6) [0.3457] (1,7) [0.3274] (2,7) [0.3311] (3,7) [0.3342] (4,7) [0.3352] (5,7) [0.3371] (6,7) [0.3385] (7,7) [0.3403] (8,7) [0.3442] (9,7) [0.346] (1,8) [0.3268] (2,8) [0.3305] (3,8) [0.3341] (4,8) [0.336] (5,8) [0.3375] (6,8) [0.3384] (7,8) [0.3391] (8,8) [0.3415] (9,8) [0.3451] (1,9) [0.3275] (2,9) [0.3317] (3,9) [0.3337] (4,9) [0.3357] (5,9) [0.3376] (6,9) [0.3389] (7,9) [0.3397] (8,9) [0.3416] (9,9) [0.3423]};
\nextgroupplot[point meta min=7.099, point meta max=7.259, ylabel={\hmrow{Decay gate}}]
\addplot[matrix plot*, point meta=explicit, mesh/cols=9] coordinates {(1,1) [7.168] (2,1) [7.154] (3,1) [7.168] (4,1) [7.17] (5,1) [7.149] (6,1) [7.146] (7,1) [7.174] (8,1) [7.146] (9,1) [7.149] (1,2) [7.164] (2,2) [7.166] (3,2) [7.165] (4,2) [7.148] (5,2) [7.162] (6,2) [7.154] (7,2) [7.146] (8,2) [7.147] (9,2) [7.151] (1,3) [7.144] (2,3) [7.168] (3,3) [7.146] (4,3) [7.147] (5,3) [7.15] (6,3) [7.167] (7,3) [7.165] (8,3) [7.166] (9,3) [7.146] (1,4) [7.145] (2,4) [7.164] (3,4) [7.159] (4,4) [7.167] (5,4) [7.172] (6,4) [7.121] (7,4) [7.16] (8,4) [7.171] (9,4) [7.168] (1,5) [7.187] (2,5) [7.167] (3,5) [7.149] (4,5) [7.146] (5,5) [7.165] (6,5) [7.15] (7,5) [7.17] (8,5) [7.143] (9,5) [7.15] (1,6) [7.178] (2,6) [7.166] (3,6) [7.128] (4,6) [7.167] (5,6) [7.153] (6,6) [7.132] (7,6) [7.15] (8,6) [7.168] (9,6) [7.14] (1,7) [7.156] (2,7) [7.168] (3,7) [7.162] (4,7) [7.146] (5,7) [7.163] (6,7) [7.152] (7,7) [7.141] (8,7) [7.163] (9,7) [7.152] (1,8) [7.176] (2,8) [7.163] (3,8) [7.149] (4,8) [7.156] (5,8) [7.149] (6,8) [7.152] (7,8) [7.135] (8,8) [7.158] (9,8) [7.154] (1,9) [7.152] (2,9) [7.183] (3,9) [7.149] (4,9) [7.138] (5,9) [7.13] (6,9) [7.159] (7,9) [7.14] (8,9) [7.156] (9,9) [7.136]};
\nextgroupplot[point meta min=7.099, point meta max=7.259]
\addplot[matrix plot*, point meta=explicit, mesh/cols=9] coordinates {(1,1) [7.17] (2,1) [7.153] (3,1) [7.169] (4,1) [7.172] (5,1) [7.15] (6,1) [7.147] (7,1) [7.175] (8,1) [7.147] (9,1) [7.161] (1,2) [7.166] (2,2) [7.164] (3,2) [7.167] (4,2) [7.15] (5,2) [7.163] (6,2) [7.156] (7,2) [7.147] (8,2) [7.148] (9,2) [7.164] (1,3) [7.149] (2,3) [7.164] (3,3) [7.146] (4,3) [7.149] (5,3) [7.152] (6,3) [7.168] (7,3) [7.166] (8,3) [7.167] (9,3) [7.157] (1,4) [7.149] (2,4) [7.16] (3,4) [7.159] (4,4) [7.169] (5,4) [7.174] (6,4) [7.123] (7,4) [7.161] (8,4) [7.172] (9,4) [7.18] (1,5) [7.19] (2,5) [7.164] (3,5) [7.149] (4,5) [7.147] (5,5) [7.166] (6,5) [7.152] (7,5) [7.171] (8,5) [7.144] (9,5) [7.161] (1,6) [7.183] (2,6) [7.164] (3,6) [7.128] (4,6) [7.168] (5,6) [7.153] (6,6) [7.134] (7,6) [7.151] (8,6) [7.169] (9,6) [7.153] (1,7) [7.161] (2,7) [7.167] (3,7) [7.162] (4,7) [7.146] (5,7) [7.164] (6,7) [7.153] (7,7) [7.143] (8,7) [7.164] (9,7) [7.164] (1,8) [7.179] (2,8) [7.16] (3,8) [7.149] (4,8) [7.156] (5,8) [7.15] (6,8) [7.153] (7,8) [7.136] (8,8) [7.159] (9,8) [7.167] (1,9) [7.156] (2,9) [7.18] (3,9) [7.148] (4,9) [7.139] (5,9) [7.131] (6,9) [7.16] (7,9) [7.141] (8,9) [7.157] (9,9) [7.148]};
\nextgroupplot[point meta min=7.099, point meta max=7.259]
\addplot[matrix plot*, point meta=explicit, mesh/cols=9] coordinates {(1,1) [7.114] (2,1) [7.112] (3,1) [7.125] (4,1) [7.138] (5,1) [7.116] (6,1) [7.125] (7,1) [7.141] (8,1) [7.128] (9,1) [7.124] (1,2) [7.122] (2,2) [7.118] (3,2) [7.128] (4,2) [7.122] (5,2) [7.126] (6,2) [7.125] (7,2) [7.127] (8,2) [7.123] (9,2) [7.127] (1,3) [7.099] (2,3) [7.118] (3,3) [7.116] (4,3) [7.121] (5,3) [7.123] (6,3) [7.138] (7,3) [7.126] (8,3) [7.136] (9,3) [7.131] (1,4) [7.117] (2,4) [7.123] (3,4) [7.124] (4,4) [7.132] (5,4) [7.131] (6,4) [7.116] (7,4) [7.141] (8,4) [7.132] (9,4) [7.142] (1,5) [7.123] (2,5) [7.126] (3,5) [7.104] (4,5) [7.107] (5,5) [7.131] (6,5) [7.124] (7,5) [7.129] (8,5) [7.126] (9,5) [7.127] (1,6) [7.13] (2,6) [7.118] (3,6) [7.109] (4,6) [7.135] (5,6) [7.123] (6,6) [7.11] (7,6) [7.12] (8,6) [7.143] (9,6) [7.124] (1,7) [7.119] (2,7) [7.12] (3,7) [7.129] (4,7) [7.105] (5,7) [7.126] (6,7) [7.118] (7,7) [7.126] (8,7) [7.133] (9,7) [7.14] (1,8) [7.132] (2,8) [7.119] (3,8) [7.119] (4,8) [7.135] (5,8) [7.121] (6,8) [7.131] (7,8) [7.114] (8,8) [7.131] (9,8) [7.136] (1,9) [7.115] (2,9) [7.133] (3,9) [7.111] (4,9) [7.121] (5,9) [7.108] (6,9) [7.129] (7,9) [7.109] (8,9) [7.129] (9,9) [7.125]};
\nextgroupplot[point meta min=7.099, point meta max=7.259, colorbar right, colorbar style={hmbar, height=0.06327\hmpw, ytick={7.099,7.259}, yticklabels={7.10,7.26}}]
\addplot[matrix plot*, point meta=explicit, mesh/cols=9] coordinates {(1,1) [7.179] (2,1) [7.245] (3,1) [7.251] (4,1) [7.254] (5,1) [7.23] (6,1) [7.236] (7,1) [7.245] (8,1) [7.231] (9,1) [7.234] (1,2) [7.246] (2,2) [7.165] (3,2) [7.259] (4,2) [7.248] (5,2) [7.245] (6,2) [7.235] (7,2) [7.238] (8,2) [7.233] (9,2) [7.233] (1,3) [7.224] (2,3) [7.248] (3,3) [7.155] (4,3) [7.248] (5,3) [7.245] (6,3) [7.255] (7,3) [7.239] (8,3) [7.246] (9,3) [7.249] (1,4) [7.239] (2,4) [7.245] (3,4) [7.238] (4,4) [7.174] (5,4) [7.251] (6,4) [7.235] (7,4) [7.251] (8,4) [7.241] (9,4) [7.257] (1,5) [7.252] (2,5) [7.253] (3,5) [7.226] (4,5) [7.216] (5,5) [7.159] (6,5) [7.243] (7,5) [7.248] (8,5) [7.236] (9,5) [7.244] (1,6) [7.257] (2,6) [7.236] (3,6) [7.226] (4,6) [7.241] (5,6) [7.225] (6,6) [7.136] (7,6) [7.234] (8,6) [7.253] (9,6) [7.239] (1,7) [7.237] (2,7) [7.245] (3,7) [7.242] (4,7) [7.215] (5,7) [7.23] (6,7) [7.221] (7,7) [7.151] (8,7) [7.246] (9,7) [7.257] (1,8) [7.257] (2,8) [7.243] (3,8) [7.234] (4,8) [7.249] (5,8) [7.235] (6,8) [7.235] (7,8) [7.214] (8,8) [7.159] (9,8) [7.254] (1,9) [7.243] (2,9) [7.253] (3,9) [7.227] (4,9) [7.238] (5,9) [7.217] (6,9) [7.229] (7,9) [7.206] (8,9) [7.225] (9,9) [7.155]};
\nextgroupplot[point meta min=0.5146, point meta max=0.5735, ylabel={\hmrow{Erase}}]
\addplot[matrix plot*, point meta=explicit, mesh/cols=9] coordinates {(1,1) [0.5707] (2,1) [0.5611] (3,1) [0.5714] (4,1) [0.5643] (5,1) [0.5708] (6,1) [0.5657] (7,1) [0.5734] (8,1) [0.5623] (9,1) [0.5678] (1,2) [0.5659] (2,2) [0.5675] (3,2) [0.5673] (4,2) [0.5674] (5,2) [0.5673] (6,2) [0.5684] (7,2) [0.5665] (8,2) [0.5679] (9,2) [0.5671] (1,3) [0.5696] (2,3) [0.5676] (3,3) [0.568] (4,3) [0.5667] (5,3) [0.5646] (6,3) [0.5628] (7,3) [0.5693] (8,3) [0.5687] (9,3) [0.5654] (1,4) [0.565] (2,4) [0.5625] (3,4) [0.5672] (4,4) [0.5644] (5,4) [0.5657] (6,4) [0.5621] (7,4) [0.5698] (8,4) [0.5701] (9,4) [0.5668] (1,5) [0.5709] (2,5) [0.5687] (3,5) [0.5686] (4,5) [0.5696] (5,5) [0.5701] (6,5) [0.5692] (7,5) [0.5699] (8,5) [0.5673] (9,5) [0.5679] (1,6) [0.566] (2,6) [0.568] (3,6) [0.563] (4,6) [0.5656] (5,6) [0.5703] (6,6) [0.5685] (7,6) [0.569] (8,6) [0.5661] (9,6) [0.5681] (1,7) [0.5653] (2,7) [0.5651] (3,7) [0.5652] (4,7) [0.572] (5,7) [0.5705] (6,7) [0.5685] (7,7) [0.565] (8,7) [0.5683] (9,7) [0.5629] (1,8) [0.5662] (2,8) [0.5661] (3,8) [0.5653] (4,8) [0.5649] (5,8) [0.5689] (6,8) [0.568] (7,8) [0.5688] (8,8) [0.5672] (9,8) [0.5635] (1,9) [0.5646] (2,9) [0.5634] (3,9) [0.569] (4,9) [0.5674] (5,9) [0.5671] (6,9) [0.5689] (7,9) [0.5717] (8,9) [0.571] (9,9) [0.5657]};
\nextgroupplot[point meta min=0.5146, point meta max=0.5735]
\addplot[matrix plot*, point meta=explicit, mesh/cols=9] coordinates {(1,1) [0.5697] (2,1) [0.5617] (3,1) [0.572] (4,1) [0.5648] (5,1) [0.5712] (6,1) [0.566] (7,1) [0.5735] (8,1) [0.5626] (9,1) [0.568] (1,2) [0.5656] (2,2) [0.5682] (3,2) [0.5677] (4,2) [0.5679] (5,2) [0.5677] (6,2) [0.5687] (7,2) [0.5668] (8,2) [0.5681] (9,2) [0.5673] (1,3) [0.5688] (2,3) [0.568] (3,3) [0.5684] (4,3) [0.5672] (5,3) [0.565] (6,3) [0.563] (7,3) [0.5695] (8,3) [0.5689] (9,3) [0.5657] (1,4) [0.5646] (2,4) [0.5634] (3,4) [0.5678] (4,4) [0.5648] (5,4) [0.566] (6,4) [0.5624] (7,4) [0.57] (8,4) [0.5703] (9,4) [0.5671] (1,5) [0.5702] (2,5) [0.5697] (3,5) [0.5694] (4,5) [0.5701] (5,5) [0.5702] (6,5) [0.5694] (7,5) [0.57] (8,5) [0.5675] (9,5) [0.5681] (1,6) [0.566] (2,6) [0.5687] (3,6) [0.5638] (4,6) [0.5661] (5,6) [0.5707] (6,6) [0.5685] (7,6) [0.5692] (8,6) [0.5662] (9,6) [0.5683] (1,7) [0.5644] (2,7) [0.5663] (3,7) [0.5662] (4,7) [0.5726] (5,7) [0.571] (6,7) [0.5688] (7,7) [0.5652] (8,7) [0.5685] (9,7) [0.563] (1,8) [0.5655] (2,8) [0.5673] (3,8) [0.5664] (4,8) [0.5654] (5,8) [0.5692] (6,8) [0.5684] (7,8) [0.5692] (8,8) [0.5672] (9,8) [0.5637] (1,9) [0.5637] (2,9) [0.5642] (3,9) [0.5697] (4,9) [0.5679] (5,9) [0.5676] (6,9) [0.5692] (7,9) [0.5721] (8,9) [0.5713] (9,9) [0.5658]};
\nextgroupplot[point meta min=0.5146, point meta max=0.5735]
\addplot[matrix plot*, point meta=explicit, mesh/cols=9] coordinates {(1,1) [0.5203] (2,1) [0.5154] (3,1) [0.5172] (4,1) [0.5146] (5,1) [0.5168] (6,1) [0.5172] (7,1) [0.5169] (8,1) [0.5156] (9,1) [0.5164] (1,2) [0.5212] (2,2) [0.5171] (3,2) [0.5162] (4,2) [0.5169] (5,2) [0.5159] (6,2) [0.516] (7,2) [0.5163] (8,2) [0.5166] (9,2) [0.5162] (1,3) [0.5207] (2,3) [0.5164] (3,3) [0.5161] (4,3) [0.5156] (5,3) [0.5156] (6,3) [0.5152] (7,3) [0.5161] (8,3) [0.5162] (9,3) [0.5166] (1,4) [0.5209] (2,4) [0.5155] (3,4) [0.5162] (4,4) [0.5157] (5,4) [0.515] (6,4) [0.5166] (7,4) [0.5171] (8,4) [0.5159] (9,4) [0.516] (1,5) [0.5192] (2,5) [0.5171] (3,5) [0.5169] (4,5) [0.5167] (5,5) [0.5161] (6,5) [0.517] (7,5) [0.516] (8,5) [0.5159] (9,5) [0.5167] (1,6) [0.5206] (2,6) [0.5176] (3,6) [0.5184] (4,6) [0.5153] (5,6) [0.5156] (6,6) [0.5167] (7,6) [0.5165] (8,6) [0.5164] (9,6) [0.5166] (1,7) [0.5196] (2,7) [0.5165] (3,7) [0.5149] (4,7) [0.5167] (5,7) [0.516] (6,7) [0.5166] (7,7) [0.5157] (8,7) [0.517] (9,7) [0.5154] (1,8) [0.5206] (2,8) [0.5161] (3,8) [0.5163] (4,8) [0.5156] (5,8) [0.5171] (6,8) [0.5161] (7,8) [0.5168] (8,8) [0.5168] (9,8) [0.5161] (1,9) [0.5196] (2,9) [0.5163] (3,9) [0.517] (4,9) [0.5162] (5,9) [0.5175] (6,9) [0.5158] (7,9) [0.5168] (8,9) [0.517] (9,9) [0.5167]};
\nextgroupplot[point meta min=0.5146, point meta max=0.5735, colorbar right, colorbar style={hmbar, height=0.06327\hmpw, ytick={0.5146,0.5735}, yticklabels={0.515,0.574}}]
\addplot[matrix plot*, point meta=explicit, mesh/cols=9] coordinates {(1,1) [0.5183] (2,1) [0.5202] (3,1) [0.5211] (4,1) [0.5198] (5,1) [0.5212] (6,1) [0.5221] (7,1) [0.5217] (8,1) [0.5199] (9,1) [0.5212] (1,2) [0.5199] (2,2) [0.5174] (3,2) [0.522] (4,2) [0.5217] (5,2) [0.5207] (6,2) [0.5207] (7,2) [0.5211] (8,2) [0.5216] (9,2) [0.5204] (1,3) [0.5198] (2,3) [0.5191] (3,3) [0.5171] (4,3) [0.5217] (5,3) [0.5212] (6,3) [0.5203] (7,3) [0.5216] (8,3) [0.5218] (9,3) [0.5218] (1,4) [0.5199] (2,4) [0.518] (3,4) [0.5194] (4,4) [0.5167] (5,4) [0.5205] (6,4) [0.5222] (7,4) [0.5218] (8,4) [0.5207] (9,4) [0.5209] (1,5) [0.5196] (2,5) [0.5199] (3,5) [0.521] (4,5) [0.5199] (5,5) [0.5169] (6,5) [0.5228] (7,5) [0.5218] (8,5) [0.5211] (9,5) [0.5213] (1,6) [0.5207] (2,6) [0.5198] (3,6) [0.5209] (4,6) [0.5183] (5,6) [0.5191] (6,6) [0.5173] (7,6) [0.5216] (8,6) [0.5216] (9,6) [0.5213] (1,7) [0.5184] (2,7) [0.5195] (3,7) [0.518] (4,7) [0.5203] (5,7) [0.5196] (6,7) [0.5201] (7,7) [0.5166] (8,7) [0.522] (9,7) [0.5207] (1,8) [0.5193] (2,8) [0.5188] (3,8) [0.5191] (4,8) [0.5198] (5,8) [0.5209] (6,8) [0.5196] (7,8) [0.5202] (8,8) [0.5172] (9,8) [0.5214] (1,9) [0.5197] (2,9) [0.5179] (3,9) [0.5201] (4,9) [0.5203] (5,9) [0.5205] (6,9) [0.519] (7,9) [0.5198] (8,9) [0.5205] (9,9) [0.5174]};
\nextgroupplot[point meta min=5.022, point meta max=6.177, ylabel={\hmrow{Write}}]
\addplot[matrix plot*, point meta=explicit, mesh/cols=9] coordinates {(1,1) [6.111] (2,1) [6.048] (3,1) [6.145] (4,1) [6.041] (5,1) [6.146] (6,1) [6.131] (7,1) [6.129] (8,1) [6.083] (9,1) [6.094] (1,2) [6.087] (2,2) [6.12] (3,2) [6.114] (4,2) [6.116] (5,2) [6.104] (6,2) [6.125] (7,2) [6.102] (8,2) [6.132] (9,2) [6.121] (1,3) [6.151] (2,3) [6.127] (3,3) [6.128] (4,3) [6.089] (5,3) [6.11] (6,3) [6.052] (7,3) [6.099] (8,3) [6.109] (9,3) [6.105] (1,4) [6.126] (2,4) [6.092] (3,4) [6.112] (4,4) [6.094] (5,4) [6.075] (6,4) [6.11] (7,4) [6.148] (8,4) [6.116] (9,4) [6.096] (1,5) [6.116] (2,5) [6.148] (3,5) [6.136] (4,5) [6.128] (5,5) [6.109] (6,5) [6.103] (7,5) [6.093] (8,5) [6.135] (9,5) [6.14] (1,6) [6.079] (2,6) [6.131] (3,6) [6.141] (4,6) [6.078] (5,6) [6.127] (6,6) [6.125] (7,6) [6.146] (8,6) [6.066] (9,6) [6.163] (1,7) [6.123] (2,7) [6.08] (3,7) [6.085] (4,7) [6.159] (5,7) [6.154] (6,7) [6.112] (7,7) [6.074] (8,7) [6.108] (9,7) [6.083] (1,8) [6.048] (2,8) [6.109] (3,8) [6.116] (4,8) [6.091] (5,8) [6.129] (6,8) [6.108] (7,8) [6.149] (8,8) [6.118] (9,8) [6.07] (1,9) [6.137] (2,9) [6.101] (3,9) [6.139] (4,9) [6.167] (5,9) [6.166] (6,9) [6.138] (7,9) [6.174] (8,9) [6.164] (9,9) [6.112]};
\nextgroupplot[point meta min=5.022, point meta max=6.177]
\addplot[matrix plot*, point meta=explicit, mesh/cols=9] coordinates {(1,1) [6.1] (2,1) [6.053] (3,1) [6.15] (4,1) [6.043] (5,1) [6.148] (6,1) [6.133] (7,1) [6.129] (8,1) [6.085] (9,1) [6.091] (1,2) [6.087] (2,2) [6.118] (3,2) [6.114] (4,2) [6.118] (5,2) [6.106] (6,2) [6.126] (7,2) [6.104] (8,2) [6.133] (9,2) [6.117] (1,3) [6.138] (2,3) [6.13] (3,3) [6.126] (4,3) [6.092] (5,3) [6.112] (6,3) [6.053] (7,3) [6.099] (8,3) [6.109] (9,3) [6.103] (1,4) [6.123] (2,4) [6.099] (3,4) [6.116] (4,4) [6.092] (5,4) [6.075] (6,4) [6.11] (7,4) [6.149] (8,4) [6.116] (9,4) [6.094] (1,5) [6.109] (2,5) [6.154] (3,5) [6.141] (4,5) [6.133] (5,5) [6.106] (6,5) [6.104] (7,5) [6.093] (8,5) [6.135] (9,5) [6.137] (1,6) [6.078] (2,6) [6.135] (3,6) [6.145] (4,6) [6.081] (5,6) [6.131] (6,6) [6.113] (7,6) [6.145] (8,6) [6.065] (9,6) [6.159] (1,7) [6.108] (2,7) [6.085] (3,7) [6.092] (4,7) [6.165] (5,7) [6.158] (6,7) [6.114] (7,7) [6.069] (8,7) [6.109] (9,7) [6.079] (1,8) [6.044] (2,8) [6.115] (3,8) [6.124] (4,8) [6.095] (5,8) [6.132] (6,8) [6.111] (7,8) [6.15] (8,8) [6.113] (9,8) [6.067] (1,9) [6.131] (2,9) [6.104] (3,9) [6.146] (4,9) [6.172] (5,9) [6.171] (6,9) [6.139] (7,9) [6.177] (8,9) [6.166] (9,9) [6.104]};
\nextgroupplot[point meta min=5.022, point meta max=6.177]
\addplot[matrix plot*, point meta=explicit, mesh/cols=9] coordinates {(1,1) [5.483] (2,1) [5.514] (3,1) [5.497] (4,1) [5.432] (5,1) [5.497] (6,1) [5.513] (7,1) [5.427] (8,1) [5.503] (9,1) [5.464] (1,2) [5.484] (2,2) [5.506] (3,2) [5.498] (4,2) [5.491] (5,2) [5.497] (6,2) [5.484] (7,2) [5.502] (8,2) [5.502] (9,2) [5.489] (1,3) [5.522] (2,3) [5.516] (3,3) [5.518] (4,3) [5.481] (5,3) [5.507] (6,3) [5.47] (7,3) [5.472] (8,3) [5.452] (9,3) [5.476] (1,4) [5.494] (2,4) [5.508] (3,4) [5.482] (4,4) [5.515] (5,4) [5.495] (6,4) [5.504] (7,4) [5.465] (8,4) [5.472] (9,4) [5.465] (1,5) [5.491] (2,5) [5.504] (3,5) [5.546] (4,5) [5.52] (5,5) [5.463] (6,5) [5.469] (7,5) [5.471] (8,5) [5.487] (9,5) [5.509] (1,6) [5.502] (2,6) [5.514] (3,6) [5.568] (4,6) [5.477] (5,6) [5.468] (6,6) [5.492] (7,6) [5.519] (8,6) [5.453] (9,6) [5.509] (1,7) [5.515] (2,7) [5.491] (3,7) [5.498] (4,7) [5.527] (5,7) [5.497] (6,7) [5.505] (7,7) [5.473] (8,7) [5.479] (9,7) [5.473] (1,8) [5.456] (2,8) [5.5] (3,8) [5.528] (4,8) [5.464] (5,8) [5.509] (6,8) [5.467] (7,8) [5.493] (8,8) [5.486] (9,8) [5.473] (1,9) [5.524] (2,9) [5.515] (3,9) [5.513] (4,9) [5.502] (5,9) [5.544] (6,9) [5.507] (7,9) [5.512] (8,9) [5.496] (9,9) [5.482]};
\nextgroupplot[point meta min=5.022, point meta max=6.177, colorbar right, colorbar style={hmbar, height=0.06327\hmpw, ytick={5.022,6.177}, yticklabels={5.02,6.18}}]
\addplot[matrix plot*, point meta=explicit, mesh/cols=9] coordinates {(1,1) [5.325] (2,1) [5.117] (3,1) [5.07] (4,1) [5.033] (5,1) [5.09] (6,1) [5.116] (7,1) [5.048] (8,1) [5.131] (9,1) [5.09] (1,2) [5.089] (2,2) [5.347] (3,2) [5.086] (4,2) [5.073] (5,2) [5.082] (6,2) [5.095] (7,2) [5.097] (8,2) [5.096] (9,2) [5.12] (1,3) [5.141] (2,3) [5.038] (3,3) [5.376] (4,3) [5.084] (5,3) [5.102] (6,3) [5.062] (7,3) [5.076] (8,3) [5.051] (9,3) [5.073] (1,4) [5.105] (2,4) [5.079] (3,4) [5.046] (4,4) [5.345] (5,4) [5.103] (6,4) [5.108] (7,4) [5.075] (8,4) [5.078] (9,4) [5.078] (1,5) [5.064] (2,5) [5.022] (3,5) [5.075] (4,5) [5.095] (5,5) [5.341] (6,5) [5.11] (7,5) [5.066] (8,5) [5.099] (9,5) [5.124] (1,6) [5.078] (2,6) [5.066] (3,6) [5.129] (4,6) [5.06] (5,6) [5.067] (6,6) [5.368] (7,6) [5.154] (8,6) [5.087] (9,6) [5.125] (1,7) [5.116] (2,7) [5.032] (3,7) [5.066] (4,7) [5.1] (5,7) [5.074] (6,7) [5.089] (7,7) [5.352] (8,7) [5.099] (9,7) [5.112] (1,8) [5.046] (2,8) [5.049] (3,8) [5.09] (4,8) [5.025] (5,8) [5.073] (6,8) [5.05] (7,8) [5.091] (8,8) [5.348] (9,8) [5.12] (1,9) [5.123] (2,9) [5.038] (3,9) [5.077] (4,9) [5.055] (5,9) [5.114] (6,9) [5.09] (7,9) [5.116] (8,9) [5.108] (9,9) [5.369]};
\end{groupplot}
\draw[hmdivide] ($(hmg c2r1.north east)!0.5!(hmg c3r1.north west)+(0,16pt)$) -- ($(hmg c2r4.south east)!0.5!(hmg c3r4.south west)-(0,15pt)$);
\node[anchor=north, yshift=-15pt, font=\tiny, color=fteTick] at ($(hmg c1r4.south)!0.5!(hmg c4r4.south)$) {Context index};
\node[hmgroup, anchor=south, yshift=20pt] at ($(hmg c1r1.north)!0.5!(hmg c2r1.north)$) {untuned base};
\node[hmgroup, anchor=south, yshift=20pt] at ($(hmg c3r1.north)!0.5!(hmg c4r1.north)$) {fine-tuned};
\end{tikzpicture}
\caption{RWKV-7}
\label{fig:state_tuned_rwkv7}
\end{subfigure}%
\hfill%
\begin{subfigure}[t]{0.49\hmpw}\vspace{0pt}
\centering
\begin{tikzpicture}[fteframe]
\begin{groupplot}[group style={group name=hmg, group size=4 by 4,
    horizontal sep=0.008\hmpw, vertical sep=0.012\hmpw,
    x descriptions at=edge bottom, y descriptions at=edge left},
  heatmap, width=0.0855\hmpw, height=0.0855\hmpw,
  xlabel={}]
\nextgroupplot[point meta min=0.0204, point meta max=0.023, title={QE}, ylabel={\hmrow{State RMS}}]
\addplot[matrix plot*, point meta=explicit, mesh/cols=9] coordinates {(1,1) [0.0209] (2,1) [0.0219] (3,1) [0.0222] (4,1) [0.0225] (5,1) [0.0226] (6,1) [0.0227] (7,1) [0.0228] (8,1) [0.0229] (9,1) [0.023] (1,2) [0.0209] (2,2) [0.0218] (3,2) [0.0222] (4,2) [0.0223] (5,2) [0.0225] (6,2) [0.0226] (7,2) [0.0227] (8,2) [0.0228] (9,2) [0.0229] (1,3) [0.0208] (2,3) [0.0217] (3,3) [0.0222] (4,3) [0.0224] (5,3) [0.0226] (6,3) [0.0227] (7,3) [0.0227] (8,3) [0.0228] (9,3) [0.0229] (1,4) [0.0208] (2,4) [0.0218] (3,4) [0.0222] (4,4) [0.0224] (5,4) [0.0225] (6,4) [0.0226] (7,4) [0.0228] (8,4) [0.0229] (9,4) [0.0229] (1,5) [0.0209] (2,5) [0.0218] (3,5) [0.0222] (4,5) [0.0224] (5,5) [0.0226] (6,5) [0.0227] (7,5) [0.0227] (8,5) [0.0228] (9,5) [0.023] (1,6) [0.0209] (2,6) [0.0218] (3,6) [0.0222] (4,6) [0.0223] (5,6) [0.0225] (6,6) [0.0226] (7,6) [0.0227] (8,6) [0.0227] (9,6) [0.0229] (1,7) [0.0208] (2,7) [0.0218] (3,7) [0.0222] (4,7) [0.0224] (5,7) [0.0226] (6,7) [0.0227] (7,7) [0.0227] (8,7) [0.0229] (9,7) [0.0229] (1,8) [0.0209] (2,8) [0.0218] (3,8) [0.0223] (4,8) [0.0224] (5,8) [0.0226] (6,8) [0.0226] (7,8) [0.0228] (8,8) [0.0228] (9,8) [0.0229] (1,9) [0.0208] (2,9) [0.0218] (3,9) [0.0222] (4,9) [0.0224] (5,9) [0.0226] (6,9) [0.0227] (7,9) [0.0227] (8,9) [0.0228] (9,9) [0.0229]};
\nextgroupplot[point meta min=0.0204, point meta max=0.023, title={QS}]
\addplot[matrix plot*, point meta=explicit, mesh/cols=9] coordinates {(1,1) [0.0213] (2,1) [0.022] (3,1) [0.0222] (4,1) [0.0224] (5,1) [0.0226] (6,1) [0.0226] (7,1) [0.0227] (8,1) [0.0229] (9,1) [0.023] (1,2) [0.0212] (2,2) [0.0219] (3,2) [0.0222] (4,2) [0.0223] (5,2) [0.0225] (6,2) [0.0226] (7,2) [0.0227] (8,2) [0.0228] (9,2) [0.0229] (1,3) [0.0211] (2,3) [0.0217] (3,3) [0.0222] (4,3) [0.0224] (5,3) [0.0226] (6,3) [0.0227] (7,3) [0.0228] (8,3) [0.0228] (9,3) [0.0229] (1,4) [0.0211] (2,4) [0.0218] (3,4) [0.0222] (4,4) [0.0225] (5,4) [0.0225] (6,4) [0.0226] (7,4) [0.0228] (8,4) [0.0229] (9,4) [0.023] (1,5) [0.0211] (2,5) [0.0218] (3,5) [0.0222] (4,5) [0.0223] (5,5) [0.0226] (6,5) [0.0227] (7,5) [0.0228] (8,5) [0.0229] (9,5) [0.023] (1,6) [0.0211] (2,6) [0.0218] (3,6) [0.0221] (4,6) [0.0223] (5,6) [0.0225] (6,6) [0.0226] (7,6) [0.0227] (8,6) [0.0227] (9,6) [0.0229] (1,7) [0.0211] (2,7) [0.0218] (3,7) [0.0221] (4,7) [0.0223] (5,7) [0.0225] (6,7) [0.0226] (7,7) [0.0228] (8,7) [0.0229] (9,7) [0.023] (1,8) [0.0211] (2,8) [0.0218] (3,8) [0.0222] (4,8) [0.0224] (5,8) [0.0225] (6,8) [0.0226] (7,8) [0.0227] (8,8) [0.0228] (9,8) [0.0229] (1,9) [0.0211] (2,9) [0.0218] (3,9) [0.0222] (4,9) [0.0223] (5,9) [0.0226] (6,9) [0.0227] (7,9) [0.0226] (8,9) [0.0228] (9,9) [0.0229]};
\nextgroupplot[point meta min=0.0204, point meta max=0.023, title={QE}]
\addplot[matrix plot*, point meta=explicit, mesh/cols=9] coordinates {(1,1) [0.0206] (2,1) [0.0216] (3,1) [0.0219] (4,1) [0.0221] (5,1) [0.0223] (6,1) [0.0224] (7,1) [0.0225] (8,1) [0.0227] (9,1) [0.0228] (1,2) [0.0206] (2,2) [0.0216] (3,2) [0.0218] (4,2) [0.022] (5,2) [0.0222] (6,2) [0.0223] (7,2) [0.0224] (8,2) [0.0226] (9,2) [0.0226] (1,3) [0.0205] (2,3) [0.0215] (3,3) [0.0218] (4,3) [0.0221] (5,3) [0.0223] (6,3) [0.0224] (7,3) [0.0225] (8,3) [0.0226] (9,3) [0.0227] (1,4) [0.0205] (2,4) [0.0215] (3,4) [0.0219] (4,4) [0.0221] (5,4) [0.0223] (6,4) [0.0224] (7,4) [0.0226] (8,4) [0.0226] (9,4) [0.0227] (1,5) [0.0206] (2,5) [0.0215] (3,5) [0.0219] (4,5) [0.0221] (5,5) [0.0223] (6,5) [0.0225] (7,5) [0.0225] (8,5) [0.0227] (9,5) [0.0228] (1,6) [0.0205] (2,6) [0.0215] (3,6) [0.0219] (4,6) [0.0221] (5,6) [0.0223] (6,6) [0.0224] (7,6) [0.0225] (8,6) [0.0226] (9,6) [0.0226] (1,7) [0.0205] (2,7) [0.0215] (3,7) [0.0218] (4,7) [0.0221] (5,7) [0.0223] (6,7) [0.0224] (7,7) [0.0225] (8,7) [0.0226] (9,7) [0.0227] (1,8) [0.0205] (2,8) [0.0215] (3,8) [0.022] (4,8) [0.0222] (5,8) [0.0223] (6,8) [0.0224] (7,8) [0.0226] (8,8) [0.0226] (9,8) [0.0227] (1,9) [0.0205] (2,9) [0.0215] (3,9) [0.0219] (4,9) [0.022] (5,9) [0.0223] (6,9) [0.0225] (7,9) [0.0225] (8,9) [0.0226] (9,9) [0.0227]};
\nextgroupplot[point meta min=0.0204, point meta max=0.023, title={QS}, colorbar right, colorbar style={hmbar, height=0.06327\hmpw, ytick={0.0204,0.023}, yticklabels={0.0204,0.0230}}]
\addplot[matrix plot*, point meta=explicit, mesh/cols=9] coordinates {(1,1) [0.0212] (2,1) [0.0217] (3,1) [0.0217] (4,1) [0.0217] (5,1) [0.0218] (6,1) [0.0218] (7,1) [0.0218] (8,1) [0.0219] (9,1) [0.022] (1,2) [0.0205] (2,2) [0.0216] (3,2) [0.0217] (4,2) [0.0216] (5,2) [0.0217] (6,2) [0.0217] (7,2) [0.0217] (8,2) [0.0218] (9,2) [0.0218] (1,3) [0.0204] (2,3) [0.0208] (3,3) [0.0217] (4,3) [0.0217] (5,3) [0.0217] (6,3) [0.0217] (7,3) [0.0218] (8,3) [0.0217] (9,3) [0.0218] (1,4) [0.0204] (2,4) [0.0209] (3,4) [0.021] (4,4) [0.0219] (5,4) [0.0218] (6,4) [0.0217] (7,4) [0.0218] (8,4) [0.0218] (9,4) [0.0218] (1,5) [0.0205] (2,5) [0.0209] (3,5) [0.021] (4,5) [0.0211] (5,5) [0.0219] (6,5) [0.0218] (7,5) [0.0218] (8,5) [0.0218] (9,5) [0.0219] (1,6) [0.0205] (2,6) [0.0209] (3,6) [0.021] (4,6) [0.0211] (5,6) [0.0212] (6,6) [0.0219] (7,6) [0.0218] (8,6) [0.0218] (9,6) [0.0218] (1,7) [0.0204] (2,7) [0.0209] (3,7) [0.021] (4,7) [0.0211] (5,7) [0.0212] (6,7) [0.0213] (7,7) [0.022] (8,7) [0.0218] (9,7) [0.0218] (1,8) [0.0205] (2,8) [0.0209] (3,8) [0.0211] (4,8) [0.0211] (5,8) [0.0212] (6,8) [0.0213] (7,8) [0.0213] (8,8) [0.022] (9,8) [0.022] (1,9) [0.0204] (2,9) [0.0208] (3,9) [0.021] (4,9) [0.021] (5,9) [0.0211] (6,9) [0.0212] (7,9) [0.0212] (8,9) [0.0213] (9,9) [0.022]};
\nextgroupplot[point meta min=0.773, point meta max=0.81, ylabel={\hmrow{Decay gate}}]
\addplot[matrix plot*, point meta=explicit, mesh/cols=9] coordinates {(1,1) [0.773] (2,1) [0.778] (3,1) [0.78] (4,1) [0.781] (5,1) [0.782] (6,1) [0.78] (7,1) [0.781] (8,1) [0.782] (9,1) [0.778] (1,2) [0.775] (2,2) [0.778] (3,2) [0.779] (4,2) [0.78] (5,2) [0.784] (6,2) [0.78] (7,2) [0.78] (8,2) [0.778] (9,2) [0.78] (1,3) [0.773] (2,3) [0.782] (3,3) [0.778] (4,3) [0.78] (5,3) [0.78] (6,3) [0.783] (7,3) [0.779] (8,3) [0.78] (9,3) [0.781] (1,4) [0.782] (2,4) [0.775] (3,4) [0.779] (4,4) [0.785] (5,4) [0.782] (6,4) [0.779] (7,4) [0.78] (8,4) [0.78] (9,4) [0.78] (1,5) [0.774] (2,5) [0.779] (3,5) [0.781] (4,5) [0.777] (5,5) [0.783] (6,5) [0.781] (7,5) [0.779] (8,5) [0.779] (9,5) [0.781] (1,6) [0.777] (2,6) [0.778] (3,6) [0.776] (4,6) [0.78] (5,6) [0.78] (6,6) [0.777] (7,6) [0.776] (8,6) [0.776] (9,6) [0.777] (1,7) [0.775] (2,7) [0.779] (3,7) [0.778] (4,7) [0.783] (5,7) [0.778] (6,7) [0.78] (7,7) [0.782] (8,7) [0.785] (9,7) [0.779] (1,8) [0.775] (2,8) [0.78] (3,8) [0.78] (4,8) [0.779] (5,8) [0.778] (6,8) [0.779] (7,8) [0.783] (8,8) [0.778] (9,8) [0.776] (1,9) [0.773] (2,9) [0.782] (3,9) [0.781] (4,9) [0.781] (5,9) [0.778] (6,9) [0.779] (7,9) [0.777] (8,9) [0.785] (9,9) [0.777]};
\nextgroupplot[point meta min=0.773, point meta max=0.81]
\addplot[matrix plot*, point meta=explicit, mesh/cols=9] coordinates {(1,1) [0.777] (2,1) [0.78] (3,1) [0.781] (4,1) [0.782] (5,1) [0.784] (6,1) [0.781] (7,1) [0.782] (8,1) [0.783] (9,1) [0.781] (1,2) [0.78] (2,2) [0.778] (3,2) [0.781] (4,2) [0.782] (5,2) [0.785] (6,2) [0.781] (7,2) [0.781] (8,2) [0.779] (9,2) [0.783] (1,3) [0.778] (2,3) [0.784] (3,3) [0.778] (4,3) [0.781] (5,3) [0.781] (6,3) [0.784] (7,3) [0.78] (8,3) [0.781] (9,3) [0.783] (1,4) [0.787] (2,4) [0.777] (3,4) [0.781] (4,4) [0.785] (5,4) [0.783] (6,4) [0.78] (7,4) [0.781] (8,4) [0.781] (9,4) [0.783] (1,5) [0.779] (2,5) [0.781] (3,5) [0.783] (4,5) [0.778] (5,5) [0.783] (6,5) [0.782] (7,5) [0.78] (8,5) [0.781] (9,5) [0.784] (1,6) [0.781] (2,6) [0.779] (3,6) [0.777] (4,6) [0.781] (5,6) [0.781] (6,6) [0.777] (7,6) [0.777] (8,6) [0.777] (9,6) [0.78] (1,7) [0.78] (2,7) [0.78] (3,7) [0.779] (4,7) [0.784] (5,7) [0.779] (6,7) [0.781] (7,7) [0.782] (8,7) [0.786] (9,7) [0.782] (1,8) [0.779] (2,8) [0.782] (3,8) [0.781] (4,8) [0.78] (5,8) [0.779] (6,8) [0.779] (7,8) [0.784] (8,8) [0.778] (9,8) [0.779] (1,9) [0.778] (2,9) [0.784] (3,9) [0.782] (4,9) [0.782] (5,9) [0.779] (6,9) [0.78] (7,9) [0.778] (8,9) [0.785] (9,9) [0.779]};
\nextgroupplot[point meta min=0.773, point meta max=0.81]
\addplot[matrix plot*, point meta=explicit, mesh/cols=9] coordinates {(1,1) [0.777] (2,1) [0.781] (3,1) [0.782] (4,1) [0.783] (5,1) [0.785] (6,1) [0.783] (7,1) [0.784] (8,1) [0.785] (9,1) [0.781] (1,2) [0.778] (2,2) [0.78] (3,2) [0.781] (4,2) [0.783] (5,2) [0.785] (6,2) [0.782] (7,2) [0.782] (8,2) [0.781] (9,2) [0.782] (1,3) [0.777] (2,3) [0.785] (3,3) [0.78] (4,3) [0.782] (5,3) [0.783] (6,3) [0.786] (7,3) [0.783] (8,3) [0.784] (9,3) [0.784] (1,4) [0.784] (2,4) [0.777] (3,4) [0.782] (4,4) [0.786] (5,4) [0.785] (6,4) [0.782] (7,4) [0.783] (8,4) [0.783] (9,4) [0.783] (1,5) [0.777] (2,5) [0.782] (3,5) [0.784] (4,5) [0.779] (5,5) [0.786] (6,5) [0.784] (7,5) [0.782] (8,5) [0.783] (9,5) [0.784] (1,6) [0.78] (2,6) [0.78] (3,6) [0.778] (4,6) [0.782] (5,6) [0.783] (6,6) [0.781] (7,6) [0.779] (8,6) [0.78] (9,6) [0.78] (1,7) [0.778] (2,7) [0.781] (3,7) [0.78] (4,7) [0.785] (5,7) [0.779] (6,7) [0.783] (7,7) [0.786] (8,7) [0.787] (9,7) [0.782] (1,8) [0.778] (2,8) [0.782] (3,8) [0.782] (4,8) [0.782] (5,8) [0.78] (6,8) [0.782] (7,8) [0.786] (8,8) [0.781] (9,8) [0.78] (1,9) [0.776] (2,9) [0.785] (3,9) [0.783] (4,9) [0.784] (5,9) [0.781] (6,9) [0.783] (7,9) [0.781] (8,9) [0.788] (9,9) [0.78]};
\nextgroupplot[point meta min=0.773, point meta max=0.81, colorbar right, colorbar style={hmbar, height=0.06327\hmpw, ytick={0.773,0.81}, yticklabels={0.773,0.810}}]
\addplot[matrix plot*, point meta=explicit, mesh/cols=9] coordinates {(1,1) [0.78] (2,1) [0.797] (3,1) [0.802] (4,1) [0.805] (5,1) [0.809] (6,1) [0.808] (7,1) [0.81] (8,1) [0.809] (9,1) [0.808] (1,2) [0.788] (2,2) [0.783] (3,2) [0.798] (4,2) [0.803] (5,2) [0.809] (6,2) [0.806] (7,2) [0.808] (8,2) [0.808] (9,2) [0.81] (1,3) [0.786] (2,3) [0.8] (3,3) [0.784] (4,3) [0.8] (5,3) [0.804] (6,3) [0.808] (7,3) [0.806] (8,3) [0.809] (9,3) [0.81] (1,4) [0.796] (2,4) [0.793] (3,4) [0.8] (4,4) [0.791] (5,4) [0.803] (6,4) [0.804] (7,4) [0.807] (8,4) [0.808] (9,4) [0.81] (1,5) [0.787] (2,5) [0.797] (3,5) [0.802] (4,5) [0.8] (5,5) [0.79] (6,5) [0.803] (7,5) [0.805] (8,5) [0.806] (9,5) [0.81] (1,6) [0.789] (2,6) [0.794] (3,6) [0.797] (4,6) [0.802] (5,6) [0.803] (6,6) [0.785] (7,6) [0.798] (8,6) [0.802] (9,6) [0.804] (1,7) [0.788] (2,7) [0.797] (3,7) [0.797] (4,7) [0.804] (5,7) [0.8] (6,7) [0.802] (7,7) [0.789] (8,7) [0.806] (9,7) [0.806] (1,8) [0.787] (2,8) [0.798] (3,8) [0.8] (4,8) [0.802] (5,8) [0.801] (6,8) [0.803] (7,8) [0.807] (8,8) [0.786] (9,8) [0.8] (1,9) [0.787] (2,9) [0.8] (3,9) [0.801] (4,9) [0.804] (5,9) [0.803] (6,9) [0.806] (7,9) [0.803] (8,9) [0.81] (9,9) [0.787]};
\nextgroupplot[point meta min=94.2, point meta max=172, ylabel={\hmrow{Erase}}]
\addplot[matrix plot*, point meta=explicit, mesh/cols=9] coordinates {(1,1) [170] (2,1) [165] (3,1) [163] (4,1) [160] (5,1) [159] (6,1) [158] (7,1) [158] (8,1) [157] (9,1) [159] (1,2) [169] (2,2) [165] (3,2) [164] (4,2) [162] (5,2) [157] (6,2) [158] (7,2) [158] (8,2) [159] (9,2) [157] (1,3) [171] (2,3) [162] (3,3) [162] (4,3) [160] (5,3) [160] (6,3) [157] (7,3) [159] (8,3) [156] (9,3) [157] (1,4) [167] (2,4) [166] (3,4) [163] (4,4) [157] (5,4) [158] (6,4) [159] (7,4) [158] (8,4) [156] (9,4) [156] (1,5) [169] (2,5) [163] (3,5) [161] (4,5) [162] (5,5) [159] (6,5) [159] (7,5) [157] (8,5) [158] (9,5) [157] (1,6) [169] (2,6) [165] (3,6) [163] (4,6) [160] (5,6) [159] (6,6) [159] (7,6) [159] (8,6) [159] (9,6) [159] (1,7) [172] (2,7) [166] (3,7) [162] (4,7) [160] (5,7) [160] (6,7) [158] (7,7) [156] (8,7) [155] (9,7) [158] (1,8) [168] (2,8) [163] (3,8) [164] (4,8) [161] (5,8) [160] (6,8) [159] (7,8) [157] (8,8) [157] (9,8) [159] (1,9) [171] (2,9) [163] (3,9) [163] (4,9) [159] (5,9) [160] (6,9) [160] (7,9) [159] (8,9) [154] (9,9) [157]};
\nextgroupplot[point meta min=94.2, point meta max=172]
\addplot[matrix plot*, point meta=explicit, mesh/cols=9] coordinates {(1,1) [167] (2,1) [161] (3,1) [160] (4,1) [157] (5,1) [156] (6,1) [155] (7,1) [156] (8,1) [155] (9,1) [157] (1,2) [164] (2,2) [165] (3,2) [160] (4,2) [158] (5,2) [154] (6,2) [155] (7,2) [155] (8,2) [157] (9,2) [155] (1,3) [165] (2,3) [159] (3,3) [162] (4,3) [156] (5,3) [156] (6,3) [154] (7,3) [156] (8,3) [154] (9,3) [154] (1,4) [161] (2,4) [161] (3,4) [159] (4,4) [157] (5,4) [155] (6,4) [156] (7,4) [155] (8,4) [154] (9,4) [154] (1,5) [164] (2,5) [159] (3,5) [157] (4,5) [159] (5,5) [159] (6,5) [156] (7,5) [154] (8,5) [155] (9,5) [155] (1,6) [164] (2,6) [161] (3,6) [160] (4,6) [157] (5,6) [157] (6,6) [160] (7,6) [157] (8,6) [157] (9,6) [157] (1,7) [166] (2,7) [162] (3,7) [158] (4,7) [157] (5,7) [157] (6,7) [156] (7,7) [157] (8,7) [152] (9,7) [156] (1,8) [163] (2,8) [160] (3,8) [160] (4,8) [158] (5,8) [158] (6,8) [157] (7,8) [155] (8,8) [158] (9,8) [157] (1,9) [165] (2,9) [159] (3,9) [159] (4,9) [156] (5,9) [157] (6,9) [157] (7,9) [157] (8,9) [152] (9,9) [159]};
\nextgroupplot[point meta min=94.2, point meta max=172]
\addplot[matrix plot*, point meta=explicit, mesh/cols=9] coordinates {(1,1) [166] (2,1) [157] (3,1) [153] (4,1) [150] (5,1) [147] (6,1) [146] (7,1) [146] (8,1) [144] (9,1) [145] (1,2) [165] (2,2) [158] (3,2) [154] (4,2) [151] (5,2) [146] (6,2) [147] (7,2) [146] (8,2) [147] (9,2) [144] (1,3) [166] (2,3) [156] (3,3) [153] (4,3) [150] (5,3) [148] (6,3) [146] (7,3) [146] (8,3) [143] (9,3) [143] (1,4) [164] (2,4) [158] (3,4) [153] (4,4) [148] (5,4) [147] (6,4) [147] (7,4) [145] (8,4) [143] (9,4) [143] (1,5) [165] (2,5) [155] (3,5) [151] (4,5) [151] (5,5) [147] (6,5) [146] (7,5) [145] (8,5) [145] (9,5) [143] (1,6) [165] (2,6) [158] (3,6) [154] (4,6) [150] (5,6) [147] (6,6) [148] (7,6) [147] (8,6) [146] (9,6) [146] (1,7) [168] (2,7) [159] (3,7) [153] (4,7) [150] (5,7) [149] (6,7) [146] (7,7) [144] (8,7) [143] (9,7) [144] (1,8) [164] (2,8) [156] (3,8) [154] (4,8) [151] (5,8) [149] (6,8) [147] (7,8) [144] (8,8) [144] (9,8) [145] (1,9) [167] (2,9) [155] (3,9) [153] (4,9) [148] (5,9) [148] (6,9) [147] (7,9) [146] (8,9) [142] (9,9) [144]};
\nextgroupplot[point meta min=94.2, point meta max=172, colorbar right, colorbar style={hmbar, height=0.06327\hmpw, ytick={94.2,172}, yticklabels={94.2,172}}]
\addplot[matrix plot*, point meta=explicit, mesh/cols=9] coordinates {(1,1) [161] (2,1) [126] (3,1) [113] (4,1) [105] (5,1) [101] (6,1) [97.7] (7,1) [96.6] (8,1) [97.4] (9,1) [97.8] (1,2) [139] (2,2) [157] (3,2) [122] (4,2) [109] (5,2) [101] (6,2) [101] (7,2) [97.8] (8,2) [96.4] (9,2) [94.2] (1,3) [141] (2,3) [122] (3,3) [152] (4,3) [116] (5,3) [107] (6,3) [103] (7,3) [101] (8,3) [96.7] (9,3) [96.5] (1,4) [135] (2,4) [124] (3,4) [114] (4,4) [145] (5,4) [113] (6,4) [105] (7,4) [100] (8,4) [97.5] (9,4) [95.3] (1,5) [139] (2,5) [122] (3,5) [112] (4,5) [108] (5,5) [145] (6,5) [110] (7,5) [102] (8,5) [101] (9,5) [98.7] (1,6) [142] (2,6) [126] (3,6) [113] (4,6) [109] (5,6) [106] (6,6) [147] (7,6) [113] (8,6) [105] (9,6) [103] (1,7) [141] (2,7) [123] (3,7) [115] (4,7) [109] (5,7) [107] (6,7) [107] (7,7) [143] (8,7) [108] (9,7) [104] (1,8) [139] (2,8) [120] (3,8) [114] (4,8) [108] (5,8) [106] (6,8) [105] (7,8) [102] (8,8) [144] (9,8) [112] (1,9) [139] (2,9) [120] (3,9) [113] (4,9) [106] (5,9) [103] (6,9) [101] (7,9) [102] (8,9) [97.6] (9,9) [144]};
\nextgroupplot[point meta min=74.1, point meta max=158, ylabel={\hmrow{Write}}]
\addplot[matrix plot*, point meta=explicit, mesh/cols=9] coordinates {(1,1) [156] (2,1) [149] (3,1) [146] (4,1) [142] (5,1) [141] (6,1) [140] (7,1) [140] (8,1) [138] (9,1) [140] (1,2) [156] (2,2) [149] (3,2) [146] (4,2) [145] (5,2) [139] (6,2) [140] (7,2) [140] (8,2) [141] (9,2) [138] (1,3) [157] (2,3) [146] (3,3) [145] (4,3) [142] (5,3) [142] (6,3) [139] (7,3) [141] (8,3) [138] (9,3) [138] (1,4) [153] (2,4) [149] (3,4) [146] (4,4) [139] (5,4) [140] (6,4) [142] (7,4) [139] (8,4) [139] (9,4) [138] (1,5) [156] (2,5) [147] (3,5) [144] (4,5) [145] (5,5) [141] (6,5) [141] (7,5) [140] (8,5) [140] (9,5) [139] (1,6) [155] (2,6) [148] (3,6) [146] (4,6) [143] (5,6) [141] (6,6) [142] (7,6) [142] (8,6) [142] (9,6) [141] (1,7) [158] (2,7) [150] (3,7) [145] (4,7) [143] (5,7) [143] (6,7) [141] (7,7) [138] (8,7) [136] (9,7) [140] (1,8) [154] (2,8) [147] (3,8) [146] (4,8) [144] (5,8) [143] (6,8) [142] (7,8) [138] (8,8) [140] (9,8) [141] (1,9) [157] (2,9) [146] (3,9) [146] (4,9) [142] (5,9) [142] (6,9) [142] (7,9) [141] (8,9) [136] (9,9) [139]};
\nextgroupplot[point meta min=74.1, point meta max=158]
\addplot[matrix plot*, point meta=explicit, mesh/cols=9] coordinates {(1,1) [152] (2,1) [144] (3,1) [142] (4,1) [139] (5,1) [138] (6,1) [137] (7,1) [137] (8,1) [136] (9,1) [137] (1,2) [148] (2,2) [148] (3,2) [142] (4,2) [140] (5,2) [135] (6,2) [137] (7,2) [137] (8,2) [138] (9,2) [135] (1,3) [149] (2,3) [142] (3,3) [145] (4,3) [138] (5,3) [138] (6,3) [135] (7,3) [138] (8,3) [136] (9,3) [135] (1,4) [145] (2,4) [144] (3,4) [142] (4,4) [139] (5,4) [136] (6,4) [138] (7,4) [136] (8,4) [135] (9,4) [135] (1,5) [149] (2,5) [142] (3,5) [140] (4,5) [141] (5,5) [141] (6,5) [138] (7,5) [136] (8,5) [137] (9,5) [136] (1,6) [148] (2,6) [144] (3,6) [142] (4,6) [139] (5,6) [138] (6,6) [143] (7,6) [139] (8,6) [139] (9,6) [138] (1,7) [150] (2,7) [145] (3,7) [141] (4,7) [139] (5,7) [139] (6,7) [138] (7,7) [139] (8,7) [133] (9,7) [136] (1,8) [148] (2,8) [142] (3,8) [142] (4,8) [140] (5,8) [139] (6,8) [140] (7,8) [136] (8,8) [140] (9,8) [138] (1,9) [149] (2,9) [142] (3,9) [142] (4,9) [138] (5,9) [138] (6,9) [139] (7,9) [138] (8,9) [134] (9,9) [141]};
\nextgroupplot[point meta min=74.1, point meta max=158]
\addplot[matrix plot*, point meta=explicit, mesh/cols=9] coordinates {(1,1) [152] (2,1) [140] (3,1) [136] (4,1) [131] (5,1) [128] (6,1) [127] (7,1) [126] (8,1) [125] (9,1) [126] (1,2) [151] (2,2) [141] (3,2) [136] (4,2) [133] (5,2) [128] (6,2) [128] (7,2) [127] (8,2) [128] (9,2) [125] (1,3) [152] (2,3) [138] (3,3) [136] (4,3) [132] (5,3) [130] (6,3) [127] (7,3) [128] (8,3) [125] (9,3) [125] (1,4) [149] (2,4) [141] (3,4) [136] (4,4) [130] (5,4) [128] (6,4) [129] (7,4) [126] (8,4) [125] (9,4) [124] (1,5) [151] (2,5) [139] (3,5) [134] (4,5) [133] (5,5) [129] (6,5) [128] (7,5) [126] (8,5) [126] (9,5) [125] (1,6) [151] (2,6) [141] (3,6) [136] (4,6) [132] (5,6) [129] (6,6) [129] (7,6) [129] (8,6) [127] (9,6) [127] (1,7) [153] (2,7) [142] (3,7) [136] (4,7) [132] (5,7) [131] (6,7) [127] (7,7) [125] (8,7) [124] (9,7) [126] (1,8) [150] (2,8) [139] (3,8) [135] (4,8) [133] (5,8) [130] (6,8) [129] (7,8) [125] (8,8) [126] (9,8) [126] (1,9) [152] (2,9) [138] (3,9) [135] (4,9) [130] (5,9) [129] (6,9) [128] (7,9) [127] (8,9) [123] (9,9) [126]};
\nextgroupplot[point meta min=74.1, point meta max=158, colorbar right, colorbar style={hmbar, height=0.06327\hmpw, ytick={74.1,158}, yticklabels={74.1,158}}]
\addplot[matrix plot*, point meta=explicit, mesh/cols=9] coordinates {(1,1) [147] (2,1) [107] (3,1) [92.9] (4,1) [84.8] (5,1) [80.3] (6,1) [77.7] (7,1) [76.1] (8,1) [77] (9,1) [77.3] (1,2) [122] (2,2) [141] (3,2) [102] (4,2) [88.8] (5,2) [80.7] (6,2) [80.5] (7,2) [77.7] (8,2) [76.2] (9,2) [74.1] (1,3) [124] (2,3) [103] (3,3) [136] (4,3) [95.7] (5,3) [87.1] (6,3) [82.4] (7,3) [81] (8,3) [76.8] (9,3) [76.4] (1,4) [118] (2,4) [104] (3,4) [94.9] (4,4) [128] (5,4) [93.1] (6,4) [84.5] (7,4) [79.7] (8,4) [77.6] (9,4) [75.2] (1,5) [123] (2,5) [102] (3,5) [92] (4,5) [88] (5,5) [128] (6,5) [90] (7,5) [82] (8,5) [81.2] (9,5) [78.3] (1,6) [125] (2,6) [107] (3,6) [92.6] (4,6) [89.3] (5,6) [86.4] (6,6) [130] (7,6) [93.8] (8,6) [85] (9,6) [83] (1,7) [124] (2,7) [104] (3,7) [95.2] (4,7) [88.6] (5,7) [87.3] (6,7) [86.7] (7,7) [127] (8,7) [87.8] (9,7) [83.6] (1,8) [122] (2,8) [100] (3,8) [93.6] (4,8) [87.7] (5,8) [86] (6,8) [85.1] (7,8) [81.6] (8,8) [127] (9,8) [92.3] (1,9) [122] (2,9) [100] (3,9) [93.1] (4,9) [86.3] (5,9) [83] (6,9) [81.1] (7,9) [82.4] (8,9) [77.8] (9,9) [127]};
\end{groupplot}
\draw[hmdivide] ($(hmg c2r1.north east)!0.5!(hmg c3r1.north west)+(0,16pt)$) -- ($(hmg c2r4.south east)!0.5!(hmg c3r4.south west)-(0,15pt)$);
\node[anchor=north, yshift=-15pt, font=\tiny, color=fteTick] at ($(hmg c1r4.south)!0.5!(hmg c4r4.south)$) {Context index};
\node[hmgroup, anchor=south, yshift=20pt] at ($(hmg c1r1.north)!0.5!(hmg c2r1.north)$) {untuned base};
\node[hmgroup, anchor=south, yshift=20pt] at ($(hmg c3r1.north)!0.5!(hmg c4r1.north)$) {fine-tuned};
\end{tikzpicture}
\caption{Qwen3.5}
\label{fig:state_tuned_qwen35}
\end{subfigure}%

%% file: assets/state_easy.tex
\begin{tikzpicture}[fteframe]
\begin{groupplot}[group style={group name=hmg, group size=5 by 4,
    horizontal sep=0.013\textwidth, vertical sep=0.018\textwidth,
    x descriptions at=edge bottom, y descriptions at=edge left},
  heatmap, width=0.130\textwidth, height=0.130\textwidth,
  xlabel={Context index}]
\nextgroupplot[point meta min=0.0206995, point meta max=0.0231994, title={$\rho{=}0$}, ylabel={\hmrow{State RMS}}]
\addplot[matrix plot*, point meta=explicit, mesh/cols=9] coordinates {(1,1) [0.0210524] (2,1) [0.0219838] (3,1) [0.0222289] (4,1) [0.0225426] (5,1) [0.0228073] (6,1) [0.0229445] (7,1) [0.0230229] (8,1) [0.0231798] (9,1) [0.0231994] (1,2) [0.0208662] (2,2) [0.0219936] (3,2) [0.0223759] (4,2) [0.0226308] (5,2) [0.0228171] (6,2) [0.0229935] (7,2) [0.023121] (8,2) [0.0231798] (9,2) [0.0231994] (1,3) [0.021023] (2,3) [0.0219347] (3,3) [0.0223759] (4,3) [0.0226112] (5,3) [0.0228073] (6,3) [0.0229935] (7,3) [0.0230524] (8,3) [0.0231896] (9,3) [0.0231602] (1,4) [0.0208956] (2,4) [0.0218073] (3,4) [0.0221112] (4,4) [0.0224641] (5,4) [0.0226308] (6,4) [0.0227877] (7,4) [0.0230131] (8,4) [0.0231798] (9,4) [0.0231994] (1,5) [0.0208171] (2,5) [0.0217681] (3,5) [0.0221994] (4,5) [0.0225132] (5,5) [0.0228073] (6,5) [0.0229641] (7,5) [0.0230916] (8,5) [0.0231504] (9,5) [0.0231994] (1,6) [0.0207191] (2,6) [0.0217583] (3,6) [0.0221308] (4,6) [0.0224053] (5,6) [0.0225426] (6,6) [0.0228367] (7,6) [0.0229445] (8,6) [0.023072] (9,6) [0.0231994] (1,7) [0.0208367] (2,7) [0.0217289] (3,7) [0.022121] (4,7) [0.0224739] (5,7) [0.0227092] (6,7) [0.0228367] (7,7) [0.0231504] (8,7) [0.0231994] (9,7) [0.0231994] (1,8) [0.0210818] (2,8) [0.022023] (3,8) [0.0222779] (4,8) [0.0226602] (5,8) [0.0228367] (6,8) [0.0229053] (7,8) [0.0230229] (8,8) [0.0231994] (9,8) [0.0231994] (1,9) [0.020876] (2,9) [0.0218857] (3,9) [0.0223269] (4,9) [0.022523] (5,9) [0.0227582] (6,9) [0.0229347] (7,9) [0.0230622] (8,9) [0.0231896] (9,9) [0.0231994]};
\nextgroupplot[point meta min=0.0206995, point meta max=0.0231994, title={$\rho{=}0.3$}]
\addplot[matrix plot*, point meta=explicit, mesh/cols=9] coordinates {(1,1) [0.0210524] (2,1) [0.0218759] (3,1) [0.0221602] (4,1) [0.0223759] (5,1) [0.022523] (6,1) [0.022719] (7,1) [0.0227877] (8,1) [0.0229347] (9,1) [0.0229347] (1,2) [0.0208171] (2,2) [0.0218857] (3,2) [0.0221504] (4,2) [0.0223759] (5,2) [0.0225818] (6,2) [0.02267] (7,2) [0.0228563] (8,2) [0.0229347] (9,2) [0.0230229] (1,3) [0.020876] (2,3) [0.0216602] (3,3) [0.0222583] (4,3) [0.0224445] (5,3) [0.022572] (6,3) [0.0226994] (7,3) [0.0228563] (8,3) [0.0229935] (9,3) [0.0230229] (1,4) [0.020876] (2,4) [0.0217485] (3,4) [0.0220916] (4,4) [0.0224347] (5,4) [0.0225426] (6,4) [0.0227288] (7,4) [0.0229053] (8,4) [0.0229739] (9,4) [0.0230425] (1,5) [0.0207975] (2,5) [0.0216504] (3,5) [0.0221112] (4,5) [0.0222975] (5,5) [0.0226504] (6,5) [0.022621] (7,5) [0.0227877] (8,5) [0.0228759] (9,5) [0.0229837] (1,6) [0.020876] (2,6) [0.0217681] (3,6) [0.0219936] (4,6) [0.0221994] (5,6) [0.0224053] (6,6) [0.0227092] (7,6) [0.02267] (8,6) [0.0229151] (9,6) [0.0230622] (1,7) [0.0209446] (2,7) [0.0217877] (3,7) [0.0220622] (4,7) [0.0223269] (5,7) [0.0225132] (6,7) [0.0226112] (7,7) [0.0229641] (8,7) [0.0229445] (9,7) [0.0230425] (1,8) [0.020876] (2,8) [0.0216897] (3,8) [0.0220916] (4,8) [0.0223857] (5,8) [0.0224347] (6,8) [0.0226504] (7,8) [0.0228073] (8,8) [0.0230229] (9,8) [0.0231112] (1,9) [0.021121] (2,9) [0.0218465] (3,9) [0.0221504] (4,9) [0.0223759] (5,9) [0.0224935] (6,9) [0.0227092] (7,9) [0.0228171] (8,9) [0.0230033] (9,9) [0.0230622]};
\nextgroupplot[point meta min=0.0206995, point meta max=0.0231994, title={$\rho{=}0.5$}]
\addplot[matrix plot*, point meta=explicit, mesh/cols=9] coordinates {(1,1) [0.0210328] (2,1) [0.0218269] (3,1) [0.0220524] (4,1) [0.0222975] (5,1) [0.0224445] (6,1) [0.0225622] (7,1) [0.0227386] (8,1) [0.0227582] (9,1) [0.0228563] (1,2) [0.0207975] (2,2) [0.0218759] (3,2) [0.0220524] (4,2) [0.0222387] (5,2) [0.0223955] (6,2) [0.022523] (7,2) [0.0226112] (8,2) [0.0227877] (9,2) [0.0228171] (1,3) [0.0208171] (2,3) [0.021621] (3,3) [0.0221504] (4,3) [0.0222975] (5,3) [0.0224641] (6,3) [0.0225622] (7,3) [0.0226602] (8,3) [0.0227877] (9,3) [0.0228367] (1,4) [0.0207877] (2,4) [0.0214936] (3,4) [0.0218759] (4,4) [0.0222387] (5,4) [0.0222779] (6,4) [0.0224935] (7,4) [0.022621] (8,4) [0.0226994] (9,4) [0.0228171] (1,5) [0.0207387] (2,5) [0.0215916] (3,5) [0.0219936] (4,5) [0.0222092] (5,5) [0.0225818] (6,5) [0.0225622] (7,5) [0.02267] (8,5) [0.0227877] (9,5) [0.0228759] (1,6) [0.0206995] (2,6) [0.0214936] (3,6) [0.0218857] (4,6) [0.0221602] (5,6) [0.0223269] (6,6) [0.02267] (7,6) [0.0227779] (8,6) [0.0228759] (9,6) [0.0229543] (1,7) [0.0208367] (2,7) [0.0216406] (3,7) [0.0219445] (4,7) [0.0221602] (5,7) [0.0223563] (6,7) [0.0225426] (7,7) [0.0228955] (8,7) [0.0228367] (9,7) [0.0229739] (1,8) [0.020974] (2,8) [0.021621] (3,8) [0.0218857] (4,8) [0.0221602] (5,8) [0.0223269] (6,8) [0.0224347] (7,8) [0.022621] (8,8) [0.0229347] (9,8) [0.0227877] (1,9) [0.020925] (2,9) [0.0216014] (3,9) [0.0219053] (4,9) [0.0220916] (5,9) [0.0222092] (6,9) [0.0223563] (7,9) [0.0224739] (8,9) [0.022572] (9,9) [0.0228759]};
\nextgroupplot[point meta min=0.0206995, point meta max=0.0231994, title={$\rho{=}0.7$}]
\addplot[matrix plot*, point meta=explicit, mesh/cols=9] coordinates {(1,1) [0.021121] (2,1) [0.0219347] (3,1) [0.0222583] (4,1) [0.0224151] (5,1) [0.022523] (6,1) [0.022523] (7,1) [0.02267] (8,1) [0.0227779] (9,1) [0.0228563] (1,2) [0.0208662] (2,2) [0.0219445] (3,2) [0.0222387] (4,2) [0.0224347] (5,2) [0.022572] (6,2) [0.0226798] (7,2) [0.0228073] (8,2) [0.0229543] (9,2) [0.023072] (1,3) [0.0208956] (2,3) [0.02167] (3,3) [0.0222583] (4,3) [0.0223269] (5,3) [0.0224837] (6,3) [0.022621] (7,3) [0.0227386] (8,3) [0.0227877] (9,3) [0.0228955] (1,4) [0.0208956] (2,4) [0.0216995] (3,4) [0.0219544] (4,4) [0.0224053] (5,4) [0.0225426] (6,4) [0.0226602] (7,4) [0.022719] (8,4) [0.0228857] (9,4) [0.0229739] (1,5) [0.0207681] (2,5) [0.0216504] (3,5) [0.0219936] (4,5) [0.0223269] (5,5) [0.0227092] (6,5) [0.0227288] (7,5) [0.0228563] (8,5) [0.0229837] (9,5) [0.0230131] (1,6) [0.020876] (2,6) [0.0218465] (3,6) [0.0221308] (4,6) [0.0222975] (5,6) [0.0224739] (6,6) [0.022719] (7,6) [0.0227779] (8,6) [0.0228367] (9,6) [0.0229641] (1,7) [0.0207387] (2,7) [0.0216602] (3,7) [0.0219544] (4,7) [0.022219] (5,7) [0.0224053] (6,7) [0.0225426] (7,7) [0.0229837] (8,7) [0.0229151] (9,7) [0.0229837] (1,8) [0.0208662] (2,8) [0.021572] (3,8) [0.021974] (4,8) [0.0221504] (5,8) [0.0223269] (6,8) [0.0225426] (7,8) [0.0226798] (8,8) [0.0230229] (9,8) [0.0230425] (1,9) [0.0209936] (2,9) [0.0218073] (3,9) [0.022072] (4,9) [0.0223073] (5,9) [0.0224347] (6,9) [0.0225622] (7,9) [0.0227092] (8,9) [0.0228171] (9,9) [0.0230524]};
\nextgroupplot[point meta min=0.0206995, point meta max=0.0231994, title={$\rho{=}1$}, colorbar right, colorbar style={hmbar, height=0.0962\textwidth, ytick={0.0206995,0.0231994}, yticklabels={0.0207,0.0232}}]
\addplot[matrix plot*, point meta=explicit, mesh/cols=9] coordinates {(1,1) [0.021023] (2,1) [0.0216995] (3,1) [0.0218465] (4,1) [0.021974] (5,1) [0.0220818] (6,1) [0.0221308] (7,1) [0.0222387] (8,1) [0.0222975] (9,1) [0.0223563] (1,2) [0.0206995] (2,2) [0.0217093] (3,2) [0.0219445] (4,2) [0.022023] (5,2) [0.0220426] (6,2) [0.02217] (7,2) [0.022219] (8,2) [0.0223073] (9,2) [0.0223857] (1,3) [0.0206995] (2,3) [0.0213269] (3,3) [0.0219544] (4,3) [0.0219445] (5,3) [0.0220426] (6,3) [0.0221014] (7,3) [0.0221896] (8,3) [0.0223269] (9,3) [0.0223073] (1,4) [0.0206995] (2,4) [0.0213073] (3,4) [0.021474] (4,4) [0.0220622] (5,4) [0.0220132] (6,4) [0.0221406] (7,4) [0.0221994] (8,4) [0.022219] (9,4) [0.0222975] (1,5) [0.0206995] (2,5) [0.0213269] (3,5) [0.0214642] (4,5) [0.02167] (5,5) [0.0222583] (6,5) [0.0221602] (7,5) [0.0222975] (8,5) [0.0223563] (9,5) [0.0223269] (1,6) [0.0206995] (2,6) [0.0212387] (3,6) [0.0214936] (4,6) [0.0217191] (5,6) [0.0217681] (6,6) [0.0222779] (7,6) [0.0222387] (8,6) [0.0223269] (9,6) [0.0223563] (1,7) [0.0206995] (2,7) [0.0212093] (3,7) [0.0215132] (4,7) [0.0216897] (5,7) [0.0217485] (6,7) [0.0219445] (7,7) [0.0224641] (8,7) [0.0223759] (9,7) [0.0223367] (1,8) [0.0206995] (2,8) [0.0212779] (3,8) [0.021523] (4,8) [0.0217093] (5,8) [0.0217583] (6,8) [0.0218465] (7,8) [0.0220034] (8,8) [0.022523] (9,8) [0.0223367] (1,9) [0.0206995] (2,9) [0.0212779] (3,9) [0.0216112] (4,9) [0.0218269] (5,9) [0.0219642] (6,9) [0.0220034] (7,9) [0.0221014] (8,9) [0.0221602] (9,9) [0.0226798]};
\nextgroupplot[point meta min=0.775795, point meta max=0.798295, ylabel={\hmrow{Decay gate}}]
\addplot[matrix plot*, point meta=explicit, mesh/cols=9] coordinates {(1,1) [0.781001] (2,1) [0.783825] (3,1) [0.775795] (4,1) [0.778089] (5,1) [0.77906] (6,1) [0.779854] (7,1) [0.781707] (8,1) [0.778972] (9,1) [0.779854] (1,2) [0.781178] (2,2) [0.779236] (3,2) [0.780384] (4,2) [0.781531] (5,2) [0.780119] (6,2) [0.78453] (7,2) [0.781266] (8,2) [0.781266] (9,2) [0.784089] (1,3) [0.781266] (2,3) [0.777295] (3,3) [0.780384] (4,3) [0.782766] (5,3) [0.782678] (6,3) [0.786119] (7,3) [0.775795] (8,3) [0.780913] (9,3) [0.782413] (1,4) [0.779589] (2,4) [0.777825] (3,4) [0.781266] (4,4) [0.776237] (5,4) [0.781531] (6,4) [0.783207] (7,4) [0.781001] (8,4) [0.784883] (9,4) [0.785854] (1,5) [0.779236] (2,5) [0.784354] (3,5) [0.783119] (4,5) [0.777825] (5,5) [0.775795] (6,5) [0.781266] (7,5) [0.782766] (8,5) [0.781266] (9,5) [0.782325] (1,6) [0.775795] (2,6) [0.785589] (3,6) [0.785589] (4,6) [0.782325] (5,6) [0.778442] (6,6) [0.780119] (7,6) [0.782766] (8,6) [0.782501] (9,6) [0.780207] (1,7) [0.775795] (2,7) [0.778089] (3,7) [0.780913] (4,7) [0.780384] (5,7) [0.78506] (6,7) [0.784354] (7,7) [0.781707] (8,7) [0.786472] (9,7) [0.78453] (1,8) [0.775795] (2,8) [0.780648] (3,8) [0.779854] (4,8) [0.779942] (5,8) [0.781531] (6,8) [0.790707] (7,8) [0.786383] (8,8) [0.783825] (9,8) [0.776942] (1,9) [0.781707] (2,9) [0.784089] (3,9) [0.775795] (4,9) [0.778531] (5,9) [0.779325] (6,9) [0.776854] (7,9) [0.785325] (8,9) [0.782501] (9,9) [0.778707]};
\nextgroupplot[point meta min=0.775795, point meta max=0.798295]
\addplot[matrix plot*, point meta=explicit, mesh/cols=9] coordinates {(1,1) [0.783119] (2,1) [0.783119] (3,1) [0.786736] (4,1) [0.786119] (5,1) [0.787001] (6,1) [0.786119] (7,1) [0.78956] (8,1) [0.786472] (9,1) [0.787001] (1,2) [0.780384] (2,2) [0.782678] (3,2) [0.793089] (4,2) [0.788854] (5,2) [0.785413] (6,2) [0.785501] (7,2) [0.789295] (8,2) [0.788324] (9,2) [0.785854] (1,3) [0.783472] (2,3) [0.789383] (3,3) [0.784001] (4,3) [0.78753] (5,3) [0.785942] (6,3) [0.785413] (7,3) [0.783295] (8,3) [0.790707] (9,3) [0.783472] (1,4) [0.775795] (2,4) [0.787707] (3,4) [0.781001] (4,4) [0.781178] (5,4) [0.786383] (6,4) [0.789824] (7,4) [0.786648] (8,4) [0.785942] (9,4) [0.791677] (1,5) [0.785854] (2,5) [0.785236] (3,5) [0.786913] (4,5) [0.788677] (5,5) [0.779854] (6,5) [0.780736] (7,5) [0.790266] (8,5) [0.784089] (9,5) [0.784001] (1,6) [0.777384] (2,6) [0.788236] (3,6) [0.791677] (4,6) [0.787619] (5,6) [0.788942] (6,6) [0.784883] (7,6) [0.784972] (8,6) [0.780472] (9,6) [0.790883] (1,7) [0.776413] (2,7) [0.788589] (3,7) [0.784001] (4,7) [0.794501] (5,7) [0.787177] (6,7) [0.787795] (7,7) [0.786207] (8,7) [0.789824] (9,7) [0.79503] (1,8) [0.776678] (2,8) [0.788589] (3,8) [0.791677] (4,8) [0.783648] (5,8) [0.78506] (6,8) [0.792118] (7,8) [0.78806] (8,8) [0.787707] (9,8) [0.79653] (1,9) [0.785589] (2,9) [0.785236] (3,9) [0.791148] (4,9) [0.78206] (5,9) [0.788236] (6,9) [0.789119] (7,9) [0.788501] (8,9) [0.792118] (9,9) [0.782325]};
\nextgroupplot[point meta min=0.775795, point meta max=0.798295]
\addplot[matrix plot*, point meta=explicit, mesh/cols=9] coordinates {(1,1) [0.782413] (2,1) [0.782501] (3,1) [0.789471] (4,1) [0.784089] (5,1) [0.787089] (6,1) [0.785501] (7,1) [0.788766] (8,1) [0.784442] (9,1) [0.789207] (1,2) [0.782148] (2,2) [0.781972] (3,2) [0.780913] (4,2) [0.791677] (5,2) [0.788677] (6,2) [0.790266] (7,2) [0.779589] (8,2) [0.78453] (9,2) [0.790442] (1,3) [0.782678] (2,3) [0.784707] (3,3) [0.782854] (4,3) [0.791236] (5,3) [0.791236] (6,3) [0.789648] (7,3) [0.780736] (8,3) [0.787707] (9,3) [0.785236] (1,4) [0.777825] (2,4) [0.785325] (3,4) [0.785413] (4,4) [0.778972] (5,4) [0.784972] (6,4) [0.790442] (7,4) [0.789648] (8,4) [0.784089] (9,4) [0.785942] (1,5) [0.785589] (2,5) [0.788766] (3,5) [0.786207] (4,5) [0.789119] (5,5) [0.778531] (6,5) [0.787619] (7,5) [0.783295] (8,5) [0.790266] (9,5) [0.790883] (1,6) [0.775795] (2,6) [0.78806] (3,6) [0.79256] (4,6) [0.777295] (5,6) [0.787971] (6,6) [0.783825] (7,6) [0.790266] (8,6) [0.793971] (9,6) [0.787001] (1,7) [0.785589] (2,7) [0.784354] (3,7) [0.779501] (4,7) [0.791413] (5,7) [0.78753] (6,7) [0.786648] (7,7) [0.78453] (8,7) [0.78453] (9,7) [0.78506] (1,8) [0.775795] (2,8) [0.784883] (3,8) [0.781178] (4,8) [0.784972] (5,8) [0.781972] (6,8) [0.788677] (7,8) [0.781795] (8,8) [0.786119] (9,8) [0.786736] (1,9) [0.785236] (2,9) [0.779589] (3,9) [0.783295] (4,9) [0.787089] (5,9) [0.785413] (6,9) [0.791148] (7,9) [0.785942] (8,9) [0.783119] (9,9) [0.781883]};
\nextgroupplot[point meta min=0.775795, point meta max=0.798295]
\addplot[matrix plot*, point meta=explicit, mesh/cols=9] coordinates {(1,1) [0.781266] (2,1) [0.781442] (3,1) [0.784354] (4,1) [0.782854] (5,1) [0.783472] (6,1) [0.784089] (7,1) [0.783825] (8,1) [0.786913] (9,1) [0.788766] (1,2) [0.778707] (2,2) [0.780384] (3,2) [0.784972] (4,2) [0.785236] (5,2) [0.786648] (6,2) [0.781442] (7,2) [0.785325] (8,2) [0.787442] (9,2) [0.785766] (1,3) [0.778089] (2,3) [0.780119] (3,3) [0.781442] (4,3) [0.783472] (5,3) [0.785589] (6,3) [0.78506] (7,3) [0.782854] (8,3) [0.787177] (9,3) [0.782766] (1,4) [0.777648] (2,4) [0.784972] (3,4) [0.786648] (4,4) [0.777295] (5,4) [0.786119] (6,4) [0.784883] (7,4) [0.787795] (8,4) [0.786119] (9,4) [0.784883] (1,5) [0.780648] (2,5) [0.776678] (3,5) [0.78506] (4,5) [0.782678] (5,5) [0.776413] (6,5) [0.781001] (7,5) [0.786119] (8,5) [0.787089] (9,5) [0.779236] (1,6) [0.784089] (2,6) [0.777295] (3,6) [0.781707] (4,6) [0.78806] (5,6) [0.787001] (6,6) [0.781883] (7,6) [0.783295] (8,6) [0.784089] (9,6) [0.78753] (1,7) [0.782678] (2,7) [0.78806] (3,7) [0.781531] (4,7) [0.778089] (5,7) [0.783913] (6,7) [0.784707] (7,7) [0.782413] (8,7) [0.781442] (9,7) [0.783825] (1,8) [0.77756] (2,8) [0.787266] (3,8) [0.785236] (4,8) [0.787354] (5,8) [0.783472] (6,8) [0.786648] (7,8) [0.78356] (8,8) [0.784001] (9,8) [0.780384] (1,9) [0.784795] (2,9) [0.781266] (3,9) [0.784442] (4,9) [0.787001] (5,9) [0.783825] (6,9) [0.785413] (7,9) [0.789295] (8,9) [0.780648] (9,9) [0.780207]};
\nextgroupplot[point meta min=0.775795, point meta max=0.798295, colorbar right, colorbar style={hmbar, height=0.0962\textwidth, ytick={0.775795,0.798295}, yticklabels={0.776,0.798}}]
\addplot[matrix plot*, point meta=explicit, mesh/cols=9] coordinates {(1,1) [0.783472] (2,1) [0.78956] (3,1) [0.792207] (4,1) [0.798295] (5,1) [0.796354] (6,1) [0.797765] (7,1) [0.79353] (8,1) [0.798295] (9,1) [0.794324] (1,2) [0.779325] (2,2) [0.784354] (3,2) [0.787707] (4,2) [0.795383] (5,2) [0.798295] (6,2) [0.798295] (7,2) [0.798295] (8,2) [0.796706] (9,2) [0.79503] (1,3) [0.782501] (2,3) [0.78903] (3,3) [0.786119] (4,3) [0.795824] (5,3) [0.797765] (6,3) [0.791413] (7,3) [0.797412] (8,3) [0.798295] (9,3) [0.796442] (1,4) [0.784442] (2,4) [0.791236] (3,4) [0.790001] (4,4) [0.782148] (5,4) [0.798295] (6,4) [0.794148] (7,4) [0.793442] (8,4) [0.796795] (9,4) [0.79353] (1,5) [0.782325] (2,5) [0.784883] (3,5) [0.793001] (4,5) [0.790442] (5,5) [0.781883] (6,5) [0.788413] (7,5) [0.793971] (8,5) [0.795648] (9,5) [0.795295] (1,6) [0.778089] (2,6) [0.786472] (3,6) [0.79256] (4,6) [0.79353] (5,6) [0.793177] (6,6) [0.787001] (7,6) [0.79256] (8,6) [0.794324] (9,6) [0.798295] (1,7) [0.781266] (2,7) [0.781178] (3,7) [0.788324] (4,7) [0.793442] (5,7) [0.790707] (6,7) [0.794765] (7,7) [0.789471] (8,7) [0.795912] (9,7) [0.79503] (1,8) [0.783648] (2,8) [0.786383] (3,8) [0.790177] (4,8) [0.790883] (5,8) [0.793618] (6,8) [0.793883] (7,8) [0.790266] (8,8) [0.789119] (9,8) [0.793001] (1,9) [0.787883] (2,9) [0.787883] (3,9) [0.790442] (4,9) [0.794148] (5,9) [0.790883] (6,9) [0.798295] (7,9) [0.795824] (8,9) [0.797324] (9,9) [0.784707]};
\nextgroupplot[point meta min=116.99, point meta max=166.988, ylabel={\hmrow{Erase}}]
\addplot[matrix plot*, point meta=explicit, mesh/cols=9] coordinates {(1,1) [166.988] (2,1) [158.557] (3,1) [159.733] (4,1) [156.008] (5,1) [154.243] (6,1) [151.695] (7,1) [147.773] (8,1) [150.518] (9,1) [148.95] (1,2) [166.988] (2,2) [162.871] (3,2) [158.753] (4,2) [153.459] (5,2) [150.518] (6,2) [149.538] (7,2) [148.557] (8,2) [147.969] (9,2) [144.832] (1,3) [166.988] (2,3) [161.302] (3,3) [160.126] (4,3) [156.204] (5,3) [151.891] (6,3) [149.538] (7,3) [151.695] (8,3) [150.126] (9,3) [146.401] (1,4) [166.988] (2,4) [163.263] (3,4) [157.381] (4,4) [160.714] (5,4) [151.891] (6,4) [150.91] (7,4) [151.695] (8,4) [148.165] (9,4) [145.812] (1,5) [166.988] (2,5) [160.518] (3,5) [156.596] (4,5) [157.773] (5,5) [159.341] (6,5) [152.675] (7,5) [150.126] (8,5) [149.538] (9,5) [146.205] (1,6) [166.988] (2,6) [160.518] (3,6) [153.263] (4,6) [154.636] (5,6) [152.283] (6,6) [156.008] (7,6) [150.518] (8,6) [149.146] (9,6) [150.714] (1,7) [166.988] (2,7) [161.89] (3,7) [157.773] (4,7) [154.243] (5,7) [151.695] (6,7) [151.106] (7,7) [153.459] (8,7) [149.538] (9,7) [148.95] (1,8) [166.988] (2,8) [162.478] (3,8) [157.577] (4,8) [156.008] (5,8) [154.44] (6,8) [147.969] (7,8) [147.381] (8,8) [153.263] (9,8) [149.734] (1,9) [166.988] (2,9) [159.733] (3,9) [160.91] (4,9) [158.165] (5,9) [151.695] (6,9) [152.479] (7,9) [147.773] (8,9) [150.126] (9,9) [151.695]};
\nextgroupplot[point meta min=116.99, point meta max=166.988]
\addplot[matrix plot*, point meta=explicit, mesh/cols=9] coordinates {(1,1) [162.675] (2,1) [151.695] (3,1) [145.224] (4,1) [142.283] (5,1) [141.107] (6,1) [139.538] (7,1) [137.185] (8,1) [137.185] (9,1) [135.225] (1,2) [164.831] (2,2) [156.4] (3,2) [144.244] (4,2) [140.715] (5,2) [140.715] (6,2) [140.518] (7,2) [135.813] (8,2) [136.009] (9,2) [135.421] (1,3) [162.282] (2,3) [147.381] (3,3) [153.851] (4,3) [142.871] (5,3) [140.518] (6,3) [139.342] (7,3) [138.362] (8,3) [134.44] (9,3) [137.577] (1,4) [166.204] (2,4) [148.95] (3,4) [148.557] (4,4) [155.224] (5,4) [143.656] (6,4) [139.93] (7,4) [139.342] (8,4) [139.538] (9,4) [134.048] (1,5) [161.694] (2,5) [151.106] (3,5) [146.205] (4,5) [142.871] (5,5) [152.479] (6,5) [143.656] (7,5) [139.538] (8,5) [138.362] (9,5) [136.989] (1,6) [164.243] (2,6) [150.518] (3,6) [145.616] (4,6) [143.46] (5,6) [140.715] (6,6) [149.538] (7,6) [139.342] (8,6) [140.518] (9,6) [134.832] (1,7) [165.027] (2,7) [148.557] (3,7) [145.812] (4,7) [138.362] (5,7) [139.93] (6,7) [137.185] (7,7) [145.812] (8,7) [136.009] (9,7) [131.499] (1,8) [165.223] (2,8) [148.165] (3,8) [141.107] (4,8) [142.283] (5,8) [140.715] (6,8) [137.185] (7,8) [136.989] (8,8) [147.185] (9,8) [135.421] (1,9) [161.302] (2,9) [148.557] (3,9) [142.675] (4,9) [145.224] (5,9) [139.93] (6,9) [137.577] (7,9) [135.813] (8,9) [135.225] (9,9) [147.185]};
\nextgroupplot[point meta min=116.99, point meta max=166.988]
\addplot[matrix plot*, point meta=explicit, mesh/cols=9] coordinates {(1,1) [161.106] (2,1) [150.518] (3,1) [139.93] (4,1) [141.107] (5,1) [137.185] (6,1) [137.185] (7,1) [134.832] (8,1) [136.989] (9,1) [133.46] (1,2) [161.302] (2,2) [155.028] (3,2) [143.852] (4,2) [136.793] (5,2) [135.421] (6,2) [132.48] (7,2) [137.97] (8,2) [134.048] (9,2) [131.695] (1,3) [160.322] (2,3) [147.185] (3,3) [153.263] (4,3) [138.166] (5,3) [137.185] (6,3) [133.656] (7,3) [136.205] (8,3) [134.048] (9,3) [131.891] (1,4) [160.714] (2,4) [148.165] (3,4) [144.44] (4,4) [154.243] (5,4) [140.715] (6,4) [137.185] (7,4) [134.832] (8,4) [135.028] (9,4) [132.48] (1,5) [158.165] (2,5) [145.028] (3,5) [145.42] (4,5) [139.146] (5,5) [151.695] (6,5) [137.97] (7,5) [137.185] (8,5) [133.264] (9,5) [130.715] (1,6) [165.616] (2,6) [146.205] (3,6) [141.695] (4,6) [144.048] (5,6) [137.381] (6,6) [148.95] (7,6) [138.558] (8,6) [136.009] (9,6) [134.244] (1,7) [155.616] (2,7) [148.557] (3,7) [144.048] (4,7) [139.93] (5,7) [137.185] (6,7) [136.989] (7,7) [146.793] (8,7) [136.205] (9,7) [136.401] (1,8) [166.596] (2,8) [147.969] (3,8) [143.46] (4,8) [140.126] (5,8) [140.126] (6,8) [135.225] (7,8) [139.538] (8,8) [147.969] (9,8) [136.009] (1,9) [159.733] (2,9) [149.146] (3,9) [143.852] (4,9) [142.283] (5,9) [139.538] (6,9) [133.264] (7,9) [135.028] (8,9) [135.421] (9,9) [146.008]};
\nextgroupplot[point meta min=116.99, point meta max=166.988]
\addplot[matrix plot*, point meta=explicit, mesh/cols=9] coordinates {(1,1) [164.047] (2,1) [152.871] (3,1) [145.812] (4,1) [141.891] (5,1) [140.715] (6,1) [137.97] (7,1) [138.362] (8,1) [136.989] (9,1) [136.989] (1,2) [163.067] (2,2) [158.753] (3,2) [146.008] (4,2) [140.715] (5,2) [138.362] (6,2) [138.362] (7,2) [134.244] (8,2) [133.656] (9,2) [132.872] (1,3) [163.067] (2,3) [151.695] (3,3) [156.204] (4,3) [143.263] (5,3) [143.46] (6,3) [139.93] (7,3) [138.558] (8,3) [135.813] (9,3) [136.793] (1,4) [163.067] (2,4) [150.91] (3,4) [144.44] (4,4) [157.577] (5,4) [141.891] (6,4) [139.93] (7,4) [135.028] (8,4) [137.577] (9,4) [135.028] (1,5) [165.027] (2,5) [155.028] (3,5) [145.616] (4,5) [145.812] (5,5) [154.636] (6,5) [141.891] (7,5) [138.362] (8,5) [137.185] (9,5) [137.185] (1,6) [161.106] (2,6) [156.596] (3,6) [148.557] (4,6) [141.303] (5,6) [140.715] (6,6) [151.695] (7,6) [140.715] (8,6) [140.126] (9,6) [137.381] (1,7) [164.047] (2,7) [149.734] (3,7) [146.205] (4,7) [146.008] (5,7) [140.715] (6,7) [139.538] (7,7) [149.734] (8,7) [139.146] (9,7) [137.185] (1,8) [163.655] (2,8) [149.538] (3,8) [147.185] (4,8) [144.244] (5,8) [141.891] (6,8) [140.126] (7,8) [137.381] (8,8) [150.91] (9,8) [141.107] (1,9) [160.91] (2,9) [151.695] (3,9) [143.852] (4,9) [141.107] (5,9) [141.303] (6,9) [139.538] (7,9) [134.832] (8,9) [138.362] (9,9) [148.95]};
\nextgroupplot[point meta min=116.99, point meta max=166.988, colorbar right, colorbar style={hmbar, height=0.0962\textwidth, ytick={116.99,166.988}, yticklabels={117,167}}]
\addplot[matrix plot*, point meta=explicit, mesh/cols=9] coordinates {(1,1) [159.341] (2,1) [140.715] (3,1) [131.499] (4,1) [124.637] (5,1) [122.48] (6,1) [119.931] (7,1) [120.519] (8,1) [116.99] (9,1) [116.99] (1,2) [155.616] (2,2) [153.263] (3,2) [135.028] (4,2) [127.186] (5,2) [122.088] (6,2) [117.97] (7,2) [116.99] (8,2) [116.99] (9,2) [116.99] (1,3) [154.243] (2,3) [139.93] (3,3) [150.126] (4,3) [127.186] (5,3) [122.088] (6,3) [122.088] (7,3) [116.99] (8,3) [116.99] (9,3) [116.99] (1,4) [152.871] (2,4) [139.342] (3,4) [130.715] (4,4) [151.695] (5,4) [124.245] (6,4) [121.892] (7,4) [120.323] (8,4) [117.774] (9,4) [117.97] (1,5) [152.283] (2,5) [139.538] (3,5) [129.146] (4,5) [128.558] (5,5) [148.95] (6,5) [129.146] (7,5) [124.245] (8,5) [120.911] (9,5) [117.774] (1,6) [157.773] (2,6) [141.303] (3,6) [135.813] (4,6) [128.95] (5,6) [124.637] (6,6) [145.224] (7,6) [125.421] (8,6) [122.088] (9,6) [116.99] (1,7) [155.42] (2,7) [142.675] (3,7) [134.048] (4,7) [127.186] (5,7) [125.617] (6,7) [122.48] (7,7) [141.107] (8,7) [122.872] (9,7) [119.931] (1,8) [153.851] (2,8) [141.107] (3,8) [131.695] (4,8) [128.558] (5,8) [124.048] (6,8) [121.499] (7,8) [122.088] (8,8) [145.028] (9,8) [123.46] (1,9) [155.42] (2,9) [142.087] (3,9) [134.832] (4,9) [130.911] (5,9) [128.558] (6,9) [121.892] (7,9) [122.088] (8,9) [120.911] (9,9) [145.028]};
\nextgroupplot[point meta min=96.8888, point meta max=151.887, ylabel={\hmrow{Write}}]
\addplot[matrix plot*, point meta=explicit, mesh/cols=9] coordinates {(1,1) [151.887] (2,1) [142.181] (3,1) [144.77] (4,1) [139.162] (5,1) [136.789] (6,1) [133.77] (7,1) [130.103] (8,1) [132.044] (9,1) [131.613] (1,2) [151.887] (2,2) [146.926] (3,2) [141.75] (4,2) [135.927] (5,2) [132.907] (6,2) [130.966] (7,2) [130.75] (8,2) [130.103] (9,2) [127.084] (1,3) [151.887] (2,3) [146.064] (3,3) [143.907] (4,3) [138.731] (5,3) [134.417] (6,3) [132.044] (7,3) [135.064] (8,3) [132.26] (9,3) [129.241] (1,4) [151.887] (2,4) [147.358] (3,4) [141.103] (4,4) [144.77] (5,4) [135.28] (6,4) [133.339] (7,4) [133.986] (8,4) [130.103] (9,4) [128.162] (1,5) [151.887] (2,5) [144.554] (3,5) [139.378] (4,5) [140.456] (5,5) [142.613] (6,5) [134.633] (7,5) [132.692] (8,5) [131.182] (9,5) [128.809] (1,6) [151.887] (2,6) [144.554] (3,6) [136.789] (4,6) [137.868] (5,6) [135.927] (6,6) [139.378] (7,6) [132.044] (8,6) [131.182] (9,6) [132.26] (1,7) [151.887] (2,7) [146.711] (3,7) [141.75] (4,7) [136.789] (5,7) [133.339] (6,7) [133.339] (7,7) [135.711] (8,7) [130.966] (9,7) [130.103] (1,8) [151.887] (2,8) [146.064] (3,8) [140.887] (4,8) [138.731] (5,8) [137.005] (6,8) [130.966] (7,8) [129.025] (8,8) [135.064] (9,8) [132.044] (1,9) [151.887] (2,9) [142.828] (3,9) [144.77] (4,9) [142.181] (5,9) [135.28] (6,9) [135.064] (7,9) [129.241] (8,9) [131.182] (9,9) [135.711]};
\nextgroupplot[point meta min=96.8888, point meta max=151.887]
\addplot[matrix plot*, point meta=explicit, mesh/cols=9] coordinates {(1,1) [147.789] (2,1) [133.339] (3,1) [125.574] (4,1) [123.417] (5,1) [121.692] (6,1) [119.104] (7,1) [116.731] (8,1) [117.163] (9,1) [115.222] (1,2) [149.514] (2,2) [138.946] (3,2) [125.358] (4,2) [121.692] (5,2) [121.261] (6,2) [120.614] (7,2) [115.653] (8,2) [116.084] (9,2) [115.222] (1,3) [145.417] (2,3) [129.241] (3,3) [135.28] (4,3) [122.77] (5,3) [120.614] (6,3) [119.104] (7,3) [118.888] (8,3) [114.143] (9,3) [117.81] (1,4) [150.377] (2,4) [130.535] (3,4) [129.672] (4,4) [136.789] (5,4) [123.633] (6,4) [120.182] (7,4) [119.319] (8,4) [119.104] (9,4) [113.712] (1,5) [145.632] (2,5) [132.692] (3,5) [126.653] (4,5) [122.986] (5,5) [133.986] (6,5) [124.28] (7,5) [119.319] (8,5) [118.025] (9,5) [117.594] (1,6) [149.083] (2,6) [131.613] (3,6) [125.574] (4,6) [124.711] (5,6) [121.261] (6,6) [130.966] (7,6) [120.398] (8,6) [120.829] (9,6) [114.143] (1,7) [149.514] (2,7) [129.888] (3,7) [127.084] (4,7) [119.104] (5,7) [120.182] (6,7) [117.594] (7,7) [126.437] (8,7) [115.653] (9,7) [111.339] (1,8) [149.514] (2,8) [129.888] (3,8) [122.77] (4,8) [122.77] (5,8) [121.261] (6,8) [116.947] (7,8) [116.516] (8,8) [127.515] (9,8) [115.006] (1,9) [143.907] (2,9) [129.888] (3,9) [122.986] (4,9) [125.79] (5,9) [119.104] (6,9) [116.731] (7,9) [115.653] (8,9) [114.79] (9,9) [129.672]};
\nextgroupplot[point meta min=96.8888, point meta max=151.887]
\addplot[matrix plot*, point meta=explicit, mesh/cols=9] coordinates {(1,1) [146.064] (2,1) [132.044] (3,1) [120.398] (4,1) [120.398] (5,1) [117.594] (6,1) [116.731] (7,1) [113.927] (8,1) [116.516] (9,1) [113.28] (1,2) [144.77] (2,2) [136.789] (3,2) [124.711] (4,2) [117.163] (5,2) [115.653] (6,2) [111.771] (7,2) [117.81] (8,2) [113.712] (9,2) [111.339] (1,3) [143.907] (2,3) [128.378] (3,3) [135.28] (4,3) [117.81] (5,3) [116.516] (6,3) [113.712] (7,3) [116.516] (8,3) [113.712] (9,3) [111.124] (1,4) [144.554] (2,4) [130.103] (3,4) [124.927] (4,4) [136.358] (5,4) [121.476] (6,4) [116.731] (7,4) [114.79] (8,4) [113.712] (9,4) [112.202] (1,5) [142.181] (2,5) [126.221] (3,5) [125.79] (4,5) [119.319] (5,5) [133.339] (6,5) [117.81] (7,5) [117.594] (8,5) [112.849] (9,5) [110.692] (1,6) [150.593] (2,6) [128.162] (3,6) [121.692] (4,6) [124.927] (5,6) [118.025] (6,6) [130.535] (7,6) [118.672] (8,6) [115.222] (9,6) [113.712] (1,7) [139.162] (2,7) [129.888] (3,7) [124.496] (4,7) [120.398] (5,7) [117.81] (6,7) [116.947] (7,7) [127.731] (8,7) [116.947] (9,7) [116.084] (1,8) [150.162] (2,8) [128.809] (3,8) [124.496] (4,8) [120.614] (5,8) [121.476] (6,8) [115.222] (7,8) [120.182] (8,8) [128.809] (9,8) [116.516] (1,9) [142.828] (2,9) [130.535] (3,9) [124.927] (4,9) [122.339] (5,9) [118.672] (6,9) [112.849] (7,9) [114.79] (8,9) [115.006] (9,9) [128.378]};
\nextgroupplot[point meta min=96.8888, point meta max=151.887]
\addplot[matrix plot*, point meta=explicit, mesh/cols=9] coordinates {(1,1) [149.514] (2,1) [135.28] (3,1) [126.437] (4,1) [122.77] (5,1) [120.829] (6,1) [118.672] (7,1) [118.672] (8,1) [117.163] (9,1) [116.516] (1,2) [147.358] (2,2) [141.319] (3,2) [126.868] (4,2) [121.476] (5,2) [117.81] (6,2) [118.888] (7,2) [114.79] (8,2) [113.712] (9,2) [113.065] (1,3) [147.573] (2,3) [133.77] (3,3) [138.299] (4,3) [123.633] (5,3) [123.417] (6,3) [119.104] (7,3) [118.888] (8,3) [116.084] (9,3) [116.516] (1,4) [147.573] (2,4) [132.26] (3,4) [126.221] (4,4) [140.24] (5,4) [122.123] (6,4) [119.535] (7,4) [114.79] (8,4) [117.163] (9,4) [115.006] (1,5) [149.73] (2,5) [136.789] (3,5) [126.868] (4,5) [126.653] (5,5) [136.789] (6,5) [122.339] (7,5) [118.241] (8,5) [116.731] (9,5) [117.81] (1,6) [145.632] (2,6) [138.084] (3,6) [129.456] (4,6) [122.123] (5,6) [120.614] (6,6) [133.77] (7,6) [121.692] (8,6) [120.398] (9,6) [116.947] (1,7) [148.22] (2,7) [131.613] (3,7) [127.947] (4,7) [126.868] (5,7) [121.261] (6,7) [120.398] (7,7) [130.966] (8,7) [119.104] (9,7) [117.594] (1,8) [147.573] (2,8) [131.613] (3,8) [128.162] (4,8) [124.064] (5,8) [122.986] (6,8) [120.398] (7,8) [117.81] (8,8) [132.044] (9,8) [121.261] (1,9) [143.475] (2,9) [133.339] (3,9) [125.358] (4,9) [121.476] (5,9) [122.986] (6,9) [119.535] (7,9) [114.79] (8,9) [119.319] (9,9) [131.613]};
\nextgroupplot[point meta min=96.8888, point meta max=151.887, colorbar right, colorbar style={hmbar, height=0.0962\textwidth, ytick={96.8888,151.887}, yticklabels={96.9,152}}]
\addplot[matrix plot*, point meta=explicit, mesh/cols=9] coordinates {(1,1) [144.985] (2,1) [122.123] (3,1) [111.986] (4,1) [105.3] (5,1) [102.496] (6,1) [99.9083] (7,1) [101.202] (8,1) [96.8888] (9,1) [96.8888] (1,2) [140.24] (2,2) [135.927] (3,2) [115.869] (4,2) [107.457] (5,2) [102.928] (6,2) [97.7515] (7,2) [96.8888] (8,2) [96.8888] (9,2) [96.8888] (1,3) [137.436] (2,3) [121.476] (3,3) [132.907] (4,3) [107.457] (5,3) [102.496] (6,3) [102.496] (7,3) [96.8888] (8,3) [96.8888] (9,3) [96.8888] (1,4) [137.436] (2,4) [120.398] (3,4) [111.986] (4,4) [135.064] (5,4) [104.869] (6,4) [101.202] (7,4) [100.555] (8,4) [98.3986] (9,4) [99.0456] (1,5) [136.142] (2,5) [121.692] (3,5) [110.692] (4,5) [109.614] (5,5) [131.613] (6,5) [110.045] (7,5) [104.653] (8,5) [101.202] (9,5) [97.3202] (1,6) [141.75] (2,6) [122.77] (3,6) [116.731] (4,6) [108.967] (5,6) [104.653] (6,6) [127.947] (7,6) [106.379] (8,6) [101.849] (9,6) [96.8888] (1,7) [140.456] (2,7) [124.496] (3,7) [114.79] (4,7) [108.104] (5,7) [106.81] (6,7) [102.496] (7,7) [122.339] (8,7) [103.359] (9,7) [100.555] (1,8) [137.868] (2,8) [122.77] (3,8) [113.065] (4,8) [109.614] (5,8) [104.006] (6,8) [102.496] (7,8) [102.496] (8,8) [126.868] (9,8) [104.006] (1,9) [139.378] (2,9) [123.633] (3,9) [115.653] (4,9) [111.339] (5,9) [108.967] (6,9) [102.928] (7,9) [102.928] (8,9) [101.202] (9,9) [128.594]};
\end{groupplot}
\end{tikzpicture}

%% file: assets/rho_sweep_tokencount.tex
\begin{tikzpicture}[fteframe]
\begin{groupplot}[group style={group size=3 by 5,
    horizontal sep=0.035\textwidth, vertical sep=0.045\textwidth,
    x descriptions at=edge bottom, y descriptions at=edge left},
  fte, scale only axis, width=0.245\textwidth, height=0.135\textwidth,
  xlabel={Avg.\ context tokens}, xmin=-100, xmax=2150,
  xtick={0,1024,2048}, xticklabels={0,195k,389k}]
\nextgroupplot[ymin=0.3, ymax=0.92, ytick={0.5,0.7,0.9}, title={Easy setting}, ylabel={$\rho{=}0.1$}, legend to name=sweeplegend, legend columns=3]
\addplot[hard] coordinates {(0,0.8216) (512,0.4984) (1024,0.3852) (1536,0.4208) (2048,0.3476)};
\addlegendentry{$\rho{=}0$}
\addplot[mix] coordinates {(0,0.8176) (512,0.7770) (1024,0.7137) (1536,0.6447) (2048,0.5548)};
\addlegendentry{mixture (row $\rho$)}
\addplot[easy] coordinates {(0,0.8589) (512,0.8145) (1024,0.7812) (1536,0.7499) (2048,0.6868)};
\addlegendentry{$\rho{=}1$}
\nextgroupplot[ymin=0.3, ymax=0.92, ytick={0.5,0.7,0.9}, title={Hard setting}]
\addplot[hard, forget plot] coordinates {(0,0.7968) (512,0.7322) (1024,0.6916) (1536,0.6775) (2048,0.5899)};
\addplot[mix, forget plot] coordinates {(0,0.7748) (512,0.6924) (1024,0.6762) (1536,0.7279) (2048,0.6462)};
\addplot[easy, forget plot] coordinates {(0,0.7786) (512,0.6353) (1024,0.6029) (1536,0.5873) (2048,0.5637)};
\nextgroupplot[ymin=0.3, ymax=0.92, ytick={0.5,0.7,0.9}, title={Average}]
\addplot[hard, forget plot] coordinates {(0,0.8093) (512,0.6176) (1024,0.5464) (1536,0.5522) (2048,0.4712)};
\addplot[mix, forget plot] coordinates {(0,0.7964) (512,0.7338) (1024,0.6940) (1536,0.6873) (2048,0.6014)};
\addplot[easy, forget plot] coordinates {(0,0.8191) (512,0.7231) (1024,0.6874) (1536,0.6667) (2048,0.6240)};
\nextgroupplot[ymin=0.3, ymax=0.92, ytick={0.5,0.7,0.9}, ylabel={$\rho{=}0.3$}]
\addplot[hard, forget plot] coordinates {(0,0.8216) (512,0.4984) (1024,0.3852) (1536,0.4208) (2048,0.3476)};
\addplot[mix, forget plot] coordinates {(0,0.8499) (512,0.8070) (1024,0.7303) (1536,0.7119) (2048,0.6462)};
\addplot[easy, forget plot] coordinates {(0,0.8589) (512,0.8145) (1024,0.7812) (1536,0.7499) (2048,0.6868)};
\nextgroupplot[ymin=0.3, ymax=0.92, ytick={0.5,0.7,0.9}]
\addplot[hard, forget plot] coordinates {(0,0.7968) (512,0.7322) (1024,0.6916) (1536,0.6775) (2048,0.5899)};
\addplot[mix, forget plot] coordinates {(0,0.7902) (512,0.6931) (1024,0.6911) (1536,0.7225) (2048,0.6254)};
\addplot[easy, forget plot] coordinates {(0,0.7786) (512,0.6353) (1024,0.6029) (1536,0.5873) (2048,0.5637)};
\nextgroupplot[ymin=0.3, ymax=0.92, ytick={0.5,0.7,0.9}]
\addplot[hard, forget plot] coordinates {(0,0.8093) (512,0.6176) (1024,0.5464) (1536,0.5522) (2048,0.4712)};
\addplot[mix, forget plot] coordinates {(0,0.8203) (512,0.7489) (1024,0.7097) (1536,0.7173) (2048,0.6356)};
\addplot[easy, forget plot] coordinates {(0,0.8191) (512,0.7231) (1024,0.6874) (1536,0.6667) (2048,0.6240)};
\nextgroupplot[ymin=0.3, ymax=0.92, ytick={0.5,0.7,0.9}, ylabel={$\rho{=}0.5$}]
\addplot[hard, forget plot] coordinates {(0,0.8216) (512,0.4984) (1024,0.3852) (1536,0.4208) (2048,0.3476)};
\addplot[mix, forget plot] coordinates {(0,0.8569) (512,0.7940) (1024,0.7317) (1536,0.7307) (2048,0.6157)};
\addplot[easy, forget plot] coordinates {(0,0.8589) (512,0.8145) (1024,0.7812) (1536,0.7499) (2048,0.6868)};
\nextgroupplot[ymin=0.3, ymax=0.92, ytick={0.5,0.7,0.9}]
\addplot[hard, forget plot] coordinates {(0,0.7968) (512,0.7322) (1024,0.6916) (1536,0.6775) (2048,0.5899)};
\addplot[mix, forget plot] coordinates {(0,0.7961) (512,0.7382) (1024,0.7001) (1536,0.6744) (2048,0.5975)};
\addplot[easy, forget plot] coordinates {(0,0.7786) (512,0.6353) (1024,0.6029) (1536,0.5873) (2048,0.5637)};
\nextgroupplot[ymin=0.3, ymax=0.92, ytick={0.5,0.7,0.9}]
\addplot[hard, forget plot] coordinates {(0,0.8093) (512,0.6176) (1024,0.5464) (1536,0.5522) (2048,0.4712)};
\addplot[mix, forget plot] coordinates {(0,0.8267) (512,0.7655) (1024,0.7151) (1536,0.7019) (2048,0.6064)};
\addplot[easy, forget plot] coordinates {(0,0.8191) (512,0.7231) (1024,0.6874) (1536,0.6667) (2048,0.6240)};
\nextgroupplot[ymin=0.3, ymax=0.92, ytick={0.5,0.7,0.9}, ylabel={$\rho{=}0.7$}]
\addplot[hard, forget plot] coordinates {(0,0.8216) (512,0.4984) (1024,0.3852) (1536,0.4208) (2048,0.3476)};
\addplot[mix, forget plot] coordinates {(0,0.8319) (512,0.7610) (1024,0.7516) (1536,0.7107) (2048,0.6463)};
\addplot[easy, forget plot] coordinates {(0,0.8589) (512,0.8145) (1024,0.7812) (1536,0.7499) (2048,0.6868)};
\nextgroupplot[ymin=0.3, ymax=0.92, ytick={0.5,0.7,0.9}]
\addplot[hard, forget plot] coordinates {(0,0.7968) (512,0.7322) (1024,0.6916) (1536,0.6775) (2048,0.5899)};
\addplot[mix, forget plot] coordinates {(0,0.7912) (512,0.7254) (1024,0.6593) (1536,0.6770) (2048,0.6304)};
\addplot[easy, forget plot] coordinates {(0,0.7786) (512,0.6353) (1024,0.6029) (1536,0.5873) (2048,0.5637)};
\nextgroupplot[ymin=0.3, ymax=0.92, ytick={0.5,0.7,0.9}]
\addplot[hard, forget plot] coordinates {(0,0.8093) (512,0.6176) (1024,0.5464) (1536,0.5522) (2048,0.4712)};
\addplot[mix, forget plot] coordinates {(0,0.8117) (512,0.7428) (1024,0.7031) (1536,0.6934) (2048,0.6382)};
\addplot[easy, forget plot] coordinates {(0,0.8191) (512,0.7231) (1024,0.6874) (1536,0.6667) (2048,0.6240)};
\nextgroupplot[ymin=0.3, ymax=1.02, ytick={0.5,0.7,0.9}, ylabel={$\rho{=}0.9$}]
\addplot[hard, forget plot] coordinates {(0,0.8216) (512,0.4984) (1024,0.3852) (1536,0.4208) (2048,0.3476)};
\addplot[mix, forget plot] coordinates {(0,0.8593) (512,0.7894) (1024,0.7547) (1536,0.7185) (2048,0.6451)};
\addplot[easy, forget plot] coordinates {(0,0.8589) (512,0.8145) (1024,0.7812) (1536,0.7499) (2048,0.6868)};
\nextgroupplot[ymin=0.3, ymax=1.02, ytick={0.5,0.7,0.9}]
\addplot[hard, forget plot] coordinates {(0,0.7968) (512,0.7322) (1024,0.6916) (1536,0.6775) (2048,0.5899)};
\addplot[mix, forget plot] coordinates {(0,0.7914) (512,0.6988) (1024,0.6519) (1536,0.6532) (2048,0.5748)};
\addplot[easy, forget plot] coordinates {(0,0.7786) (512,0.6353) (1024,0.6029) (1536,0.5873) (2048,0.5637)};
\nextgroupplot[ymin=0.3, ymax=1.02, ytick={0.5,0.7,0.9}]
\addplot[hard, forget plot] coordinates {(0,0.8093) (512,0.6176) (1024,0.5464) (1536,0.5522) (2048,0.4712)};
\addplot[mix, forget plot] coordinates {(0,0.8257) (512,0.7432) (1024,0.7007) (1536,0.6851) (2048,0.6092)};
\addplot[easy, forget plot] coordinates {(0,0.8191) (512,0.7231) (1024,0.6874) (1536,0.6667) (2048,0.6240)};
\end{groupplot}
\node[anchor=north, yshift=-10pt] at (current bounding box.south) {\ref{sweeplegend}};
\end{tikzpicture}